\documentclass[twoside,11pt]{article}
\usepackage{amsmath,amsthm,amssymb,mathtools}
\usepackage{bm}
\usepackage{enumitem}
\usepackage{algorithm}
\usepackage{algorithmic}
\usepackage{xcolor}
\usepackage{tcolorbox}
\usepackage{tikz}
\usepackage{cancel,booktabs,microtype}
\usepackage{etoc}

\newtheorem{assumption}{Assumption}
\theoremstyle{remark}

\usepackage[toc,page]{appendix}
\usepackage{minitoc}

\definecolor{darkmidnightblue}{rgb}{0.0, 0.2, 0.4}
\definecolor{darkpowderblue}{rgb}{0.0, 0.2, 0.6}
\definecolor{dukeblue}{rgb}{0.0, 0.0, 0.61}
\definecolor{noonblue}{HTML}{e5eef7}
\definecolor{chromered}{HTML}{f14233}
\definecolor{midnightblue}{HTML}{0059b3}
\definecolor{darkgreen}{HTML}{0e6029}

\newcommand{\E}{\mathbb{E}}
\newcommand{\R}{\mathbb{R}}

\newcommand{\cO}{\mathcal{O}}

\newcommand{\outlawE}{P^{\mathsf{E}}}
\newcommand{\outlawH}{P^{\mathsf{H}}}

\newcommand{\Cov}{\operatorname{Cov}}
\newcommand{\Law}{\operatorname{Law}}
\newcommand{\Ltwo}{\mathbb{L}_2}
\newcommand{\Lfour}{\mathbb{L}_4}

\newcommand{\Var}{\operatorname{Var}}

\renewcommand{\le}{\leqslant}
\renewcommand{\ge}{\geqslant}

\newcommand{\wt}{\widetilde}
\newcommand{\wh}{\widehat}

\DeclareMathOperator{\tr}{Tr}
\newcommand{\dist}{\mathrm{dist}}

\newcommand{\eb}{\varepsilon_{\score }^b}
\newcommand{\ev}{\varepsilon_{\score }^v}

\renewcommand{\top}{\mathsf{T}}

\def\bA{\boldsymbol{A}}
\def\bX{\boldsymbol{X}}
\def\bY{\boldsymbol{Y}}
\def\bZ{\boldsymbol{Z}}
\def\bW{\boldsymbol{W}}
\def\bU{\boldsymbol{U}}
\def\bV{\boldsymbol{V}}

\def\bx{\boldsymbol{x}}
\def\bv{\boldsymbol{v}}
\def\by{\boldsymbol{y}}
\def\bz{\boldsymbol{z}}
\def\bw{\boldsymbol{w}}

\def\bxi{\boldsymbol{\xi}}
\def\bSigma{\boldsymbol{\Sigma}}
\def\bDelta{\boldsymbol{\Delta}}

\def\score{\boldsymbol{s}}
\newcommand{\gridS}{S_K}
\newcommand{\gridR}{R_K}

\def\wass{{\sf W}}
\def\rmd{{\rm d}}

\def\bfI{\mathbf I}
\def\bfH{\mathbf H}
\def\bfM{\mathbf M}

\def\bZ{\boldsymbol{Z}}

\def\bxi{\boldsymbol{\xi}}

\def\score{\mathsf{s}}
\def\wass{{\sf W}}
\def\rmd{{\rm d}}
\def\bfI{\mathbf{I}}
\def\bfH{\mathbf{H}}
\theoremstyle{plain}

\usepackage{blindtext}

\usepackage[preprint]{jmlr2e}
\usepackage{cleveref}
\usepackage{autonum}

\AddToHook{env/lemma/begin}{%
  \crefalias{theorem}{lemma}}

\AddToHook{env/proposition/begin}{%
  \crefalias{theorem}{proposition}}

\AddToHook{env/corollary/begin}{%
  \crefalias{theorem}{corollary}}

\crefname{assumption}{assumption}{assumptions}
\Crefname{assumption}{Assumption}{Assumptions}
\crefname{algorithm}{algorithm}{algorithms}
\Crefname{algorithm}{Algorithm}{Algorithms}

\usepackage{lastpage}
\jmlrheading{}{}{1-\pageref{LastPage}}{}{}{}{Elen Vardanyan and Arnak Dalalyan}

\ShortHeadings{Wasserstein guarantees for DDIM with randomized score estimators}{Vardanyan and Dalalyan}
\firstpageno{1}

\begin{document}
\etocdepthtag.toc{main}

\title{Wasserstein guarantees for DDIM with randomized score estimators}

\author{\name Elen Vardanyan \email elen.vardanyan@ensae.fr \\
       \addr Department of Statistics\\
       ENSAE, CREST, IP Paris\\
       5 av. Le Chatelier, 91120 Palaiseau, France
       \AND
       \name Arnak Dalalyan \email arnak.dalalyan@ensae.fr \\
       \addr Department of Statistics\\
       ENSAE, CREST, IP Paris\\
       5 av. Le Chatelier, 91120 Palaiseau, France}

\editor{}

\maketitle

\begin{abstract}
  We study two discretizations of the
  Ornstein--Uhlenbeck probability flow ODE
  with randomized score estimators. We bound
  the Wasserstein distance of order two
  between the target and the output law of
  each sampler. Our condition on the
  conditional covariance allows both singular
  and multimodal targets. We construct a time
  grid on which, at fixed dimension, the joint
  contribution of initialization, early
  stopping and discretization is of order
  $K^{-1}$ for exponential Euler and $K^{-2}$
  for exponential Heun. Here $K$ is the number
  of steps and both schemes integrate the
  estimated score exactly in time at fixed
  positions. Under a common error bound
  allowing growth inversely proportional to
  the remaining time, the bias and centered
  error enter with factors $\log K$ and
  $(\log K)/\sqrt K$, respectively, provided
  the error propagation factor stays bounded.
\end{abstract}
\begin{keywords}
denoising diffusion, probability-flow ODE, Wasserstein distance, randomized score
\end{keywords}


\section{Introduction}

Sampling from a target distribution is a
fundamental problem in statistics, machine
learning, scientific computing and physics. In
Bayesian inference, for instance, one can often
evaluate the target density up to a normalizing
constant. In many applications of generative
modeling, the target distribution is unknown and
our only access to it is through a sample of
observations. We consider the latter setting. Our
goal is to use these observations to construct a
sampler whose output distribution approximates the
target distribution. Over the past decade,
applications in artificial intelligence have
stimulated considerable interest in this problem.
Prominent approaches include generative
adversarial networks~\citep{goodfellow2014gan},
variational autoencoders~\citep{kingma2014vae,%
rezende2014stochastic}, energy-based
models~\citep{du2019implicit,%
nijkamp2019learning}, normalizing
flows~\citep{dinh2014nice,rezende2015flows},
score-based diffusion
models~\citep{song2019generative,%
song2021scorebased} and flow matching
and related approaches~\citep{lipman2023flow,%
liu2023rectified,albergo2023building}.
The last two families of methods can both
generate samples by solving an ordinary
differential equation (ODE) that transports
a simple reference distribution to the target.

\begin{figure}[htbp]
  \centering
  \includegraphics[width=0.7\linewidth]
    {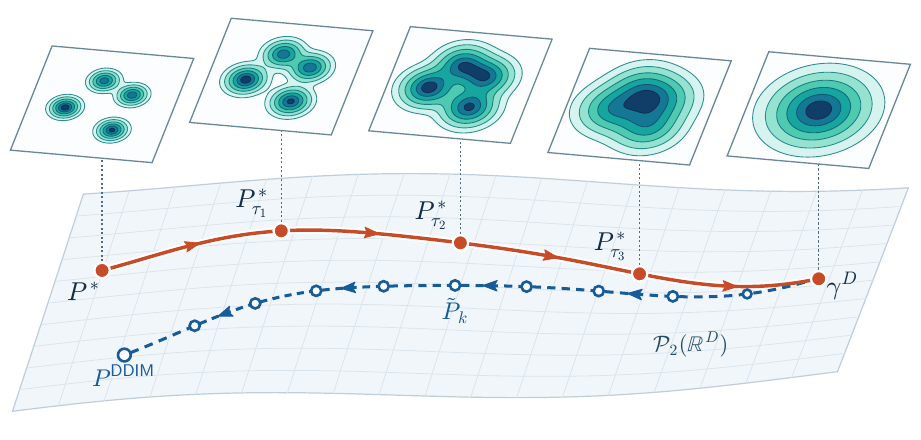}
  \caption{The forward Ornstein--Uhlenbeck path
  from $P^*$ to $\gamma^D$ (solid) and the
  successive laws of the DDIM iterates in the
  reverse direction (dashed).}
  \label{fig:ou-ddim}
\end{figure}

The framework of stochastic
interpolants~\citep{albergo2025interpolants}
provides a convenient way to describe the
construction. Write $P^*$ for the target
distribution on $\R^D$ and
$\gamma^D=\mathcal N(0,\bfI_D)$ for the standard
Gaussian distribution. Let
$(\bX,\bxi)\sim P^*\otimes\gamma^D$ and define,
for $t\ge0$,
\begin{align}
  P_t^*
  &=\operatorname{Law}(\alpha_t\bX+\beta_t\bxi),
  \qquad \alpha_t=e^{-t},
  \qquad \beta_t=\sqrt{1-e^{-2t}}.
\end{align}
These are the marginals of the Ornstein--Uhlenbeck
process started from $P^*$. In particular,
$P_0^*=P^*$ and $P_t^*$ converges weakly to
$\gamma^D$ as $t\to\infty$. To generate a sample,
we follow this path backward, starting with a
Gaussian draw and successively applying
approximate transport maps between neighboring
distributions. \Cref{fig:ou-ddim} illustrates this
construction for the denoising diffusion implicit
model (DDIM) introduced by \citet{song2021ddim}.

For $t>0$, write $\pi_t$ for the density of
$P_t^*$ and $\score(t,\cdot)=\nabla\log\pi_t$ for
its score. The score determines the velocity field
that transports samples backward along the
path~\citep{song2021scorebased}. Fix $0<t<t'$, set
$h=t'-t$ and let $\psi_{t',\bx}(r)$ denote the
position after an elapsed time $r\in[0,h]$ of a
particle starting at $\bx\in\R^D$. Its trajectory
solves
\begin{align}
  \label{eq:ode}
  \tag{ODE}
  \partial_r\psi_{t',\bx}(r)
  &=\psi_{t',\bx}(r)
  +\score\bigl(t'-r,\psi_{t',\bx}(r)\bigr),
  \qquad \psi_{t',\bx}(0)=\bx.
\end{align}
The map
$\mathsf T_{t'\to t}(\bx)=\psi_{t',\bx}(h)$
transports $P_{t'}^*$ to $P_t^*$. Thus, if
$\bZ\sim P_{t'}^*$, then
$\mathsf T_{t'\to t}(\bZ)\sim P_t^*$.
\IfFileExists{figs/backward-flow.pdf}{%
  \Cref{fig:backward-flow} shows how individual
  particles move under this flow.
}{}

The velocity field
$\mathsf v(t'-r,\by)=\by+\score(t'-r,\by)$
in \eqref{eq:ode} depends on the unknown score
function. We must therefore estimate the score
from data and solve the resulting ODE
numerically. How do estimation and discretization
errors combine to affect the law of the generated
samples?
We study this question for two discretizations of
the probability flow ODE, henceforth referred to as
exponential Euler and exponential Heun.

\IfFileExists{figs/backward-flow.pdf}{%
  \begin{figure}[htbp]
    \centering
    \includegraphics[width=0.7\linewidth]
      {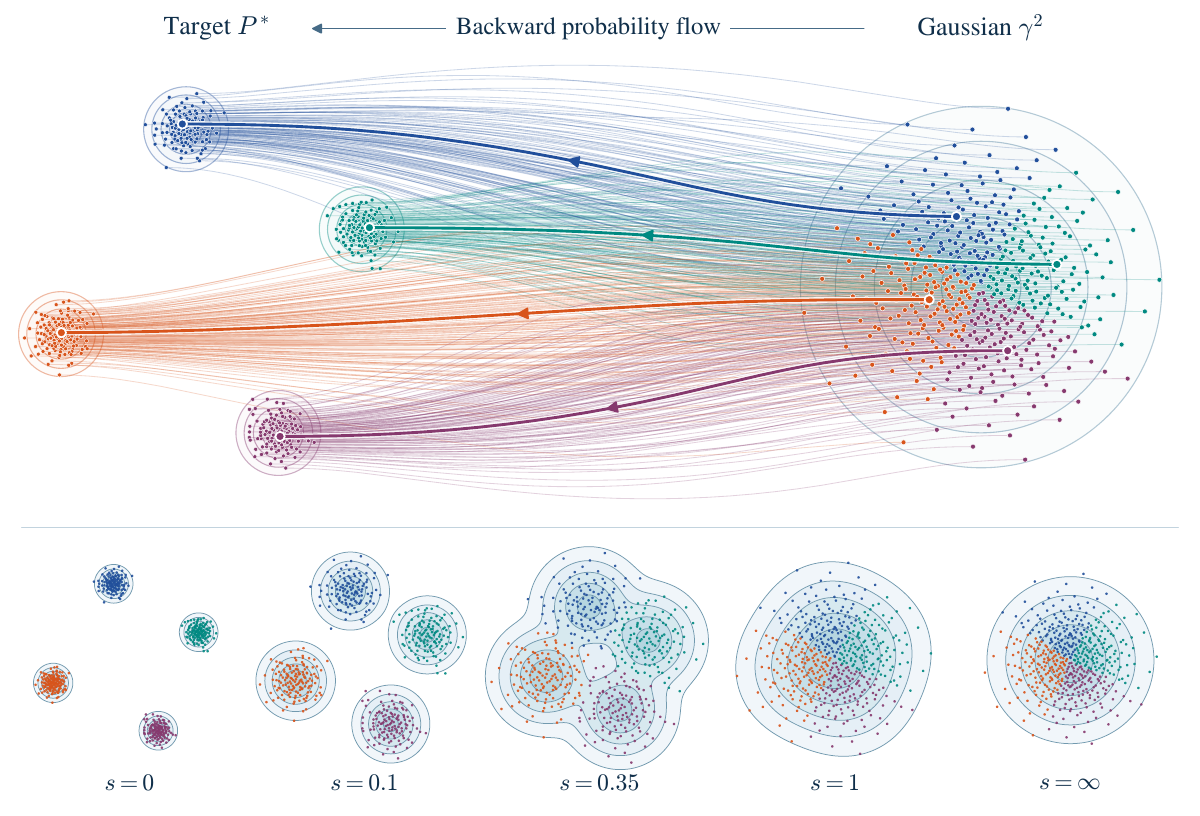}
    \caption{Backward probability flow from
      $\gamma^2$ to $P^*$. The projected
      trajectories are colored by destination
      (top). The lower panels show the same
      particles as the remaining time $s$
      decreases.}
    \label{fig:backward-flow}
  \end{figure}
}{}

The variation-of-constants formula allows us
to integrate the linear part of \eqref{eq:ode}
exactly~\citep{lu2022dpm,zhang2023deis}.
Freezing the spatial
argument of the score at its initial value $\bx$
and changing variables from $r$ to $h-r$ in the
resulting integral then gives
\begin{align}
  \label{map:approx}
  \begin{aligned}
    \mathsf T_{t'\to t}(\bx)
    &=e^h\bx+\int_0^h e^{h-r}
    \score\bigl(t+h-r,\psi_{t+h,\bx}(r)\bigr)
    \,\rmd r
    \approx e^h\bx+\int_0^h e^r
    \score(t+r,\bx)\,\rmd r.
  \end{aligned}
\end{align}
The approximation in \eqref{map:approx} retains
the full time dependence of the score. To recover
the original deterministic DDIM update, one
further replaces $\beta_{t+r}\score(t+r,\bx)$ by
$\beta_{t'}\score(t',\bx)$ throughout the
integral. With a score estimate
$\widehat{\score}$, this gives
\begin{align}
  \label{eq:original-ddim}
  \widehat{\mathsf T}^{\mathrm{DDIM}}_{t'\to t}
  (\bx)&=e^h\bx+
  \beta_{t'}(e^h\beta_{t'}-\beta_t)\,
  \widehat{\score}(t',\bx).
\end{align}
To define the two algorithms, fix a time
horizon $T$, a cutoff $\delta
\in(0,T)$ and a grid $0=t_0<\cdots<t_K=T-\delta$.
Write $h_k=t_{k+1}-t_k$ and $s_k=T-t_k$. As the elapsed
time $t_k$ increases, the remaining time $s_k$
decreases from $T$ to $\delta$. Both schemes, Euler
and Heun, start from a standard Gaussian draw and
aim to approximate $P^*_{s_k}$ at step $k$.
To this end, we estimate $\score(s,\bx)$ for
$s\in(s_{k+1},s_k]$ using
\begin{align}
  \wt{\score}_k(s,\bx)
  &=\wt{\score}(s,\bx,\zeta_k),\qquad
  \wt{\score}'_k(s,\bx)
  =\wt{\score}(s,\bx,\zeta'_k).
\end{align}
The $2K$ seeds $(\zeta_k,\zeta'_k)_{0\le k<K}$ are
independent copies of $\zeta$, independent of the
initial draw. We use the same seed throughout the
time interval at a given position. The
deterministic case corresponds to an estimator
that does not depend on the seed.

Our first sampler, which we call exponential
Euler, uses \eqref{map:approx} directly. Starting
from $\bZ_0^{\mathsf E}\sim\gamma^D$, we set,
for $0\le k<K$,
\begin{align}
  \label{eq:ddim}
  \tag{EE-DDIM}
  \bZ_{k+1}^{\mathsf E}
  &=e^{h_k}\bZ_k^{\mathsf E}
  +\int_0^{h_k}e^r\,\wt{\score}_k
  (s_{k+1}+r,\bZ_k^{\mathsf E})\,\rmd r.
\end{align}
This scheme holds the position fixed over the
step and retains the time dependence of the
estimated score. Its output law is
$\outlawE=\operatorname{Law}(\bZ_K^{\mathsf E})$.

Our second sampler is an exponential variant
of Heun's explicit second-order Runge--Kutta
method, used in diffusion sampling by
\citet{karras2022elucidating}. The first stage
uses the exponential Euler step to predict the
endpoint. The second interpolates between the
scores at the two positions, evaluating both at
the same remaining time. Starting from
$\bZ_0^{\mathsf H}\sim\gamma^D$, we set,
for $0\le k<K$,
\begin{align}
  \label{eq:heun}
  \tag{EH-DDIM}
  \begin{aligned}
    \overline{\bZ}_{k+1}^{\mathsf H}
    &=e^{h_k}\bZ_k^{\mathsf H}
    +\int_0^{h_k} e^r\,\wt{\score}_k
    (s_{k+1}+r,\bZ_k^{\mathsf H})\,\rmd r,\\
    \bZ_{k+1}^{\mathsf H}
    &=\overline{\bZ}_{k+1}^{\mathsf H}
    +\int_0^{h_k}e^r\Big(1-\frac r{h_k}\Big)
    \Big\{\wt{\score}'_k\bigl(s_{k+1}+r,
    \overline{\bZ}_{k+1}^{\mathsf H}\bigr)
    -\wt{\score}_k(s_{k+1}+r,
    \bZ_k^{\mathsf H})\Big\}\,\rmd r.
  \end{aligned}
\end{align}
We reuse the first score field at the initial
position. The independent seed $\zeta'_k$ at the
predicted endpoint allows us to condition on the
predictor when applying the score error bounds.
We denote the output law by
$\outlawH=
\operatorname{Law}(\bZ_K^{\mathsf H})$.

We study how the choice of time grid and the
accuracy of the score estimator affect the law
of the generated samples. Under a common
condition on the target, we construct a grid on
which the discretization errors of
\eqref{eq:ddim} and \eqref{eq:heun} are of orders
$K^{-1}$ and $K^{-2}$, respectively. We also
quantify the additional error incurred when a
single randomized evaluation replaces a 
(potentially more costly) average over the random
seed.

\paragraph{Notation.}
We write $\|\cdot\|$ for the Euclidean norm
and, for $p\ge1$, set $\|\bX\|_{\mathbb L_p}
=(\E\|\bX\|^p)^{1/p}$. 
For any two probability measures $P$ and $Q$
on $\R^D$ with finite second moments, we denote
by $\wass_2(P,Q)$ their Wasserstein distance of
order two, defined by
$\wass_2(P,Q)=\inf\big\{\|\bX-\bY\|_{\Ltwo}
\colon \bX\sim P,\ \bY\sim Q\big\}$,
where the infimum is taken over all couplings
of $P$ and $Q$.

\section{Conditions and main results}
\label{sec:ddim-results}

We establish nonasymptotic bounds on the
Wasserstein distance between the target
distribution and the output laws of
\eqref{eq:ddim} and \eqref{eq:heun}. We first give
bounds for general grids and then use them to
choose the time horizon, the cutoff and the
intermediate grid points. Throughout, we assume
that the integrals in both schemes are evaluated
exactly.

\subsection{Conditions on the target and the
  estimated score}

We impose two conditions on the target
distribution and a third one on the estimated
score. The first is a normalization condition
on the second moment of the target distribution.
The second controls the regularity of the score
along the Ornstein--Uhlenbeck flow. The third
quantifies the accuracy of the score estimator.

\begin{assumption}
  \label{ass:moment}
  The target distribution satisfies
  $\E\|\bX\|^2\le D$.
\end{assumption}

Standardizing the data is a common preprocessing
step in statistics and machine learning. This
motivates \Cref{ass:moment}, which ensures that
$\E\|\alpha_s\bX+\beta_s\bxi\|^2\le D$ at every
noise level. The next assumption controls the
sensitivity of the posterior mean to the
observation.

\begin{assumption}
  \label{ass:cov}
  There exist $m\in(0,1]$, $b\ge0$ and
  $\eta\in(0,2]$ such that, for every $\sigma>0$
  and $\by\in\R^D$,
  \begin{align}
    \label{eq:cov}
    \tag{$H_\eta$}
    \Cov(\bX\mid\bX+\sigma\bxi=\by)
    &\preccurlyeq
    \bigg[\frac{\sigma^2}{1+m\sigma^2}
    +\eta b\left(\frac{\sigma^2}{1+\sigma^2}
    \right)^{1+\eta/2}\bigg]\bfI_D .
\end{align}
\end{assumption}

\Cref{ass:cov} covers strongly log-concave
distributions on $\R^D$ or on a lower-dimensional
subspace. It also covers convolutions of a
nondegenerate isotropic Gaussian distribution
with an arbitrary compactly supported
distribution. Thus, it allows for both singular
and multimodal targets. We discuss these examples
in \Cref{sec:conditional-covariance}.

To understand the form of \eqref{eq:cov},
consider first the case of a standard Gaussian
target. The conditional distribution of $\bX$
given $\bX+\sigma\bxi=\by$ is Gaussian with
covariance matrix $v_\sigma\bfI_D$, where
$v_\sigma=\sigma^2/(1+\sigma^2)$. Suppose now
that we perturb the Gaussian density by
multiplying it by a factor $e^{a(\bx)}$,
up to a normalizing constant. If $a$ is
$\eta$-H\"older continuous for some
$\eta\in(0,1]$, its oscillations on the spatial
scale $\sqrt{v_\sigma}$ of the conditional
Gaussian distribution are of order
$v_\sigma^{\eta/2}$. For $\eta\in(1,2]$,
suppose instead that $a$ has an
$(\eta-1)$-H\"older continuous gradient.
Recall that adding an affine function to the
log-density of a Gaussian distribution changes
its mean but leaves its covariance unchanged.
It is therefore natural to consider the
remainder in the first-order Taylor expansion
of $a$, which is again of order
$v_\sigma^{\eta/2}$ on the same spatial scale.
In either case, we may expect a relative
change of order $v_\sigma^{\eta/2}$ in the
conditional variance, corresponding to an
absolute change of order
$v_\sigma^{1+\eta/2}$. This heuristic motivates
the second term in \eqref{eq:cov}.

We now state the condition on the estimated
score. We distinguish its bias from the
fluctuations due to the choice of seed.

\begin{assumption}
  \label{ass:oracle}
  For some $\eb,\ev,\kappa\ge0$, the jointly
  measurable estimator $\wt{\score}$ satisfies,
  for every $s\in(0,T]$ and $\bx\in\R^D$,
  \begin{align}
    \label{eq:oracle}
    \begin{aligned}
      \big\|\E[\wt{\score}(s,\bx,\zeta)]
      -\score(s,\bx)\big\|
      &\le\frac{\sqrt D+\kappa\|\bx\|}{s}\,\eb,\\
      \big\|\wt{\score}(s,\bx,\zeta)
      -\E[\wt{\score}(s,\bx,\zeta)]\big\|_{\Ltwo}
      &\le\frac{\sqrt D+\kappa\|\bx\|}{s}\,\ev.
    \end{aligned}
\end{align}
  The expectation and the $\Ltwo$-norm are over
  the seed $\zeta$, with the trained model
  held fixed.
\end{assumption}

The form of \eqref{eq:oracle} is motivated by the
growth of the score itself. Under
\Cref{ass:moment}, for every $s>0$ and
$\bx\in\R^D$,
\begin{align}
  \label{eq:score-growth}
  \|\score(s,\bx)\|
  &\le \frac{\sqrt D+\|\bx\|}{\beta_s^2}
  \sim \frac{\sqrt D+\|\bx\|}{2s},
  \qquad \text{as}\qquad s\to 0.
\end{align}
Therefore, we allow both
the bias and the standard deviation of the
estimator to grow linearly in the norm of the
input and inversely with the remaining time. The
parameter $\kappa$ controls the dependence on the
input. The example $P^*=\delta_0$, for which
$\score(s,\bx)=-\bx/\beta_s^2$, illustrates both
features of \eqref{eq:score-growth}.

\subsection{Wasserstein bounds for the two
  schemes}
\label{sec:ddim-bounds}

To identify the main sources of sampling error,
let us return to \Cref{fig:ou-ddim}. Ideally,
we would start at the right endpoint of the
curve, $\gamma^D$, and follow it backward
until we reach the target distribution $P^*$.
At each point along the curve, the direction
of transport is determined by the velocity
field of the probability flow ODE, which, in
the case of the Ornstein--Uhlenbeck process,
is given by $\bx+\score(s,\bx)$
\citep{song2021scorebased}.

Implementing this procedure involves four
approximations. First, since the Gaussian
distribution is reached only in the limit as
$s\to\infty$, we start at a finite time $T$
and replace $P_T^*$ by $\gamma^D$. This gives
rise to the \emph{initialization error}.
Second, since the score may become unbounded
as $s\to0$, we stop the backward flow at a
small positive time $\delta$, thereby incurring
an \emph{early stopping error}. Third, solving
the probability flow ODE numerically introduces
a \emph{discretization error}. Finally, the
score function is unknown and must be estimated
from the training data, which gives rise to a
\emph{score estimation error}. Our main results
quantify the contribution of each of these
four sources of error to the Wasserstein
distance between the output distribution of
the sampler and the target distribution.

An important distinction between these sources
of error concerns the extent to which they can
be reduced at inference time. The accuracy of
the score estimator is largely determined by
the amount of training data and the learning
algorithm. Once the model has been trained,
however, we retain considerable freedom in
choosing the time horizon $T$, the cutoff
$\delta$ and the discretization grid. A natural
question is therefore how to choose these
quantities so that the combined contribution
of the initialization, early stopping and
discretization errors does not exceed that of
score estimation.

Of particular interest is the number $K$ of
discretization steps required to achieve this
objective. In most implementations of diffusion
samplers, each step requires only one or two
evaluations of the estimated score. However,
each evaluation typically involves a forward
pass through a large neural network and can
therefore be computationally expensive.
Moreover, since each step depends on the
output of the preceding one, the steps must
be performed sequentially. Reducing the number
of discretization steps while maintaining a
prescribed level of accuracy is thus essential
for improving the computational efficiency of
the sampler. For the schemes studied here,
the cost of a step also depends on how the
time integrals are evaluated. We return to
this point in \Cref{sec:score-integration}.

To state our main results, we introduce a few
quantities associated with the time grid.
In view of the factor $1/s$ in
\eqref{eq:oracle}, it is convenient to measure
the length of each step in both ordinary and
logarithmic time. To this end, we set
\begin{align}
  \label{eq:log-grid}
  \begin{aligned}
    \ell_k
    =\int_{s_{k+1}}^{s_k}\frac{\rmd s}{s}
    =\log\frac{s_k}{s_{k+1}},\quad
    L=\sum_{k<K}\ell_k
    =\log\frac T\delta,\quad
    \gridS=\sum_{k<K}h_k^2,\quad
    Q_K=\sum_{k<K}\ell_k^2.
  \end{aligned}
\end{align}
As we shall see, the bias of the score
estimator can accumulate linearly in $L$,
whereas the independence of the random seeds
across steps allows the centered errors to
accumulate on the scale of $\sqrt{Q_K}$.
The quantity $\gridS$ helps control how much
an error incurred at a given step can be
amplified by subsequent steps.

For both schemes, we impose the following
restriction on the step sizes:
\begin{align}
  \label{eq:grid}
  \tag{G}
  0<h_k\le 1\wedge(50s_{k+1}),
  \qquad 0\le k<K.
\end{align}
Finally, to quantify the discretization errors
of exponential Euler and exponential Heun,
respectively, we introduce the two sums
\begin{align}
  \label{eq:two-defects}
  \gridR^{\mathsf E}&=\sum_{k<K}h_k^2
  \frac{\alpha_{s_{k+1}}}
  {\beta_{s_{k+1}}^3},\qquad
  \gridR^{\mathsf H}=\sum_{k<K}h_k^3
  \frac{\alpha_{s_{k+1}}}
  {\beta_{s_{k+1}}^5}.
\end{align}
The higher powers of $h_k$ in $R_K^{\mathsf H}$
reflect the higher order of the Heun scheme,
while the higher powers of $\beta_{s_{k+1}}$
in the denominator highlight the importance
of choosing sufficiently small steps near
the end of the sampling procedure.

\begin{theorem}[Exponential Euler]
  \label{thm:main}
  Suppose that
  \Cref{ass:moment,ass:cov,ass:oracle} and
  \eqref{eq:grid} hold. The output law of
  \eqref{eq:ddim} satisfies
  \begin{align}
    \label{eq:main}
    \boxed{
      \begin{aligned}
        \frac{\wass_2(\outlawE,P^*)}{\sqrt D}
        &\le\sqrt{2\delta}
        +\frac{\exp\{b+\gridS/2+\kappa\eb L
        +\kappa^2(\ev)^2 Q_K\}}{\sqrt m}\\
        &\quad{}\times\Big[\sqrt2\,e^{-T}
        +\frac{b+2}{4}\gridR^{\mathsf E}
        +2(1+\kappa)
        \big(\eb L+\ev\sqrt{Q_K}\big)\Big].
      \end{aligned}
    }
\end{align}
\end{theorem}

The bound in \eqref{eq:main} is somewhat involved
because it keeps the dependence on the time
horizon, the cutoff and the individual steps
explicit. Its advantage is that it applies to
every $0<\delta<T$ and every grid satisfying
\eqref{eq:grid}. For example, decreasing $\delta$
reduces the early stopping error but increases $L$
and can make the last few terms of $\gridR^{\mathsf E}$ large.

\paragraph{An implicit grid.}
To obtain a simpler bound, we choose a grid that
controls $\gridS$, $Q_K$ and both sums in
\eqref{eq:two-defects}. Define
\begin{align}
  \label{eq:grid-coordinate}
  \Psi(s)&=\frac{s-\delta}{T-\delta}
  +\frac{\log(s/\delta)}{\log(T/\delta)}
  +(1-e^{-s/3})^{1/6},\qquad \delta\le s\le T.
\end{align}
The \emph{balanced grid} divides the range of
\eqref{eq:grid-coordinate} into $K$ equal
intervals. Its nodes solve
\begin{align}
  \label{eq:grid-balanced}
  \Psi(s_k)&=\Big(1-\frac{k}{K}\Big)\Psi(T)
  +\frac{k}{K}\Psi(\delta),\qquad 0\le k\le K.
\end{align}
The first two terms of $\Psi$ limit the step
lengths in ordinary and logarithmic time. The
third places more points near zero, where both
discretization weights grow rapidly. We show in
\Cref{sec:ddim-grid} why the exponent $1/6$ works
for both methods. Since $\Psi$ is strictly
increasing, each node can be computed by
bisection, once for all samples.

\begin{corollary}
  \label{cor:rate-euler}
  Suppose that
  \Cref{ass:moment,ass:cov,ass:oracle} hold. Let
  $K\ge64$, set $T=\log K$ and $\delta=K^{-2}$,
  and use the grid defined by
  \eqref{eq:grid-balanced}. Fix $A\ge0$
  and suppose that
  \begin{align}
    \label{eq:oracle-budget}
    \kappa\left(\eb+\frac{\ev}{\sqrt K}\right)
    \log K&\le A .
\end{align}
  There exists a finite constant $\mathsf C$
  depending only on $m,b,\kappa,A$ such that
  \begin{align}
    \label{eq:rate-euler}
    \frac{\wass_2(\outlawE,P^*)}{\sqrt D}
    &\le \mathsf C
    \left[\frac1K+
    \left(\eb+\frac{\ev}{\sqrt K}\right)
    \log K\right].
\end{align}
\end{corollary}

The choices of $T$ and $\delta$ make both $e^{-T}$
and $\sqrt\delta$ equal to $K^{-1}$. The remaining
term in \eqref{eq:rate-euler} separates the bias
from the centered error. The two score
terms are equal when $\ev=\sqrt K\,\eb$.

\begin{remark}
  The requirement in \Cref{ass:oracle} that
  the bounds hold at every point of $\R^D$
  can be relaxed. Indeed, the proof of
  \Cref{thm:main} only uses these bounds at
  the positions visited by the sampler.
  More precisely, writing
  $\overline{\score}(s,\bx)=
  \E_\zeta[\wt{\score}(s,\bx,\zeta)]$,
  it suffices to assume that, for every
  $0\le k<K$ and $s\in(s_{k+1},s_k]$,
  \begin{align}
    \begin{aligned}
      \big\|\overline{\score}(s,\bZ_k^{\mathsf E})
      -\score(s,\bZ_k^{\mathsf E})\big\|_{\Ltwo}
      &\le\frac{\eb}{s}
      \big(\sqrt D+\kappa
      \|\bZ_k^{\mathsf E}\|_{\Ltwo}\big),\\
      \big\|\wt{\score}_k(s,\bZ_k^{\mathsf E})
      -\overline{\score}(s,\bZ_k^{\mathsf E})
      \big\|_{\Ltwo}
      &\le\frac{\ev}{s}
      \big(\sqrt D+\kappa
      \|\bZ_k^{\mathsf E}\|_{\Ltwo}\big).
    \end{aligned}
\end{align}
  Here the $\Ltwo$-norms account for all the
  randomness involved in generating the
  iterates and evaluating the score.
  Under this weaker assumption,
  \eqref{eq:main} remains unchanged.
  The advantage of the pointwise formulation
  in \Cref{ass:oracle} is that it describes
  a property of the score estimator alone,
  independently of the sampling scheme and
  the choice of the time grid.
\end{remark}

Interpolating between the scores at the two
positions gains one power of $h_k$ at the cost
of two additional powers of
$\beta_{s_{k+1}}^{-1}$ in
\eqref{eq:two-defects}. To state our second
bound, put
\begin{align}
  \label{eq:heun-coefficients}
  \begin{aligned}
    M&=1+b/2,\qquad
    \mathsf A=\frac1m+\eta b,\\
    M_4&=\frac{\sqrt3}{D}
    \bigl(\E\|\bX\|^4\bigr)^{1/2},
    \qquad \overline M_4=1\vee M_4,\\
    C_{\mathsf H}
    &=\frac{M^2}{2}
    +\frac M6(2+\sqrt{2\mathsf A}+\mathsf A)
    +\frac23\sqrt{\frac{10}{3}}\,
    M^{3/2}\overline M_4\sqrt D,\\
    J_K&=M\sqrt{\gridS}
    +\big[M/2+\kappa(\eb+\ev)\big]
    \sqrt{Q_K}.
  \end{aligned}
\end{align}
The appearance of the fourth moment of the
target in \eqref{eq:heun-coefficients} does
not entail any additional assumption. Indeed,
as shown in \Cref{lem:heun_fourth_moment},
\Cref{ass:moment,ass:cov} imply that
$\overline M_4\le9\mathsf A$.

\begin{theorem}[Exponential Heun]
  \label{thm:heun}
  Suppose that
  \Cref{ass:moment,ass:cov,ass:oracle} and
  \eqref{eq:grid} hold. Use independent seeds at
  the initial position and the predicted endpoint
  in \eqref{eq:heun}. Then
  \begin{align}
    \label{eq:main-heun}
    \boxed{
      \begin{aligned}
        \frac{\wass_2(\outlawH,P^*)}
        {\sqrt D}
        &\le\sqrt{2\delta}
        +\frac{\exp\{b+\kappa\eb L+5J_K^2\}}
        {\sqrt m}\\
        &\quad{}\times\Big[\sqrt2\,e^{-T}
        +C_{\mathsf H}R_K^{\mathsf H}
        +(1+\kappa)(2+6J_K)
        \big(\eb L+\ev\sqrt{Q_K}\big)\Big].
      \end{aligned}
    }
\end{align}
\end{theorem}

The proof of \Cref{thm:heun} is
given in Appendix~\ref{sec:proof_heun}.
The factor $\sqrt D$ in $C_{\mathsf H}$
arises from bounding the second spatial
derivative of the score applied twice to
the velocity of the exact trajectory.
The term involving the acceleration of
this trajectory does not introduce any
additional dependence on the dimension
after normalization.

The terms involving $J_K$ describe how
errors in the prediction affect the
correction. As in \Cref{thm:main}, retaining
this dependence lets us choose any time
horizon, cutoff and grid satisfying
\eqref{eq:grid}. For fixed
endpoints, $R_K^{\mathsf H}$ is at most a constant
times $(\max_k h_k)^2$, but this constant can grow
as $\delta$ decreases. To see the benefit of the
second stage for the original target $P^*$, we
must also control the discretization sum as the
cutoff tends to zero. The same grid rule achieves
this with a smaller cutoff and a longer time
horizon.

\begin{corollary}
  \label{cor:rate-heun}
  Suppose that
  \Cref{ass:moment,ass:cov,ass:oracle} hold. Let
  $K\ge64$, set $T=2\log K$ and $\delta=K^{-4}$,
  and use \eqref{eq:grid-balanced} with the
  independent seeds in \eqref{eq:heun}. If
  \eqref{eq:oracle-budget} holds for a fixed
  $A\ge0$, there exists a finite constant $\mathsf
  C$ depending only on $m,b,\kappa,A$ such that
  \begin{align}
    \label{eq:rates-common}
    \frac{\wass_2(\outlawH,P^*)}
    {\sqrt D}
    &\le \mathsf C
    \left[\frac{1+C_{\mathsf H}}{K^2}
    +\left(\eb+\frac{\ev}{\sqrt K}\right)
    \log K\right].
\end{align}
\end{corollary}

To appreciate the benefit of the second stage
of exponential Heun, let us compare the
contributions of discretization to the overall
sampling error. At fixed dimension,
\Cref{cor:rate-euler,cor:rate-heun} give bounds
of order $K^{-1}$ and $K^{-2}$, respectively,
for these contributions. On the other hand, the
contribution
of score estimation is of the same order
$(\eb+\ev/\sqrt K)\log K$ for both schemes.
Thus, despite the additional cost of its
second stage, exponential Heun can substantially
reduce the number of network evaluations
required to bring the discretization error
below the score estimation error.

As for exponential Euler, the pointwise
bounds in \Cref{ass:oracle} can be relaxed
without affecting the conclusion of
\Cref{thm:heun}. It suffices to impose the
mean square bounds given in the remark
following \Cref{cor:rate-euler} at both the
current iterate $\bZ_k^{\mathsf H}$ and the
predicted endpoint
$\overline{\bZ}_{k+1}^{\mathsf H}$.
The independence of the two seeds ensures
that the latter position is independent of
the randomness used to estimate the score
at that position.

A natural question is whether there is any
advantage in using a randomized score estimator.
To address this question, consider a randomized
estimator $\wt{\score}$ and its deterministic
counterpart
\begin{align}
  \overline{\score}(s,\bx)
  =\E[\wt{\score}(s,\bx,\zeta)].
\end{align}
The two estimators have the same bias, which
reflects, among other things, the limitations
imposed by the size of the training sample.
The potential advantage of $\wt{\score}$ is
that evaluating it for a single realization
of $\zeta$ may be considerably cheaper than
computing its expectation.

Our results quantify the price to be paid for
this computational saving. Indeed, while the
contribution of the bias to the bound in
\eqref{eq:main} is proportional to $\eb L$,
that of the additional variability introduced
by randomization is proportional to
$\ev\sqrt{Q_K}$. On a geometric grid, for
instance, $Q_K=L^2/K$, so that the combined
contribution of the two errors inside the
brackets in \eqref{eq:main} is proportional
to $\left(\eb+\frac{\ev}{\sqrt K}\right)L$. 
Thus, even when the standard deviation of the
randomized estimator considerably exceeds its
bias, the contribution of the former can be
smaller than that of the latter. In particular,
if $\ev\le\sqrt K\,\eb$, randomization increases
this term by at most a factor of two. This
comparison concerns the bracketed term alone.
The propagation factor also depends on $\ev$.
The resulting computational savings may then be
used to increase the number of discretization
steps, thereby reducing both the discretization
error and the contribution of the randomization
to the sampling error.

\subsection{Choosing the time grid}
\label{sec:ddim-grid}

The cutoff $\delta$ affects both the early
stopping error and the discretization error.
It is natural to choose it so that the early
stopping bound $\sqrt{2\delta}$ is of the same
order as the anticipated discretization error.
We therefore take $\delta=K^{-2}$ for exponential
Euler and $\delta=K^{-4}$ for exponential Heun.
For each scheme, we compare grids with the same
endpoints and the same number of steps.

For fixed endpoints and a given score estimator,
the bounds in \eqref{eq:main} and
\eqref{eq:main-heun} depend on the intermediate
nodes only through the four sums $\gridS$, $Q_K$,
$\gridR^{\mathsf E}$ and $\gridR^{\mathsf H}$.
How small can we make these sums? Can a single
grid attain their optimal orders simultaneously?
By the Cauchy--Schwarz inequality,
\begin{align}
  \gridS&\ge{(T-\delta)^2}/{K},
  \qquad Q_K\ge {L^2}/{K}.
\end{align}
Equal steps in ordinary and logarithmic time
attain the first and second bounds, respectively.
For the discretization sums, consider the weights
\begin{align}
  w_1(s)&=\Big(\frac{\alpha_s}{\beta_s^3}
    \Big)^{1/2},
  \qquad
  w_2(s)=\Big(\frac{\alpha_s}{\beta_s^5}
    \Big)^{1/3}.
\end{align}
Using first the monotonicity of the weights
and then H\"older's inequality, we obtain
\begin{align}
  \label{eq:grid-lower}
  \begin{aligned}
    \gridR^{\mathsf E}
    &\ge\sum_{k<K}
    \bigg\{\int_{s_{k+1}}^{s_k}
    w_1(s)\,\rmd s\bigg\}^2
    \ge\frac1K\bigg\{\int_\delta^T
    w_1(s)\,\rmd s\bigg\}^2,\\
    \gridR^{\mathsf H}
    &\ge\sum_{k<K}
    \bigg\{\int_{s_{k+1}}^{s_k}
    w_2(s)\,\rmd s\bigg\}^3
    \ge\frac1{K^2}\bigg\{\int_\delta^T
    w_2(s)\,\rmd s\bigg\}^3.
  \end{aligned}
\end{align}
Near zero, $w_1(s)$ and $w_2(s)$ grow like
$s^{-3/4}$ and $s^{-5/6}$, respectively. Both
decay exponentially at infinity and are thus
integrable on $(0,\infty)$. For $\delta\le1/2$
and $T\ge1$, their integrals over $[\delta,T]$
are bounded below by the corresponding integrals
over $[1/2,1]$. Hence the two lower bounds in
\eqref{eq:grid-lower} are of orders $K^{-1}$ and
$K^{-2}$, uniformly over these endpoints.

The balanced grid attains all four lower bounds
up to universal factors.

\begin{lemma}
  \label{cor:ddim-common}
  Let $0<\delta\le1/2$, $T\ge1$ and
  $K\ge3\max\{T,L\}$. The balanced grid
  \eqref{eq:grid-balanced} satisfies
  \eqref{eq:grid} and, for a universal constant
  $\mathsf C$,
  \begin{align}
    \label{eq:common-orders}
    \gridS&\le\frac{3(T-\delta)^2}{K},\qquad
    Q_K\le\frac{3L^2}{K},\qquad
    \gridR^{\mathsf E}\le\frac{\mathsf C}{K},
    \qquad
    \gridR^{\mathsf H}\le\frac{\mathsf C}{K^2}.
\end{align}
\end{lemma}

The first two terms of $\Psi$ in
\eqref{eq:grid-coordinate} control $\gridS$
and $Q_K$. The third term,
$B(s)=(1-e^{-s/3})^{1/6}$, controls both
discretization sums because
\begin{align}
  w_1(s)&\le w_2(s)
  =\frac{e^{-s/3}}{(1-e^{-2s})^{5/6}}
  \le 18B'(s).
\end{align}
Each term of $\Psi$ is increasing and has total
increment at most one. Hence $B$ increases by
at most $3/K$ over each step, so the integral
of either weight over that step is at most
$54/K$. On the balanced grid, the first two
terms of $\Psi$ also give
$h_k\le3(T-\delta)/K\le1$ and
$\ell_k\le3L/K\le1$. Thus
$s_k/s_{k+1}\le e$, and neither weight varies
by a factor greater than four over a step.
It follows that, for $p=1,2$,
\begin{align}
  h_k w_p(s_{k+1})&\le
  4\int_{s_{k+1}}^{s_k} w_p(s)\,\rmd s.
\end{align}
Squaring for Euler and cubing for Heun, then
summing over the $K$ steps, gives the two
discretization bounds in \eqref{eq:common-orders}.
Substitution in \eqref{eq:main} and
\eqref{eq:main-heun}, with the respective
choices of $T$ and $\delta$, yields
\Cref{cor:rate-euler,cor:rate-heun}.
We give the proofs in
Appendix~\ref{app:ddim-grid}.

\begin{figure}[!htbp]
  \centering
  \resizebox{0.9\linewidth}{!}{%
    \input{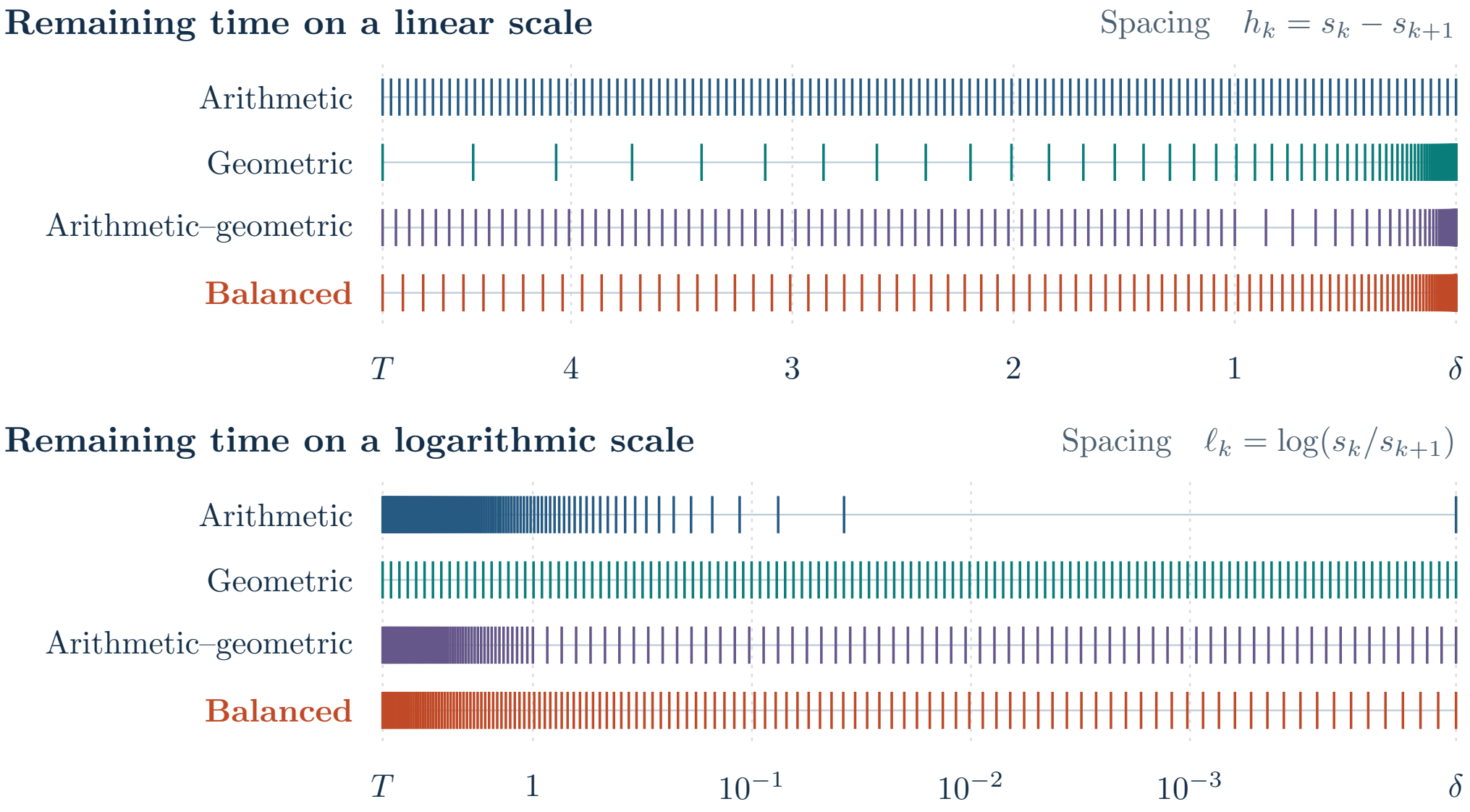}%
  }
  \caption{The four grids with $K=128$,
    $T=\log K$ and $\delta=K^{-2}$.
    Each tick marks a node.}
  \label{fig:four-grids}
\end{figure}

\paragraph{Comparison with explicit grids.}
\Cref{fig:four-grids} compares the balanced grid
with three explicit grids. The arithmetic and
geometric grids have equal increments in $s$
and $\log s$, respectively. The
arithmetic--geometric grid takes
$\lfloor K/2\rfloor$ equal steps from $T$ to
$1$, then uses a geometric grid down to $\delta$.

The two cutoffs give the same orders of $\gridS$
and $Q_K$ for each of the four grids.

\begin{corollary}
  \label{cor:grid}
  Suppose that $T>1$, $K\ge64$ and
  $K\ge5T\log K$. In the four middle columns
  of \Cref{tab:ddim-grid-orders}, an entry $u$
  under the heading $V$ means that
  $cu\le V\le\mathsf C u$ for universal constants
  $0<c\le\mathsf C<\infty$. The last column
  reports whether \eqref{eq:grid} holds for
  both cutoffs.
\end{corollary}

\begin{table}[!htbp]
  \centering
  \caption{Orders of the rescaled grid sums
    for the two schemes, with $a=\log K$.}
  \label{tab:ddim-grid-orders}
  \smallskip
  \small
  \setlength{\tabcolsep}{7pt}
  \renewcommand{\arraystretch}{1.2}
  \begin{tabular}{@{}lccccc@{}}
    \toprule
    & \multicolumn{2}{c}{Both schemes}
    & Exponential Euler & Exponential Heun & \\
    & & & $\delta=K^{-2}$ & $\delta=K^{-4}$ & \\
    \cmidrule(lr){2-3}
    \cmidrule(lr){4-4}
    \cmidrule(lr){5-5}
    Grid & $K\gridS$ & $KQ_K$
    & $K\gridR^{\mathsf E}$
    & $K^2\gridR^{\mathsf H}$
    & \eqref{eq:grid}\\
    \midrule
    Arithmetic & $T^2$ & $Ka^2$
    & $T^2K^2$ & $T^3K^9$ & No\\
    Geometric & $T^2a$ & $a^2$
    & $a$ & $a^2$ & Yes\\
    Arithmetic--geometric & $T^2+a$ & $T+a^2$
    & $T+a$ & $T^2+a^2$ & Yes\\
    \midrule
    \textbf{Balanced} & $T^2$ & $a^2$
    & $1$ & $1$ & Yes\\
    \bottomrule
  \end{tabular}
\end{table}

For either cutoff, $\delta\le K^{-2}$. Since
$T>1$ and $K\ge64$, the last arithmetic step
satisfies
\begin{align}
  \frac{h_{K-1}}{\delta}
  &=\frac{T}{K\delta}-\frac1K
  >K-\frac1K>50.
\end{align}
Thus the arithmetic grid violates
\eqref{eq:grid} and neither theorem applies.
Take $T=\log K$ for Euler and $T=2\log K$ for
Heun, as in \Cref{cor:rate-euler,cor:rate-heun}.
For sufficiently large $K$, the three remaining
grids attain the optimal order of $Q_K$.
Switching from the geometric to the
arithmetic--geometric grid saves a factor of
order $\log K$ in $\gridS$ without changing the
orders of the discretization sums. The balanced
grid preserves the optimal orders of $\gridS$
and $Q_K$ and reduces the discretization sums
by factors of order $\log K$ for Euler and
$(\log K)^2$ for Heun.

The choice of a time grid is closely related
to that of a noise schedule, studied, for
instance, by \citet{strasman2024noise} for
reverse diffusions. Clearly, choosing
a noise schedule on a uniform grid amounts
to choosing the time horizon and the spacing
of the grid points in Ornstein--Uhlenbeck
time, and conversely (see 
Appendix~\ref{app:noise-schedules} for a 
precise formulation). 
\citet{strasman2024noise} numerically minimize
their error bounds over a one-parameter family
of noise schedules. Their experiments suggest
that this can improve sampling quality over
standard linear and cosine schedules. In our
setting, the explicit dependence of the bounds
on the grid allows us to establish simultaneous
order optimality of the balanced grid for all
four grid sums appearing in the error bound.

\section{Discussion of the conditions}

In this section, we take a closer look at the
assumptions underlying our main results.
We first examine the scope of \Cref{ass:cov}
and compare it with conditions imposed on the
target distribution in the recent literature.
We then turn to a practical question arising
from the definition of our samplers. Both
\eqref{eq:ddim} and \eqref{eq:heun} involve
integrals of the estimated score with respect
to time. How can we evaluate these integrals
without introducing an additional source of
error? We show that a suitable parametrization
of the score estimator allows us to evaluate
them exactly using only endpoint values and,
for Heun, first time derivatives.


\subsection{The conditional covariance assumption}
\label{sec:conditional-covariance}

To interpret \Cref{ass:cov}, consider the
problem of predicting $\bX$ from the noisy
observation $\bY_\sigma=\bX+\sigma\bxi$.
Write $\mu_\sigma(\by)$ and $\bSigma_\sigma(\by)$
for the conditional mean and covariance of
$\bX$ given $\bY_\sigma=\by$. Differentiating
the conditional mean gives
$\nabla\mu_\sigma(\by)
= {\bSigma_\sigma(\by)}/{\sigma^2}$. 
Thus \eqref{eq:cov} bounds the Lipschitz
constant of the optimal least squares
predictor by $1+\eta b\sigma^\eta$.
This bound approaches one as the noise
level decreases.

Another consequence of \Cref{ass:cov} is
that the target distribution necessarily
has sub-Gaussian tails. More precisely,
for every $\boldsymbol u\in\R^D$,
\begin{align}
  \E\exp\{\langle\boldsymbol u,
  \bX-\E[\bX]\rangle\}
  &\le\exp\left\{
  \frac12\left(\frac1m+\eta b\right)
  \|\boldsymbol u\|^2\right\}.
\end{align}
We establish this property in the proof of
\Cref{lem:heun_fourth_moment}, where we use
it to control the fourth moment of the
target distribution.

An important feature of \Cref{ass:cov} is
that it does not refer to the density of
the target distribution. We begin by showing
that it accommodates distributions supported
on lower-dimensional affine subspaces. We
then identify several classes of distributions
satisfying \Cref{ass:cov}, examine the
geometric restrictions it imposes on their
support and illustrate the role of the
exponent $\eta$. We give the main arguments 
below and collect the proofs in
Appendix~\ref{app:covariance-lemmas}.

\begin{lemma}[Affine subspaces]
  \label{lem:cov-affine}
  Let $\bX=\bx_0+U\bZ$, where $U$ is a
  $D\times d$ matrix with orthonormal columns.
  Then \eqref{eq:cov} holds for $\bX$ if and
  only if it holds for $\bZ$ in $\R^d$, with
  the same $m$, $b$ and $\eta$.
\end{lemma}

Indeed, $\mathbf U^\top(\bY_\sigma-\bx_0)$ is 
a noisy
observation of $\bZ$ with standard deviation
$\sigma$ in each coordinate. The orthogonal
component consists of independent Gaussian
noise and carries no information about $\bZ$.
For instance, if $\bZ$ is standard Gaussian,
then
\begin{align}
  \bSigma_\sigma(\by)
  &=\frac{\sigma^2}{1+\sigma^2}\mathbf U
  \mathbf U^\top.
\end{align}
Thus $m=1$ and $b=0$ suffice for every $d$,
even though $\bX$ has no density on $\R^D$
when $d<D$. In what follows, densities may
therefore be taken on the affine hull of the
support, in orthonormal coordinates on $\R^d$.

\begin{lemma}[Strongly log-concave distributions]
  \label{lem:cov-strong}
  If $P^*$ is $\lambda$-strongly log-concave
  for some $\lambda>0$, then \eqref{eq:cov}
  holds with $m=1\wedge\lambda$ and $b=0$.
\end{lemma}

Conditioning adds $\|\bx-\by\|^2/(2\sigma^2)$
to the potential. The conditional distribution
is therefore $(\lambda+\sigma^{-2})$-strongly
log-concave. The Brascamp--Lieb inequality
\citep{brascamp1976extensions} bounds the
conditional variance in every unit direction
by $(\lambda+\sigma^{-2})^{-1}$. No upper
bound on the Hessian of the potential is
needed here.

We next consider the two classes studied by
\citet[Sections~4.1 and~4.2]{arsenyan2025}
in their analysis of DDPMs. Both satisfy
\eqref{eq:cov} with $\eta=2$, for different
reasons.

\begin{lemma}[Sums of independent random vectors]
  \label{lem:cov-sum}
  Let $\bX=\bZ+\boldsymbol V$, where $\bZ$
  and $\boldsymbol V$ are independent random
  vectors in $\R^d$. Suppose that $\bZ$ has
  a positive $\lambda$-strongly log-concave
  density with an $M$-Lipschitz score and
  that the support of $\boldsymbol V$ has
  diameter at most $2R$. Then \eqref{eq:cov}
  holds with $\eta=2$, $m=1\wedge\lambda$
  and $2b=R^2(1\vee M)^2$.
\end{lemma}

If we also observed $\boldsymbol V$, we could
subtract it from $\bY_\sigma$ and apply the
preceding argument to $\bZ$. The additional
uncertainty comes from the variation of the
predictor as $\boldsymbol V$ ranges over its
support. As a function of $\boldsymbol V$, the
predictor has Lipschitz constant at most
$M\sigma^2/(1+M\sigma^2)$. Squaring this factor
explains why the additional variance is at
most of order $\sigma^4$ near zero.
The lemma covers, in particular, any finite
mixture of translates of the same
nondegenerate Gaussian distribution.

\begin{lemma}[Compactly supported
  semi-log-concave distributions]
  \label{lem:cov-compact}
  Suppose that the support of $P^*$ has
  diameter at most $2R$ and that its density
  $p$ is such that $-\log p(\bx)+M\|\bx\|^2/2$
  is convex for some $M\ge0$, with
  $-\log 0=+\infty$.
  Then \eqref{eq:cov} holds with $\eta=2$,
  $m=1$ and $2b=(1+M)\{1+(1+M)R^2\}$.
\end{lemma}

At low noise levels, the Gaussian likelihood
makes the conditional distribution strongly
log-concave as soon as $M\sigma^2<1$. At
higher noise levels, we use the fact that
every one-dimensional projection onto a unit
vector lies in an interval of length at most
$2R$. Its conditional variance is therefore
at most $R^2$, whatever the observation.

For instance, the uniform distribution on a
ball of radius $R$ centered at the origin in
$\R^D$ satisfies the lemma with $M=0$. Since
$\E\|\bX\|^2=DR^2/(D+2)$, \Cref{ass:moment}
holds whenever $R\le\sqrt{D+2}$, with equality
for the isotropic ball.

What happens if we replace the ball by its
boundary? At $\by=0$, all points on the
sphere have the same likelihood. Hence
$\bSigma_\sigma(0)=(R^2/D)\bfI_D$ for every
$\sigma>0$, whereas the bound in
\eqref{eq:cov} tends to zero. This example
illustrates a general restriction on the
support.

\begin{lemma}[Convexity of the support]
  \label{lem:cov-support}
  If $P^*$ satisfies \eqref{eq:cov}, then its
  support is convex.
\end{lemma}

To see why, take two points of the support.
As $\sigma$ tends to zero, the conditional
mean at either point converges to the point
itself. Since the Lipschitz bound tends to
one, the conditional mean at their midpoint
must converge to the midpoint as well.
Since the conditional variance tends to zero,
the midpoint belongs to the support. A closed
set containing the midpoint of each pair of
its points is convex.

For uniform distributions, the preceding two
lemmas give a complete characterization.

\begin{corollary}[Uniform distributions]
  \label{cor:cov-uniform}
  Let $K\subset\R^D$ be compact with positive
  volume relative to its affine hull, and let
  $P^*$ be uniform on $K$ with respect to this
  volume. Then \Cref{ass:cov} holds if and
  only if the support of $P^*$ is convex.
  In that case, if the support has diameter
  $2R$, we may take $\eta=2$, $m=1$ and
  $b=(1+R^2)/2$.
\end{corollary}

Indeed, a uniform distribution with convex
support has a log-concave density on its
affine hull, so \Cref{lem:cov-compact} applies
with $M=0$. The converse follows from
\Cref{lem:cov-support}. The distinction
between $K$ and the support matters. Adding
an isolated point in the same affine hull
can destroy the convexity of $K$ without
changing the uniform distribution.

All the examples satisfying \Cref{ass:cov}
so far admit $\eta=2$. To see why smaller
values are useful, consider a H\"older
perturbation of the log-density.

\begin{lemma}[Weakly log-concave distributions]
  \label{lem:cov-holder}
  Suppose that $p=\exp(-u+a)$, where $u$ is
  $\lambda$-strongly convex for $\lambda>0$
  and twice continuously differentiable in
  the interior of its domain. Suppose also
  that, for some $A\ge0$ and $0<\eta\le1$,
  \begin{align}
    |a(\bx)-a(\by)|
    &\le A\|\bx-\by\|^\eta
    \qquad\text{for all }\bx,\by\in\R^d.
\end{align}
  Then \eqref{eq:cov} holds with this $\eta$,
  $m=1\wedge\lambda$ and a constant $b$
  depending only on $\lambda$, $A$ and $\eta$.
\end{lemma}

This is the class of
\citet[Definition~1]{stephanovitch2026lipschitz}
in intrinsic coordinates. Without the factor
$e^a$, the conditional variance in any unit
direction is at most
$r_\sigma=(\lambda+\sigma^{-2})^{-1}$.
Proposition~11 of the same paper bounds the
conditional variance after perturbation by
$r_\sigma+\mathsf C r_\sigma^{1+\eta/2}$. This explains
the exponent in the second term of
\eqref{eq:cov}. The inclusion of the original
class of densities on $\R^D$ is strict, as
the Gaussian on a proper subspace shows.

\subsection{Integrating the estimated score}
\label{sec:score-integration}

Both samplers require a time integral of the
estimated score at a fixed position. For
exponential Heun the weight in the correction
is affine in time. We show how to evaluate
both integrals from endpoint values by
parametrizing a primitive of the score.

Fix a position and a seed and suppress them
in the notation. Write $a=s_{k+1}$, $h=h_k$
and let a dot denote differentiation in time
with the position and seed held fixed. For
exponential Euler, take a continuously
differentiable network $F_\theta$ and set
$\wt{\score}=F_\theta+\dot F_\theta$. Then
\begin{align}
  \int_0^h e^r\,\wt{\score}(a+r)\,\rmd r
  &=e^h F_\theta(a+h)-F_\theta(a).
\end{align}
Thus a step requires two evaluations of
$F_\theta$ with the same seed.

For exponential Heun, take a twice continuously
differentiable network $G_\theta$ and set
$F_\theta=G_\theta+\dot G_\theta$, again with
$\wt{\score}=F_\theta+\dot F_\theta$. The
preceding identity gives the predictor.
Integration by parts gives the second integral
\begin{align}
  \int_0^h e^r\Big(1-\frac rh\Big)
    \wt{\score}(a+r)\,\rmd r
  &=
    \frac{e^h G_\theta(a+h)-G_\theta(a)}h
    -F_\theta(a).
\end{align}
We apply this identity once at the initial
position with seed $\zeta_k$ and once at the
predicted position with seed $\zeta'_k$.
The values computed for the predictor can
be reused at the initial position. Neither
identity requires numerical quadrature.

For instance, given training observations
$\bX_1,\ldots,\bX_n$, draw independent times
$\tau_i$ uniformly on $[\delta,T]$ and
independent vectors $\bxi_i\sim\gamma^D$.
Take both samples independent of each other
and of the data. Put
$\bY_i=\alpha_{\tau_i}\bX_i+
\beta_{\tau_i}\bxi_i$. For a deterministic
network, the empirical denoising score
matching loss is
\begin{align}
  \mathcal L_n(\theta)
  &=\frac1n\sum_{i=1}^n
    \big\|\beta_{\tau_i}
    (F_\theta+\dot F_\theta)(\tau_i,\bY_i)
    +\bxi_i\big\|^2 .
\end{align}
For a randomized network one may also draw
independent seeds, one per observation.
The loss then uses the same seed in both terms
of $F_\theta+\dot F_\theta$. Training requires
time derivatives up to order two for Heun.
Since the loss averages over time and space,
it does not by itself ensure the pointwise
bounds in \eqref{eq:oracle}.


\section{Extended discussion of prior work}
\label{sec:extended-prior-work}

This section aims to put the error
bounds of \Cref{cor:rate-euler,cor:rate-heun}
in the context of existing results on
diffusion-based samplers. We first discuss
bounds on the Wasserstein distance between
the target distribution and the law of the
generated samples. We consider in turn
samplers based on discretizations of the
probability flow ODE and those based on
reverse diffusions. We then review some of
the bounds in relative entropy and total
variation obtained for probability flow
samplers. Although less directly comparable
with ours, these results provide a broader
perspective on the convergence guarantees
available for diffusion-based samplers.

\subsection{Wasserstein bounds for probability
  flows}
\label{sec:pw-wasserstein}

As in \Cref{sec:ddim-bounds}, we measure the
sampling error by $\wass_2(P,P^*)/\sqrt D$,
where $P$ denotes the output law of the
sampler. \Cref{tab:pw-comparison} summarizes
the bounds obtained in the most closely
related work on the joint contribution of
initialization, early stopping and
discretization to this error. We consider
these contributions together for two reasons.
First, their sum determines how many steps
suffice to achieve a prescribed accuracy at
inference time, provided that the score
estimation error is sufficiently small.
Second, these contributions are interdependent.
For instance, reducing the cutoff decreases
the early stopping error at the expense of
a potentially larger discretization error.

For several classes of target distributions,
the existing bounds on this joint contribution
are of order $K^{-1}$, up to logarithmic
factors. On the balanced grid,
\Cref{cor:rate-euler,cor:rate-heun} give
bounds of order $K^{-1}$ for exponential
Euler and $\sqrt D/K^2$ for exponential Heun.
We examine below the assumptions on the
target distribution and the estimated score
under which these bounds are established.

\begin{table}[htbp]
  \centering
  \caption{Bounds on $\wass_2(P,P^*)/\sqrt D$
    with the score estimation terms omitted.
    The middle column indicates where the
    score or velocity estimation error is
    controlled in the assumption analogous
    to \Cref{ass:oracle}.}
  \label{tab:pw-comparison}
  \smallskip
  \small
  \setlength{\tabcolsep}{4pt}
  \renewcommand{\arraystretch}{1.18}
  \begin{tabular}{@{}lll@{}}
    \toprule
    Method or reference & Error measured at
    & Joint contribution\\
    \midrule
    \cite{gao2025convergence} & Iterates
    & $\wt{\cO}(1/K)$\\
    \cite{kremling2025nonasymptotic} & Iterates
    & $\wt{\cO}(1/K)$\\
    \cite{stephanovitch2026lipschitz} & True marginals
    & $\cO(\log^2 K/K)$\\
    \cite{beyler2025convergence}, bounded support
    & True marginals
    & $\cO(R/\sqrt{\log K})$\\
    \cite{beyler2025convergence}, convolution
    & True marginals
    & $\cO(K^{-1/2}),\ \cO(K^{-2/3})$\\
    \midrule
    This paper, Exponential Euler & Iterates
    & $\cO(1/K)$\\
    This paper, Exponential Heun & Iterates 
    and predictors
    & $\cO(\sqrt D/K^2)$\\
    \bottomrule
  \end{tabular}

  \smallskip
  \begin{minipage}{.94\linewidth}
    \footnotesize
    The last two rows refer to the weaker
    formulation of \Cref{ass:oracle} discussed
    in the remark following
    \Cref{cor:rate-euler}.
    The notation $\wt{\cO}$ suppresses
    logarithmic factors. For Beyler and Bach,
    we optimize the bounds at fixed dimension
    and radius. For bounded support, the rate
    applies to both Euler and Heun. For a fixed
    Gaussian convolution variance, the two
    rates refer to Euler and Heun, respectively.
  \end{minipage}
\end{table}

The distinction between the two types of
error control in the middle column of
\Cref{tab:pw-comparison} originates from two
ways of decomposing the sampling error.
To see this, consider two particles starting
from the same draw from $P_T^*$. At a given
time, let $\bx$ and $\by$ denote their
positions under the true score $\score$ and
the estimated score $\wh{\score}$,
respectively. Suppressing the time argument,
we can write
\begin{align}
  \label{eq:score-est}
  \begin{aligned}
    \score(\bx)-\wh{\score}(\by)
    &= [\score(\bx)-\wh{\score}(\bx)]
    +[\wh{\score}(\bx)-\wh{\score}(\by)]\\
    &= [\score(\bx)-\score(\by)]
    +[\score(\by)-\wh{\score}(\by)].
  \end{aligned}
\end{align}
In the first line, the estimation error is
evaluated at $\bx$, hence under the true
marginal, as in the population training loss.
One then needs to control the variation of
the estimated score between $\bx$ and $\by$, 
which might be difficult or require additional
assumptions. For instance, the continuous-time 
bound of
\citet[Theorem~1]{benton2024error} depends
exponentially on the integral of the spatial
Lipschitz constant of the estimated velocity. 
Our analysis uses the second line of
\eqref{eq:score-est}. To control the
contribution of the first term to the growth
of the distance between the particles, an
upper bound on the largest eigenvalue of the
Jacobian of the true score $\score$ suffices. 
This is
precisely what \Cref{ass:cov} provides.
The distinction is particularly important
for singular targets. As the noise level
decreases, a large negative eigenvalue can
make the Lipschitz constant arbitrarily
large, even though it corresponds to rapid
contraction.

Using the second line of \eqref{eq:score-est}
also means that the estimation error must be
controlled at $\by$, the position of the
particle evolving under the estimated score.
For exponential Euler, it
suffices to control the bias and the centered
error in mean square at $\bZ_k^{\mathsf E}$
for each $s\in(s_{k+1},s_k]$. For exponential
Heun, analogous bounds are also needed at
the predicted endpoint. The pointwise
formulation of \Cref{ass:oracle} allows us
to cover both schemes under a common
condition that can be studied independently
of the sampler and the grid.

A second distinction concerns the dependence
of the estimation error on the noise level.
Both \citet{gao2025convergence} and
\citet{kremling2025nonasymptotic} assume a
uniform bound on the root mean squared error
over the discretization grid.
\citet{beyler2025convergence} and
\citet{stephanovitch2026lipschitz} allow
this bound to vary with time. Our analysis
explicitly accommodates errors growing as
$1/s$ as the remaining time $s$ approaches
zero. Finally, the analyses in
\Cref{tab:pw-comparison} differ in the
temporal regularity they require of the
score or velocity.
\citet{gao2025convergence} and
\citet{kremling2025nonasymptotic} impose
a Lipschitz condition in time on the true
score, whereas
\citet{stephanovitch2026lipschitz} 
requires temporal regularity of the
estimated velocity. Our schemes retain
the full time dependence of the estimated
score within each step. This eliminates the
discretization error associated with freezing
the time argument and dispenses with any
temporal regularity assumption on the
estimated score.

The results of
\citet[Table~1]{gao2025convergence} and
\citet[Theorem~6]{kremling2025nonasymptotic}
are particularly close to ours for exponential
Euler. Both analyses control the score error
at the iterates and obtain the same rate up
to logarithmic factors. \cite{gao2025convergence}
consider
strongly log-concave targets, while 
\cite{kremling2025nonasymptotic} 
allow the negative log-density to be
nonconvex at short distances. Furthermore, 
both assume that the target has a Lipschitz 
score. Our assumptions on the target are
substantially weaker. 

Among the works achieving the
rate $1/K$ up to logarithmic factors,
\citet{stephanovitch2026lipschitz} arguably
imposes the weakest assumptions on the
target distribution, allowing for the
H\"older perturbations of
\Cref{lem:cov-holder}. In Corollary~11,
they assume that
the estimated velocity inherits spatial and
temporal regularity bounds from the true
field. For the Euler scheme on a geometric
grid, their bound on the joint contribution
of the three errors contains an additional
factor $\log^2 K$ compared with that of
\Cref{cor:rate-euler}. Our bounds require
no Lipschitz condition on the estimated
score in either time or space and extend
to singular target distributions.

The comparison between Euler and Heun is
particularly instructive in the setting of
\citet{beyler2025convergence}. Under their
Assumption~1, the target distribution is
centered and supported in a ball of radius
$R>0$. This allows, for instance, the uniform
distribution on a sphere, which is excluded
by \Cref{lem:cov-support}. In addition, the
authors impose spatial Lipschitz bounds on
the estimated score and the corresponding
update maps. Optimizing the bounds in their
Propositions~10 and~11 over the time horizon
and the cutoff, we obtain, at fixed dimension
and radius, a joint contribution of order
$R/\sqrt{\log K}$ for both Euler and Heun.
This slow rate is due to the exponential
growth of the factor multiplying the
discretization error as the cutoff approaches
zero. Consequently, for either scheme, the
number of steps required by these bounds to
guarantee a normalized Wasserstein error of
at most $\epsilon$ grows exponentially in
$1/\epsilon^2$.

The situation is quite different under
Assumption~$1'$ of \citet{beyler2025convergence},
where the target is the convolution of a
bounded law with a non-degenerate isotropic
Gaussian distribution. Early stopping is then
unnecessary. Optimizing their bounds over the 
time horizon at fixed dimension and fixed $v$
gives rates of $K^{-1/2}$ and $K^{-2/3}$
for Euler and Heun, respectively. On this
common class of targets,
\Cref{cor:rate-euler,cor:rate-heun} give
rates of $K^{-1}$ and $K^{-2}$ for the
corresponding contributions.

On a related note, by restricting their
attention to Gaussian targets,
\citet{hurault2025score} obtain explicit
expressions for the leading terms of the
expected squared Wasserstein error,
accounting for both training and sampling.
In a follow-up work,
\citet{hurault2026geometry} exploit the
dependence of the discretization error on
the covariance spectrum to optimize the
noise and rescaling schedules. Their 
analysis of the deterministic Euler scheme 
yields a discretization error of order $1/K$. 
We obtain the same rate for exponential Euler
under substantially weaker assumptions.

Finally, \citet{brosse2026universal} study
the first-order EDM predictor, which is
closely related to the Euler discretization
of \eqref{eq:ode}, assuming only that the
target has a finite second moment. They
obtain a global discretization bound of
order $e^{\Lambda_K}/K$, where $\Lambda_K$
measures the amplification of errors by
the learned maps at low noise levels.
Deriving a convergence rate for the target
distribution itself would additionally
require controlling this amplification
factor as the initial and final noise levels
vary with $K$. This makes a direct comparison
with our results difficult.

\subsection{Comparison with reverse diffusions}

So far, we have discussed samplers based on
discretizations of the probability flow ODE.
It is also instructive to compare our results
with those obtained for discretizations of
the reverse diffusion, which underlies the
DDPM sampler. Indeed, the reverse diffusion
and the probability flow ODE have the same
marginals. It is therefore natural to compare
the accuracy of their discretizations for a
given number $K$ of steps. Throughout this
comparison, we keep the structural parameters
of the target fixed and normalize the
$\wass_2$ error by $\sqrt D$.

The results most closely related to ours
include those of
\citet[Theorem~4]{yu2025advancing} and
\citet[Theorems~2 and~3]{arsenyan2025},
which provide some of the sharpest bounds
available for reverse diffusions. Despite
the differences between the underlying
dynamics, both papers obtain, up to
logarithmic factors, the same rate $K^{-1}$
as our exponential Euler scheme for the
joint contribution of initialization,
early stopping (when used) and discretization.
Moreover, the dependence on the bias and
the centered fluctuations of the score
estimator in \citet{arsenyan2025} coincides,
up to logarithmic factors, with that in
\Cref{cor:rate-euler}.

Compared with \citet{yu2025advancing}, our
results hold under considerably weaker
assumptions on the target distribution.
Their analysis is restricted to smooth,
strongly log-concave targets, whereas
ours accommodates both singular and
multimodal distributions. Another important
difference concerns the information required
at each step of the sampler. Their accelerated
scheme relies on estimates of the Hessian
of the log-density.
Our exponential Euler scheme requires time
integrals of the score but no spatial
derivatives. As explained in
\Cref{sec:score-integration}, a suitable
parametrization of the score estimator allows
us to compute these integrals exactly using
only two evaluations of a neural network per
step. This can be considerably cheaper than
evaluating higher-order spatial derivatives,
particularly in high dimensions.

Relative to \citet{arsenyan2025}, the
contributions of the present work are
threefold. First, we extend the class of
admissible target distributions by allowing
any $\eta\in(0,2]$ in \Cref{ass:cov}.
The two classes considered in
\citep{arsenyan2025} correspond to the case
$\eta=2$, as shown in
\Cref{sec:conditional-covariance}.
Second, we relax the uniform bounds on the
bias and the standard deviation of the
randomized score estimator, allowing both
quantities to grow as the noise level
decreases or the norm of the spatial input
increases. Remarkably, these two extensions
preserve, up to logarithmic factors, the
dependence of the error bound on $K$.
Third, we extend the analysis to exponential
Heun, improving the joint contribution of
initialization, early stopping and
discretization from order $K^{-1}$ to
order $K^{-2}$ at fixed dimension, while
preserving the order of the contribution
of score estimation.

Related results have also been obtained for
diffusion flow matching.
\citet[Theorem~4]{gentiloni2026diffusion}
consider a stochastic interpolant based on
Brownian bridges. Under moment, regularity
and weak log-concavity assumptions on the
coupling of the endpoint distributions,
they obtain a bound
whose discretization term is of order
$D/\sqrt K$. As in our analysis, the drift
estimation error is controlled at the
iterates of the sampler.

\subsection{Bounds in relative entropy
  and total variation}

We conclude this section by discussing
convergence guarantees obtained in relative
entropy and total variation. Two difficulties
arise when comparing these results with ours.
First, a small error in one distance need
not imply a small error in another. Second,
many of the available bounds concern the
distance to the distribution $P_\delta^*$
at a positive noise level rather than to
the target distribution $P^*$ itself.
The distinction is particularly important
for singular targets, for which even an
arbitrarily small amount of Gaussian noise
can produce a distribution mutually singular
with $P^*$.

Consider, for instance, the standard Gaussian
distribution $P^*$ on a $d$-dimensional
linear subspace of $\R^D$, with $d<D$.
For every $\delta>0$, we have
\begin{align}
  \label{eq:pw-subspace}
  \wass_2(P_\delta^*,P^*)
  &=\beta_\delta\sqrt{D-d},
  \qquad
  \operatorname{TV}(P_\delta^*,P^*)=1 .
\end{align}
Indeed, orthogonal projection onto the
subspace transports $P_\delta^*$ to $P^*$
and minimizes the displacement of each
point. The mean squared displacement is
$\beta_\delta^2(D-d)$. On the other hand,
the subspace has probability one under
$P^*$ and zero under $P_\delta^*$.
Thus, even an exact sample from $P_\delta^*$
incurs the maximal total variation error
with respect to $P^*$, and the relative
entropy is infinite in either direction.

Conversely, a small total variation error
alone provides no guarantee of accuracy in
Wasserstein distance. For instance, moving
a fraction $\rho$ of a point mass over a
distance $R$ incurs an error of $\rho$ in
total variation and $R\sqrt\rho$ in
$\wass_2$. Additional control of the tails
is therefore needed to deduce a Wasserstein
bound from a total variation bound.

The choice of distance can also affect the
assumptions on the target distribution and
the estimated drift, even when analyzing
the same sampler. A particularly instructive
example is provided by
\citet[Theorems~1 and~4]{gentiloni2026diffusion}
in the context of Brownian diffusion flow
matching. For relative entropy, they control
the drift estimation error under the true
marginals, whereas for $\wass_2$ they control
it at the iterates of the sampler. Neither
result requires early stopping. However,
the Wasserstein bound requires additional
regularity and weak log-concavity of the
coupling of the endpoint distributions.

For sufficiently regular targets, several
works establish convergence guarantees
directly for $P^*$.
\citet{chen2023restoration} obtain a relative
entropy bound for DDIM-type samplers with
exact scores and initialization from the
exact terminal distribution. In the case
of estimated scores,
\citet{chen2023probability} obtain a total
variation bound by combining a discretization
of the probability flow ODE with a stochastic
Langevin corrector.

For the approximation of $P_\delta^*$ at a
positive noise level, several deterministic
samplers achieve high orders of accuracy
in total variation. As in
\Cref{tab:pw-comparison}, we summarize in
\Cref{tab:pw-tv} the available bounds after
omitting the terms due to score estimation.
An important difference from the results
discussed in \Cref{sec:pw-wasserstein}
concerns the assumptions on the estimated
score. Many of the analyses in
\Cref{tab:pw-tv} require either accurate
estimation of the Jacobian of the score or
bounds on higher-order derivatives of the
estimated score.

\begin{table}[htbp]
  \centering
  \caption{Total variation bounds at a
    positive noise level, with the score
    estimation terms omitted. The middle
    column indicates the conditions imposed
    on the estimated score in addition to
    its accuracy.}
  \label{tab:pw-tv}
  \smallskip
  \small
  \setlength{\tabcolsep}{3pt}
  \renewcommand{\arraystretch}{1.18}
  \begin{tabular}{@{}lll@{}}
    \toprule
    Reference & Additional control
      & Error bound\\
    \midrule
    \citet{li2024sharp}
      & Jacobian error
      & $\wt{\cO}(D/K)$\\
    \citet{tang2026adaptivity}
      & Jacobian and inner product errors
      & $\wt{\cO}((d+\log D)/K)$\\
    \citet{li2024accelerating}
      & Jacobian error
      & $\wt{\cO}(D^6/K^2)$\\
    \citet{li2025faster}
      & Jacobian error at inner stages
      & $\wt{\cO}(D^{p+2}/K^p)$\\
    \citet{huang2025convergence}
      & Bounded derivatives up to order $p+1$
      & $\cO(h^p)$\\
    \citet{huang2025fast}
      & Two bounded spatial derivatives
      & $\cO(h_{\max}^p)$\\
    \bottomrule
  \end{tabular}

  \smallskip
  \begin{minipage}{.94\linewidth}
    \footnotesize
    Here $K$ denotes the number of outer
    steps and $\wt{\cO}$ suppresses
    logarithmic factors. The order $p$ is
    fixed in the last three rows. The last
    two rows report the discretization
    error at fixed dimension, time horizon
    and cutoff, with $h$ and $h_{\max}$
    denoting the uniform and maximal step
    sizes, respectively.
  \end{minipage}
\end{table}

In comparison, \Cref{ass:oracle} concerns
only the values of the estimated score
and imposes no conditions on its derivatives.
Furthermore, the same assumption suffices
for both our first- and second-order schemes.
It should be borne in mind, however, that
the pointwise bounds in \Cref{ass:oracle}
are more demanding in some respects than
bounds on the mean squared error under the
true marginals.

As in the case of Wasserstein bounds, the
computational cost of a single step varies
across methods. For instance, the order-$p$
sampler of \citet{li2025faster} requires
$\cO(pK\log K)$ score evaluations for $K$
steps. Another noteworthy feature of
\Cref{tab:pw-tv} is the dependence on the
dimension. In the bound of
\citet{tang2026adaptivity}, the ambient
dimension $D$ enters only logarithmically,
while $d$ measures the growth of the covering
numbers of the support of the target
distribution. Our bounds retain a dependence
on the ambient dimension even for targets
supported on lower-dimensional subspaces.

Finally, both our results and those in
\Cref{tab:pw-tv} take the accuracy of the
trained model as given. A complementary
question is how the sampling error decreases
with the size $n$ of the training sample.
An important contribution in this direction
is due to \citet{oko2023diffusion}, who
establish nearly minimax optimal rates of
estimation in total variation and in
Wasserstein distance of order one for
diffusion models trained by denoising score
matching. In particular, for a class of
compactly supported densities of Besov
smoothness $\beta$, they obtain an expected
total variation error of order
$n^{-\beta/(2\beta+D)}$, up to logarithmic
factors.

More recently, \citet{cai2025minimax}
established the same rate for a sampler
based on the probability flow ODE, under
the assumption that the target distribution
is sub-Gaussian and has a $\beta$-H\"older
density, with $0<\beta\le2$. Their result
relies on a regularized score estimator and
a sufficiently large number of sampling
steps. A different perspective is offered
by \citet{dupuis2025algorithm}, who relate
the gap between the empirical and population
score matching losses to the properties of
the data and the training dynamics.
\section{Proof of the Wasserstein bound}
\label{sec:proof_euler}

To prove \Cref{thm:main}, we couple the
exponential Euler iterates with an exact
trajectory of \eqref{eq:ode} and bound their
mean squared distance at successive grid
points. In \Cref{sec:ee-notation}, we decompose
the error after one step and derive bounds on
the Hessian of the log-density that we will
use repeatedly throughout the proof.
In \Cref{sec:ee-moments}, we bound the second
moments of the position and velocity along the
exact trajectory. We use the first estimate in
\Cref{sec:ee-score} to control the score
estimation error and the second in
\Cref{sec:ee-local} to quantify the error due
to freezing the position. In
\Cref{sec:ee-propagation}, we examine how much
a single step can amplify the error inherited
from earlier steps. Finally, in
\Cref{sec:ee-recursion}, we combine these
estimates, solve the resulting recursion and
account for initialization and early
stopping.

\subsection{Notation and Hessian bounds}
\label{sec:ee-notation}

Fix a grid $0=t_0<\cdots<t_K=T-\delta$. Write
$s_k=T-t_k$, $h_k=t_{k+1}-t_k$, $\mathcal I_k =
[t_k,t_{k+1}]$ and abbreviate
$\alpha_k=\alpha_{s_k}$ and $\beta_k=\beta_{s_k}$
when the subscript is a grid index. Throughout
this proof, we write $\bZ_k$ and
$\gridR$ for $\bZ_k^{\mathsf E}$ and
$\gridR^{\mathsf E}$, respectively.

Let $\bY_t$ denote the exact reverse ODE
trajectory at elapsed time $t$, started from
$\bY_0\sim P_T^*$. Thus $\bY_t\sim P_{T-t}^*$.
Couple $\bY_0$ with the sampler initialization
$\bZ_0\sim\gamma^D$ as in
\eqref{eq:initialization_bound} below, and take
this pair independently of the oracle draws. Set
\begin{align}
  \bDelta_k&=\bY_{t_k}-\bZ_k,\qquad
  x_k=\|\bDelta_k\|_{\Ltwo},\qquad
  \mathcal F_k=\sigma(\bY_0,\bZ_0,\zeta_0,
    \ldots,\zeta_{k-1}).
\end{align}
The exact trajectory and $\bZ_k$ are
$\mathcal F_k$-measurable, and the fresh draw
$\zeta_k$ is independent of $\mathcal F_k$.

To derive a recursion for $x_k$, we subtract the
update \eqref{eq:ddim} from the
variation-of-constants formula for the exact ODE
trajectory, obtaining
\begin{align}
  \bDelta_{k+1}
  &=\bY_{t_{k+1}}-\bZ_{k+1}
  =e^{h_k}(\bY_{t_k}-\bZ_k)
  +\int_{\mathcal I_k} e^{t_{k+1}-t}
  \bigl[\score(T-t,\bY_t)
  -\wt{\score}_k(T-t,\bZ_k)\bigr]\,\rmd t.
\end{align}
To separate the three contributions to this error,
we add and subtract the true score at $\bY_{t_k}$
and at $\bZ_k$, both at the same remaining time
$T-t$. To do this, we set
\begin{align}
  \bU_k(t)
  &=\score(T-t,\bY_{t_k})-\score(T-t,\bZ_k),
  \label{def:Uk}\\
  \boldsymbol E_k(t)
  &=\wt{\score}_k(T-t,\bZ_k)-\score(T-t,\bZ_k),
  \label{def:Zetak}\\
  \bV_k(t)
  &=\score(T-t,\bY_t)-\score(T-t,\bY_{t_k})
  \label{def:Vk}
\end{align}
and use the fact that
$\score(T-t,\bY_t) -\wt{\score}_k(T-t,\bZ_k) =
\bU_k(t) - \boldsymbol E_k(t) + \bV_k(t)$.
This leads to
\begin{align}
  \bDelta_{k+1}
  &= e^{h_k}\bDelta_k
  +\int_{\mathcal I_k} e^{t_{k+1}-t}
  \bigl(\bU_k(t)
  -\boldsymbol E_k(t)
  +\bV_k(t)\bigr)\,\rmd t.
\end{align}
Here $\bU_k$ measures propagation of the current
error, $\boldsymbol E_k$ is the score estimation
error, and $\bV_k$ is the error from freezing the
spatial input along the exact trajectory.

\paragraph{Hessian bounds.}
Both $\bU_k(t)$ and $\bV_k(t)$ compare the score
at two positions at the same noise level. For
$\bV_k(t)$, it will suffice to bound the operator
norm of the Hessian of $\log\pi_s$. For
$\bU_k(t)$, we will need separate bounds on its
smallest and largest eigenvalues. The Gaussian
convolution identity gives, for $s>0$,
\begin{align}
  {\rm D}\score(s,\by)
  &=-\frac{1}{\beta_s^2}\bfI_D
  +\frac{\alpha_s^2}{\beta_s^4}
  \operatorname{Cov}(\bX\mid
    \alpha_s\bX+\beta_s\bxi=\by).
\end{align}
The conditional covariance is positive
semidefinite, which gives the lower Hessian bound.
For the upper bound, apply \eqref{eq:cov} with
$\sigma=\beta_s/\alpha_s$ and observation
$\by/\alpha_s$. The first covariance term combines
with the negative identity term to give
\begin{align}
  -\frac{1}{\beta_s^2}
  +\frac{\alpha_s^2}{\beta_s^2(
    \alpha_s^2+m\beta_s^2)}
  &=-\frac{m}{m+(1-m)\alpha_s^2}.
\end{align}
For the perturbation, $\alpha_s^2+\beta_s^2=1$
gives $\sigma^2/(1+\sigma^2)=\beta_s^2$, so its
contribution is
\begin{align}
  \frac{\alpha_s^2}{\beta_s^4}\,
  \eta b\,(\beta_s^2)^{1+\eta/2}
  &=\eta b\,\alpha_s^2\beta_s^{\eta-2}.
\end{align}
Consequently,
\begin{align}
  -\frac{1}{\beta_s^2}\bfI_D
  &\preccurlyeq {\rm D}\score(s,\by)
  \preccurlyeq
  \left[-\frac{m}{m+(1-m)\alpha_s^2}
  +\eta b\,\alpha_s^2\beta_s^{\eta-2}\right]\bfI_D.
  \label{eq:score_hessian_refined}
\end{align}
Since the Hessian is symmetric, its eigenvalues
are real. Furthermore,
\eqref{eq:score_hessian_refined} implies that its
negative eigenvalues have magnitude at most
$\beta_s^{-2}$, and its positive eigenvalues are
at most $\eta b\,\alpha_s^2\beta_s^{\eta-2}$.
Hence
\begin{align}
  \|{\rm D}\score(s,\by)\|_{\rm op}
  &\le \max\!\left\{\beta_s^{-2},
  \eta b\,\alpha_s^2\beta_s^{\eta-2}\right\}.
  \label{eq:score_lipschitz_refined}
\end{align}
On $[\delta,T]$, the Hessian bound is uniform and
$s\mapsto\score(s,0)$ is continuous. The score
therefore has at most linear growth in space,
uniformly on this interval. Moreover, since
$1/s\le1/\delta$ for every $s\in[\delta,T]$, the
oracle bounds in \eqref{eq:oracle} also have at
most linear growth in space, uniformly over this
interval. Conditioning on $\mathcal F_k$, we may
apply these bounds at the input $\bZ_k$, since
$\zeta_k$ is independent of $\mathcal F_k$.
Together with Minkowski's integral inequality in
\eqref{eq:ddim}, this gives $\bZ_k\in L^2$ at
every step by induction and justifies the
conditional integrations below.

\subsection{Moments of the exact trajectory}
\label{sec:ee-moments}

When we apply \eqref{eq:oracle} at the numerical
iterate $\bZ_k$, we need to control its
$L^2$-norm. Since $\bZ_k=\bY_{t_k}-\bDelta_k$, it
suffices to bound $\|\bY_{t_k}\|_{\Ltwo}$ and keep
track of $x_k$. To control $\bV_k(t)$, we also
need to know how far the exact trajectory can move
during a step. We therefore bound the second
moments of both the position and the velocity.

\begin{lemma}
  Under \Cref{ass:moment}, for every
  $t\in[0,T-\delta]$ and $s=T-t$,
  \begin{align}
    \|\bY_t\|_{\Ltwo}
    &\le\sqrt D,
    \qquad
    \|\bY_t+\score(s,\bY_t)\|_{\Ltwo}
    \le\sqrt D\,\frac{\alpha_s}{\beta_s}.
    \label{eq:score_velocity_moments}
  \end{align}
\end{lemma}

\begin{proof}
  Let $\bW=\alpha_s\bX+\beta_s\bxi$, where
  $(\bX,\bxi)\sim P^*\otimes\gamma^D$. Since
  $\bW \stackrel{\text{law}}{=} \bY_t$,
  \begin{align}
    \E\|\bY_t\|^2
    &=\alpha_s^2\E\|\bX\|^2+\beta_s^2D
    \le D.
  \end{align}
  To prove the second inequality in
  \eqref{eq:score_velocity_moments}, we use that
  $\bY_t+\score(s,\bY_t)$ and $\bW+\score(s,\bW)$
  have the same distribution, and, hence, the same
  second moment. Differentiating the Gaussian
  convolution defining $\pi_s$ gives
  $\score(s,\bW) =
  -\beta_s^{-1}\E[\bxi\mid\bW]$.
  Using $\alpha_s^2+\beta_s^2=1$, we obtain
  \begin{align}
    \bW+\score(s,\bW)
    &=\E\left[
    \alpha_s\bX
    +\left(\beta_s-\beta_s^{-1}\right)\bxi
    \,\middle|\,\bW\right]
    =\frac{\alpha_s}{\beta_s}\E\left[
    \beta_s\bX-\alpha_s\bxi
    \mid \bW\right].
    \label{eq:ee_velocity_identity}
  \end{align}
  Conditional Jensen's inequality, independence
  and \Cref{ass:moment} yield
  \begin{align}
    \E\|\bW+\score(s,\bW)\|^2
    &\le(\alpha_s/\beta_s)^2\,\E\left\|\beta_s
    \bX-\alpha_s\bxi\right\|^2
    \\
    &=(\alpha_s/\beta_s)^2\,\left(\beta_s^2
    \E\|\bX\|^2 + {\alpha_s^2}D \right)
    \le(\alpha_s/\beta_s)^2\, D.
  \end{align}
  Taking square roots completes the proof.
\end{proof}

\subsection{Score estimation error}
\label{sec:ee-score}

Of the three terms introduced in
\Cref{sec:ee-notation}, only the score estimation
error $\boldsymbol E_k(t)$ depends on the new seed
$\zeta_k$. We first show that its centered part is
orthogonal to the other contributions to the error
at the end of the step. For every
$t\in[t_k,t_{k+1}]$, set $\overline{\boldsymbol E}_k(t) =
\E[\boldsymbol E_k(t)\mid\mathcal F_k]$ and consider
the orthogonal
decomposition in $L^2$
\begin{align}
  \boldsymbol E_k(t)
  &=\underbrace{\overline{\boldsymbol E}_k(t)}
  _{\text{conditional bias}}
  +\underbrace{\boldsymbol E_k(t)
  -\overline{\boldsymbol E}_k(t)}
  _{\text{centered fluctuation}}.
  \label{eq:orthogonal_decomposition}
\end{align}
Indeed, for every $\mathcal F_k$-measurable
square-integrable random vector $\bW$,
\begin{align}
  \E\big\langle\bW,\boldsymbol E_k(t)
  -\overline{\boldsymbol E}_k(t)
    \big\rangle
  =\E\big\langle\bW,\E\big[
  \boldsymbol E_k(t)-\overline{\boldsymbol E}_k(t)
  \mid\mathcal F_k\big]\big\rangle=0.
\end{align}
By conditional Fubini, this orthogonality is
preserved after integration against the
exponential weight.
Before bounding the $L_2$ norm of
the conditional bias and the centered fluctuation,
we need two simple inequalities that will be used
several times. The first controls the spatial
factor in \eqref{eq:oracle}. The second accounts
for the factor $1/s$ when we integrate over the
step.

Since $\bZ_k$ is $\mathcal F_k$-measurable and
$\zeta_k$ is independent of $\mathcal F_k$, we may
apply \eqref{eq:oracle} conditionally at the input
$\bZ_k$. By Minkowski's inequality and
\eqref{eq:score_velocity_moments},
\begin{align}
  \big\|\sqrt D+\kappa\|\bZ_k\|\big\|_{\Ltwo}
  &\le\sqrt D+\kappa\|\bZ_k\|_{\Ltwo}
  \\
  &\le\sqrt D+\kappa
  \bigl(\|\bY_{t_k}\|_{\Ltwo}+x_k\bigr)
  \\
  &\le(1+\kappa)\sqrt D+\kappa x_k.
  \label{eq:oracle_growth}
\end{align}
\paragraph{Integration over a step.}
For convenience, write
\begin{align}
  p_k&=({e^{h_k}-1})/{h_k}.
  \label{eq:def_pk}
\end{align}
Recall that, by \eqref{eq:log-grid},
$\ell_k =\log\frac{s_k}{s_{k+1}}
  =\int_{s_{k+1}}^{s_k}\frac{\rmd s}{s}$.
Since $s\mapsto e^{s-s_{k+1}}$ is increasing and
$s\mapsto1/s$ is decreasing, Chebyshev's integral
inequality for oppositely monotone functions
yields
\begin{align}
  \int_{\mathcal I_k}
  \frac{e^{t_{k+1}-t}}{T-t}\,\rmd t
  &\le\frac1{h_k}
  \bigg(\int_{\mathcal I_{k}}
  e^{t_{k+1}-t}\,\rmd t\bigg)
  \bigg(\int_{\mathcal I_k}
  \frac{\rmd t}{T-t}\bigg)
  =\frac{e^{h_k}-1}{h_k}\ell_k
  =p_k\ell_k.
  \label{eq:weighted_log_step}
\end{align}
\paragraph{Bias and variance.}
The next estimate also applies at the predicted position
in the second stage of exponential Heun. We therefore
allow the position, the information available before
drawing the seed and the weight in the integral to vary.

\begin{lemma}[Integrated score estimation error]
  \label{lem:integrated_score}
  Suppose that \Cref{ass:oracle} holds. Let $\bZ$ be an
  $\mathcal F$-measurable square-integrable random vector
  and let the seed $\zeta$ be independent of $\mathcal F$.
  For a deterministic, nonnegative integrable weight $w$
  on $\mathcal I_k$, put
  \begin{align}
    \boldsymbol E(t)
    &=\wt{\score}(T-t,\bZ,\zeta)-\score(T-t,\bZ),
    \qquad
    \boldsymbol B(t)=\E[\boldsymbol E(t)\mid\mathcal F],\\
    G(\bZ)&=\big\|\sqrt D+\kappa\|\bZ\|\big\|_{\Ltwo},
    \qquad L_w=\int_{\mathcal I_k}\frac{w(t)}{T-t}\,\rmd t.
  \end{align}
  Then
  \begin{align}
    \left\|\int_{\mathcal I_k}w(t)\boldsymbol B(t)\,\rmd t\right\|_{\Ltwo}
    &\le\eb G(\bZ)L_w,\quad
    \left\|\int_{\mathcal I_k}w(t)
    \bigl(\boldsymbol E(t)-\boldsymbol B(t)\bigr)\,\rmd t\right\|_{\Ltwo}
    \le\ev G(\bZ)L_w.
  \end{align}
  The second integral has a conditional mean zero given $\mathcal F$.
\end{lemma}

\begin{proof}
  By independence, we may apply \eqref{eq:oracle}
  conditionally on $\mathcal F$. Since the true score
  at $\bZ$ cancels upon centering, we obtain almost surely
  \begin{align}
    \|\boldsymbol B(t)\|&\le
    \frac{\eb}{T-t}\bigl(\sqrt D+\kappa\|\bZ\|\bigr),
    \label{eq:pointwise_bias}\\
    \E\bigl[\|\boldsymbol E(t)-\boldsymbol B(t)\|^2
       \mid\mathcal F\bigr]
    &\le\frac{(\ev)^2}{(T-t)^2}
       \bigl(\sqrt D+\kappa\|\bZ\|\bigr)^2.
    \label{eq:pointwise_variance}
  \end{align}
  Taking the $L^2$-norm in the first inequality and
  expectations followed by square roots in the second
  gives the bounds $\eb G(\bZ)/(T-t)$ and
  $\ev G(\bZ)/(T-t)$, respectively. Minkowski's integral
  inequality yields the two estimates. Conditional Fubini
  gives the centering property.
\end{proof}

For exponential Euler we take $\mathcal F=\mathcal F_k$,
$\bZ=\bZ_k$ and $w(t)=e^{t_{k+1}-t}$. By
\eqref{eq:oracle_growth} and \eqref{eq:weighted_log_step},
\Cref{lem:integrated_score} gives
\begin{align}
  \left\|\int_{\mathcal I_k}e^{t_{k+1}-t}
  \overline{\boldsymbol E}_k(t)\,\rmd t\right\|_{\Ltwo}
  &\le p_k\ell_k\eb\bigl((1+\kappa)\sqrt D+\kappa x_k\bigr),
  \label{eq:integrated_bias}\\
  \left\|\int_{\mathcal I_k}e^{t_{k+1}-t}
  \bigl(\boldsymbol E_k(t)-\overline{\boldsymbol E}_k(t)\bigr)
  \,\rmd t\right\|_{\Ltwo}
  &\le p_k\ell_k\ev\bigl((1+\kappa)\sqrt D+\kappa x_k\bigr).
  \label{eq:integrated_variance}
\end{align}
The argument allows for arbitrary dependence
between score evaluations within the same step,
since the same realization of $\zeta_k$ is used
throughout the integral.

\subsection{Local discretization error}
\label{sec:ee-local}

Suppose that we start a step of exponential Euler
at $\bY_{t_k}$ and use the true score. The only
error then comes from holding the position fixed
during the step. To bound it, we first relate
$\|\bV_k(t)\|_{\Ltwo}$ to the displacement of the
exact trajectory since $t_k$. The velocity
estimate in \eqref{eq:score_velocity_moments}
gives a factor $t-t_k$, which yields a factor
$h_k^2$ upon integration.

\begin{lemma}
  Under Assumptions~\ref{ass:moment}
  and~\ref{ass:cov}, for every
  $0\le t_k<t_{k+1}<T$, we have
  \begin{align}
    \left\|\int_{\mathcal I_k} e^{t_{k+1}-t}
    \bV_k(t)\,\rmd t\right\|_{\Ltwo}
    &\le\frac{(b+2)}{4}
    \frac{h_k^2\alpha_{k+1}}{\beta_{k+1}^3}\sqrt D.
    \label{eq:teal_refined}
  \end{align}
\end{lemma}

\begin{proof}
  Recall that $\bV_k(t)
  =\score(T-t,\bY_t)-\score(T-t,\bY_{t_k})$. We
  first derive a uniform bound on the spatial
  Lipschitz constant of the score. By
  \eqref{eq:score_hessian_refined} and the
  symmetry of the Hessian,
  \begin{align}
    \|{\rm D}\score(s,\by)\|_{\rm op}
    &\le\frac1{\beta_s^2}
    +\eta b\alpha_s^2\beta_s^{\eta-2}
    =\frac1{\beta_s^2}
    \bigl(1+\eta b\alpha_s^2\beta_s^\eta\bigr).
    \label{eq:score_lipschitz_eta}
  \end{align}
  Since $0<\eta\le2$, the function
  $u\mapsto u^{\eta/2}$ is concave. Its tangent at
  $u=1$ therefore gives $
    \beta_s^\eta
    =(1-\alpha_s^2)^{\eta/2}
    \le1-\frac{\eta}{2}\alpha_s^2$. 
  Consequently,
  \begin{align}
    \eta\alpha_s^2\beta_s^\eta
    &\le\eta\alpha_s^2
    \left(1-\frac{\eta}{2}\alpha_s^2\right)
    =\frac12-\frac12(1-\eta\alpha_s^2)^2
    \le\frac12.
    \label{eq:eta_uniform}
  \end{align}
  Combining \eqref{eq:score_lipschitz_eta} and
  \eqref{eq:eta_uniform} yields
  \begin{align}
    \|{\rm D}\score(s,\by)\|_{\rm op}
    &\le\frac{1+b/2}{\beta_s^2}.
    \label{eq:score_lipschitz_uniform}
  \end{align}
  Applying the fundamental theorem of calculus
  along the segment joining $\bY_{t_k}$ and
  $\bY_t$, we obtain
  \begin{align}
    \bV_k(t)
    &=\int_0^1{\rm D}\score\bigl(
    T-t,\bY_{t_k}+u(\bY_t-\bY_{t_k})\bigr)
    (\bY_t-\bY_{t_k})\,\rmd u.
  \end{align}
  It follows from
  \eqref{eq:score_lipschitz_uniform} that
  \begin{align}
    \|\bV_k(t)\|_{\Ltwo}
    &\le\frac{1+b/2}{\beta_{T-t}^2}
    \|\bY_t-\bY_{t_k}\|_{\Ltwo}.
    \label{eq:teal_lipschitz}
  \end{align}
  We next bound the increments of the exact
  trajectory. By \eqref{eq:ode}, Minkowski's
  integral inequality and the velocity estimate in
  \eqref{eq:score_velocity_moments},
  \begin{align}
    \|\bY_t-\bY_{t_k}\|_{\Ltwo}
    &=\left\|\int_{t_k}^t
    \bigl[\bY_r+\score(T-r,\bY_r)\bigr]\,\rmd r
    \right\|_{\Ltwo}
    \le\int_{t_k}^t
    \|\bY_r+\score(T-r,\bY_r)\|_{\Ltwo}\,\rmd r
    \\
    &\le\sqrt D\int_{t_k}^t
    \frac{\alpha_{T-r}}{\beta_{T-r}}\,\rmd r
    \le\sqrt D\,(t-t_k)
    \frac{\alpha_{T-t}}{\beta_{T-t}},
    \label{eq:ode_increment}
  \end{align}
  where the last inequality follows from the
  monotonicity of
  $r\mapsto\alpha_{T-r}/\beta_{T-r}$.

  Substituting \eqref{eq:ode_increment} into
  \eqref{eq:teal_lipschitz}, we get
  \begin{align}
    \|\bV_k(t)\|_{\Ltwo}
    &\le\left(1+\frac b2\right)\sqrt D\,
    (t-t_k)\frac{\alpha_{T-t}}{\beta_{T-t}^3}.
    \label{eq:teal_pointwise}
  \end{align}
  Observe that, for every $t\in[t_k,t_{k+1}]$,
  \begin{align}
    e^{t_{k+1}-t}\alpha_{T-t}
    &=e^{t_{k+1}-t}e^{-(T-t)}
    =\alpha_{k+1},
    \qquad
    \beta_{T-t}\ge\beta_{k+1}.
  \end{align}
  Hence, applying Minkowski's integral inequality
  once more,
  \begin{align}
    \left\|\int_{\mathcal I_k} e^{t_{k+1}-t}
    \bV_k(t)\,\rmd t\right\|_{\Ltwo}
    &\le\int_{\mathcal I_k} e^{t_{k+1}-t}
    \|\bV_k(t)\|_{\Ltwo}\,\rmd t
    \\
    &\le\left(1+\frac b2\right)\sqrt D
    \int_{\mathcal I_k}
    (t-t_k)\frac{e^{t_{k+1}-t}\alpha_{T-t}}
    {\beta_{T-t}^3}\,\rmd t
    \\
    &\le\left(1+\frac b2\right)\sqrt D\,
    \frac{\alpha_{k+1}}{\beta_{k+1}^3}
    \int_{\mathcal I_k} (t-t_k)\,\rmd t
    \\
    &=\frac{(b+2)}{4}
    \frac{h_k^2\alpha_{k+1}}{\beta_{k+1}^3}\sqrt D.
  \end{align}
  This completes the proof.
\end{proof}

\subsection{Error propagation}
\label{sec:ee-propagation}

We now apply the same exponential Euler step with
the true score to two different starting points,
$\bY_{t_k}$ and $\bZ_k$. To see how their distance
changes, we must consider the term
$e^{h_k}\bDelta_k$ together with the weighted
integral of $\bU_k(t)$. Bounding their norms
separately would lose the cancellation between
these two terms.

We first isolate the property of the Hessian that
is needed for this cancellation. Put
  \begin{align}
    q(s)
    &=\frac{(1-m)\alpha_s^2}{m+(1-m)\alpha_s^2}
    +\eta b\alpha_s^2\beta_s^{\eta-2},\qquad
    \label{eq:def_q}
    I_k
    =\int_{s_{k+1}}^{s_k}q(s)\,\rmd s,
  \end{align}
and $a_k=1+p_kI_k$. Since
\begin{align}
  -\frac{m}{m+(1-m)\alpha_s^2}
  &=-1+\frac{(1-m)\alpha_s^2}{m+(1-m)\alpha_s^2},
\end{align}
the upper Hessian bound in \eqref{eq:score_hessian_refined}
is $(-1+q(s))\bfI_D$. Both Hessian bounds are
preserved by averaging, a fact we will use for both schemes.

\begin{lemma}[Propagation of a displacement]
  \label{lem:propagation_matrix}
  Suppose that \eqref{eq:grid} holds and that the
  measurable family of symmetric matrices $\bfH_k(t)$
  satisfies, for $t\in\mathcal I_k$,
  \begin{align}
    -\beta_{T-t}^{-2}\bfI_D
    &\preccurlyeq\bfH_k(t)
    \preccurlyeq(-1+q(T-t))\bfI_D.
    \label{eq:matrix_envelope}
  \end{align}
  Then the matrix
  \begin{align}
    \bfM_k&=e^{h_k}\bfI_D+
    \int_{\mathcal I_k}e^{t_{k+1}-t}\bfH_k(t)\,\rmd t
    \label{eq:propagation_matrix}
  \end{align}
  satisfies $\|\bfM_k\|_{\rm op}\le a_k$. The same
  conclusion holds almost surely for random matrices
  satisfying \eqref{eq:matrix_envelope} almost surely.
\end{lemma}

\begin{proof}
  The matrix $\bfM_k$ is symmetric. We bound its
  smallest and largest eigenvalues separately.

  \paragraph{Lower bound.}
  By the lower bound in
  \eqref{eq:matrix_envelope},
  \begin{align}
    \lambda_{\min}(\bfM_k)
    &\ge e^{h_k}
    -\int_{\mathcal I_k}
    \frac{e^{t_{k+1}-t}}{\beta_{T-t}^2}\,\rmd t
    \\
    &=e^{h_k}
    -\int_{s_{k+1}}^{s_k}
    e^{s-s_{k+1}}
    \left(1+\frac1{e^{2s}-1}\right)\rmd s
    \\
    &=1-\int_{s_{k+1}}^{s_k}
    \frac{e^{s-s_{k+1}}}{e^{2s}-1}\,\rmd s.
    \label{eq:magenta_lower}
  \end{align}
  Since $e^{2s}-1=2e^s\sinh(s)\ge2se^s$,
  \begin{align}
    \frac{e^{s-s_{k+1}}}{e^{2s}-1}
    &\le\frac{e^{-s_{k+1}}}{2s}
    \le\frac1{2s}.
  \end{align}
  It follows from \eqref{eq:grid} that
  \begin{align}
    \lambda_{\min}(\bfM_k)
    &\ge1-\frac12\int_{s_{k+1}}^{s_k}
    \frac{\rmd s}{s}
    =1-\frac12\log\bigg(1+
      \frac{h_k}{s_{k+1}}\bigg)
    \ge1-\frac12\log 51>-1.
    \label{eq:magenta_lower_bound}
  \end{align}
  \paragraph{Upper bound.}
  The upper bound in \eqref{eq:matrix_envelope} gives
  \begin{align}
    \lambda_{\max}(\bfM_k)
    &\le e^{h_k}
    +\int_{s_{k+1}}^{s_k}
    e^{s-s_{k+1}}\bigl(-1+q(s)\bigr)\,\rmd s
    =1+\int_{s_{k+1}}^{s_k}
    e^{s-s_{k+1}}q(s)\,\rmd s.
    \label{eq:magenta_upper}
  \end{align}
  Since $0<\eta\le2$, both terms defining $q(s)$
  are nonnegative and nonincreasing in $s$. On the
  other hand, $s\mapsto e^{s-s_{k+1}}$ is
  increasing. Chebyshev's integral inequality for
  oppositely monotone functions therefore gives
  \begin{align}
    \int_{s_{k+1}}^{s_k}e^{s-s_{k+1}}q(s)\,\rmd s
    &\le\frac1{h_k}
    \bigg(\int_{s_{k+1}}^{s_k}
    e^{s-s_{k+1}}\,\rmd s\bigg)
    \bigg(\int_{s_{k+1}}^{s_k}q(s)\,\rmd s\bigg)
    = p_kI_k. \label{eq:weighted_propagation}
  \end{align}
  Combining the lower and upper eigenvalue bounds
  yields
  \begin{align}
    -\bfI_D \prec\bfM_k
    &\preccurlyeq(1+p_kI_k)\bfI_D
    =a_k\bfI_D.
  \end{align}
  Since $q(s)\ge0$ and $p_k>0$, we have
  $a_k=1+p_kI_k\ge1$. By symmetry of $\bfM_k$,
  $\|\bfM_k\|_{\rm op} \le \max\{1,a_k\}=a_k$.
\end{proof}

\paragraph{Application to exponential Euler.}
  Recall that
  $\bDelta_k =\bY_{t_k}-\bZ_k$ and $\bU_k(t) =
  \score(T-t,\bY_{t_k}) -\score(T-t,\bZ_k)$.
  By the fundamental theorem of calculus along
  the segment joining $\bZ_k$ and $\bY_{t_k}$,
  \begin{align}
    \bU_k(t)
    &=\int_0^1{\rm D}\score
    \bigl(T-t,\bZ_k+u\bDelta_k\bigr)
      \bDelta_k\,\rmd u.
  \end{align}
  The average of the Hessians along this segment
  satisfies \eqref{eq:matrix_envelope}. Taking this
  average for $\bfH_k(t)$ in \Cref{lem:propagation_matrix}
  and using $\bU_k(t)=\bfH_k(t)\bDelta_k$, we obtain
  \begin{align}
    \left\|e^{h_k}\bDelta_k+
    \int_{\mathcal I_k} e^{t_{k+1}-t}
    \bU_k(t)\,\rmd t\right\|_{\Ltwo}
    &=\|\bfM_k\bDelta_k\|_{\Ltwo}
    \le a_k\|\bDelta_k\|_{\Ltwo}
    =a_kx_k.
    \label{eq:magenta_refined}
  \end{align}
  Here we used the almost sure bound
  $\|\bfM_k\bDelta_k\|\le a_k\|\bDelta_k\|$
  before taking the $L^2$-norm.
%
%

\paragraph{Accumulated propagation.}
When we iterate the error bound, the factors $a_k$
will enter through their product. To control this
product, we first bound the sum of the integrals
$I_k$ uniformly over all choices of the grid and
its endpoints. Since
\begin{align}
  q(s)
  &=\frac{\rmd}{\rmd s}
  \left[
  -\frac12\log\bigl(m+(1-m)\alpha_s^2\bigr)
  +b\beta_s^\eta
  \right],
\end{align}
we obtain
\begin{align}
  \sum_{k=0}^{K-1}I_k
  &=\sum_{k=0}^{K-1}
  \int_{s_{k+1}}^{s_k}q(s)\,\rmd s
  =\int_\delta^Tq(s)\,\rmd s
  \\
  &=\frac12\log
  \frac{m+(1-m)\alpha_\delta^2}
  {m+(1-m)\alpha_T^2}
  +b(\beta_T^\eta-\beta_\delta^\eta)
  \le\frac12\log\frac1m+b.
  \label{eq:sum_I}
\end{align}
\subsection{Application to the error recursion}
\label{sec:ee-recursion}

We return to the decomposition obtained in
\Cref{sec:ee-notation}. Our first task is to bound
$x_{k+1}^2$ in terms of $x_k$. We use
orthogonality before applying the triangle
inequality so that the squared norms of the
centered fluctuations will add up over the steps.

Recall that
\begin{align}
  \bDelta_{k+1}
  &=e^{h_k}\bDelta_k
  +\int_{\mathcal I_k} e^{t_{k+1}-t}
  \bigl(\bU_k(t)
  -\boldsymbol E_k(t)
  +\bV_k(t)\bigr)\,\rmd t.
\end{align}
Since $\bDelta_k$, $\bU_k(t)$ and $\bV_k(t)$ are
$\mathcal F_k$-measurable, the orthogonal
decomposition \eqref{eq:orthogonal_decomposition}
and conditional Fubini give
\begin{align}
  x_{k+1}^2
  &=\big\|\E[\bDelta_{k+1}\mid\mathcal F_k]
    \big\|_{\Ltwo}^2
  +\big\|\bDelta_{k+1}
  -\E[\bDelta_{k+1}\mid\mathcal F_k]\big\|_{\Ltwo}^2
  \\
  &=\bigg\|e^{h_k}\bDelta_k
  +\int_{\mathcal I_k} e^{t_{k+1}-t}
  \bigl(\bU_k(t)
  -\overline{\boldsymbol E}_k(t)
  +\bV_k(t)\bigr)\,\rmd t
  \bigg\|_{\Ltwo}^2
  \\
  &\quad+
  \left\|\int_{\mathcal I_k} e^{t_{k+1}-t}
  \bigl(\boldsymbol E_k(t)
  -\overline{\boldsymbol E}_k(t)\bigr)
  \,\rmd t\right\|_{\Ltwo}^2.
  \label{eq:orthogonal_recursion}
\end{align}
Applying the triangle inequality to the first term
in \eqref{eq:orthogonal_recursion} and using
\eqref{eq:magenta_refined},
\eqref{eq:integrated_bias},
\eqref{eq:integrated_variance} and
\eqref{eq:teal_refined}, we obtain
\begin{align}
  x_{k+1}^2
  &\le\bigg[
  a_kx_k
  +p_k\ell_k\eb
  \bigl((1+\kappa)\sqrt D+\kappa x_k\bigr) +
  \frac{(b+2)}{4}
  \frac{h_k^2\alpha_{k+1}}{\beta_{k+1}^3}\sqrt D
  \bigg]^2
  \\
  &\quad+
  p_k^2\ell_k^2(\ev)^2
  \bigl((1+\kappa)\sqrt D+\kappa x_k\bigr)^2.
  \label{eq:recursion_colored}
\end{align}
Collecting the terms involving $x_k$ gives
\begin{align}
  x_{k+1}^2
  &\le\bigg[
  \bigl(a_k+p_k\ell_k\kappa\eb\bigr)x_k +
  \sqrt D\bigg(
  \frac{(b+2)}{4}
  \frac{h_k^2\alpha_{k+1}}{\beta_{k+1}^3}
  +p_k\ell_k(1+\kappa)\eb
  \bigg)\bigg]^2
  \\
  &\quad+p_k^2\ell_k^2(\ev)^2
  \bigl((1+\kappa)\sqrt D+\kappa x_k\bigr)^2.
\end{align}
The dependence of the score error on $\bZ_k$
introduces $x_k$ into both the bias and the
variance terms. To prepare for iteration, we
collect their contributions to the growth of $x_k$
in a single exponential factor.

The following scalar inequality will also be used for
the Heun scheme. The parameter $u$ collects the terms
that multiply the current error in the first square,
while $v$ controls the centered fluctuation.

\begin{lemma}[A scalar inequality for one step]
  \label{lem:scalar_step}
  Let $0<h\le1$, $p=(e^h-1)/h$ and
  $u,v,x,d,c,\kappa\ge0$. Then
  \begin{align}
    \big[(1+pu)x+d\big]^2+p^2v^2(\kappa x+c)^2
    &\le e^{2u+h^2+2\kappa^2v^2}
    \big[(x+d)^2+4c^2v^2\big].
    \label{eq:common_scalar}
  \end{align}
\end{lemma}

\begin{proof}
  Since $0<h\le1$, the exponential series gives
  \begin{align}
    1\le p&=1+\sum_{j=2}^{\infty}\frac{h^{j-1}}{j!}
    \le1+(e-2)h\le1+h\le2.
    \label{eq:common_p}
  \end{align}
  \paragraph{Deterministic contribution.}
  Using $p\le1+h$ and Young's inequality, we obtain
  \begin{align}
    1+pu&\le1+u+hu\le1+u+\tfrac12u^2+\tfrac12h^2
    \le e^{u+h^2/2}.
  \end{align}
  Since $d\ge0$ and the exponential factor is at least
  one, it follows that
  \begin{align}
    \big[(1+pu)x+d\big]^2&\le e^{2u+h^2}(x+d)^2.
    \label{eq:deterministic_contribution}
  \end{align}
  \paragraph{Variance contribution.}
  To obtain the coefficient $2$ of $\kappa^2v^2$
  in the exponent in \eqref{eq:common_scalar}, we need a
  sharper bound on $p^2$ than the one that follows from
  $p\le2$. Using the power series
  of the hyperbolic sine and $(2j+1)!\ge6^j j!$,
  we obtain
  \begin{align}
    p
    &=e^{h/2}
    \frac{\sinh(h/2)}{h/2}
    =e^{h/2}\sum_{j=0}^{\infty}
    \frac{(h/2)^{2j}}{(2j+1)!}
    \le e^{h/2}\sum_{j=0}^{\infty}
    \frac{(h^2/24)^j}{j!}
    =e^{h/2+h^2/24}.
  \end{align}
  Consequently,
  \begin{align}
    p^2
    &\le e^{h+h^2/12}
    =e^{h^2}
    \exp\left\{h-\frac{11}{12}h^2\right\}
    \le e^{h^2+3/11}
    \le\frac43e^{h^2},
    \label{eq:pk_squared}
  \end{align}
  where we used $\max_{h\ge0}(h-11h^2/12)=3/11$.

  Young's inequality gives
  $(\kappa x+c)^2\le\tfrac32\kappa^2x^2+3c^2$.
  Combining this with \eqref{eq:pk_squared} yields
  \begin{align}
    p^2v^2(\kappa x+c)^2
    &\le e^{h^2}v^2(2\kappa^2x^2+4c^2).
    \label{eq:variance_contribution}
  \end{align}
  \paragraph{Combining the estimates.}
  Adding \eqref{eq:deterministic_contribution} and
  \eqref{eq:variance_contribution} and using $u\ge0$
  and $x^2\le(x+d)^2$, we bound the left-hand side
  of \eqref{eq:common_scalar} by
  \begin{align}
    e^{2u+h^2}\big[(1+2\kappa^2v^2)(x+d)^2+4c^2v^2\big].
  \end{align}
  The claim follows from $1+2\kappa^2v^2\le e^{2\kappa^2v^2}$.
\end{proof}

We now apply this estimate to exponential Euler.
\begin{lemma}[One-step error bound]
  \label{lem:one_step_error}
  Under the assumptions of \Cref{thm:main}, set
  \begin{align}
    d_k
    &=\sqrt D\bigg(
    \frac{(b+2)}{4}
    \frac{h_k^2\alpha_{k+1}}{\beta_{k+1}^3}
    +2(1+\kappa)\ell_k\eb
    \bigg).
    \label{eq:def_dk}
  \end{align}
  Then, for every $0\le k<K$,
  \begin{align}
    x_{k+1}^2
    &\le\exp\left\{
    2I_k+h_k^2
    +2\ell_k\kappa\eb
    +2\ell_k^2\kappa^2(\ev)^2
    \right\}\\
    &\quad{}\times
    \left[(x_k+d_k)^2
    +4\ell_k^2(1+\kappa)^2D(\ev)^2\right].
    \label{eq:effective_recursion}
  \end{align}
\end{lemma}

\begin{proof}
  Recall that $a_k=1+p_kI_k$. By \eqref{eq:common_p}
  we have $p_k\le2$.
  Collecting the terms involving $x_k$ in
  \eqref{eq:recursion_colored} and using $p_k\le2$
  for the additive bias, we obtain
  \begin{align}
    x_{k+1}^2
    &\le\left[
    \bigl(1+p_k(I_k+\ell_k\kappa\eb)\bigr)x_k+d_k
    \right]^2 + p_k^2\ell_k^2(\ev)^2
    \bigl(\kappa x_k+(1+\kappa)\sqrt D\bigr)^2.
    \label{eq:scalar_recursion}
  \end{align}
  Apply \Cref{lem:scalar_step} with $h=h_k$, $x=x_k$,
  $d=d_k$, $u=I_k+\ell_k\kappa\eb$,
  $v=\ell_k\ev$ and $c=(1+\kappa)\sqrt D$.
  This proves \eqref{eq:effective_recursion}.
\end{proof}

To pass from one step to $K$ steps, we first
divide by the product of the exponential factors
in \eqref{eq:effective_recursion}. We can then add
the bounds on the bias and the local
discretization error. For the centered
fluctuations, we add the squares of the bounds
before taking the square root.

\begin{lemma}[Accumulation of errors]
  \label{lem:common_accumulation}
  Let $x_k,\lambda_k,d_k,v_k$ be nonnegative numbers
  such that,
  \begin{align}
    x_{k+1}&\le e^{\lambda_k}
    \Big(\sqrt{x_k^2+v_k^2}+d_k\Big),
    \qquad \text{for}\quad 0\le k<K.
    \label{eq:common_recursion}
  \end{align}
  Define the accumulated factor by
  \begin{align}
    \Gamma_k&=\exp\bigg\{\sum_{j<k}\lambda_j\bigg\},
    \qquad \Gamma_0=1.
    \label{eq:def_Gamma}
  \end{align}
  Then
  \begin{align}
    \frac{x_k}{\Gamma_k}
    &\le x_0+\sum_{j<k}d_j+
    \Bigg(\sum_{j<k}v_j^2\Bigg)^{1/2},
    \qquad 0\le k\le K.
    \label{eq:unrolled_recursion}
  \end{align}
\end{lemma}

\begin{proof}
  Since $\Gamma_{k+1}=e^{\lambda_k}\Gamma_k$
  and $\Gamma_k\ge1$, dividing \eqref{eq:common_recursion}
  by $\Gamma_{k+1}$ gives
  \begin{align}
    \frac{x_{k+1}}{\Gamma_{k+1}}
    &\le\sqrt{\Big(\frac{x_k}{\Gamma_k}\Big)^2+v_k^2}+d_k.
    \label{eq:normalized_recursion}
  \end{align}
  We proceed by induction. The case $k=0$ is immediate.
  If \eqref{eq:unrolled_recursion} holds at step $k$,
  we substitute it into \eqref{eq:normalized_recursion}
  and use the triangle inequality in $\mathbb R^2$,
  \begin{align}
    \sqrt{(a+b)^2+c^2}&\le a+\sqrt{b^2+c^2},
    \qquad a,b,c\ge0.
    \label{eq:common_triangle}
  \end{align}
  Taking $a=x_0+\sum_{j<k}d_j$,
  $b=(\sum_{j<k}v_j^2)^{1/2}$ and $c=v_k$ gives
  \eqref{eq:unrolled_recursion} at step $k+1$.
\end{proof}

We apply this lemma with the coefficients obtained
for exponential Euler.
\begin{lemma}[Accumulated error for exponential Euler]
  \label{lem:accumulated_errors}
  Under the assumptions of \Cref{thm:main},
  \begin{align}
    \frac{x_K}{\sqrt D}
    &\le\frac{\exp\left\{
    b+\frac12\gridS+\kappa\eb L
    +\kappa^2(\ev)^2Q_K
    \right\}}{\sqrt m}\\
    &\quad{}\times
    \left[
    \frac{x_0}{\sqrt D}
    +\frac{(b+2)}{4}\gridR
    +2(1+\kappa)
    \bigl(\eb L+\ev\sqrt{Q_K}\bigr)
    \right].
    \label{eq:final_coupling_bound}
  \end{align}
\end{lemma}

\begin{proof}
  Taking square roots in \eqref{eq:effective_recursion}
  and applying \eqref{eq:common_triangle} to move $d_k$
  outside the square root gives \eqref{eq:common_recursion}
  with $d_k$ as in \eqref{eq:def_dk} and
  \begin{align}
    \lambda_k&=I_k+\frac{h_k^2}{2}
    +\ell_k\kappa\eb+\ell_k^2\kappa^2(\ev)^2,
    \qquad v_k=2(1+\kappa)\sqrt D\,\ell_k\ev.
    \label{eq:ee_accumulation_data}
  \end{align}
  By \Cref{lem:common_accumulation}, it remains to
  bound the accumulated propagation and
  discretization errors. By \eqref{eq:sum_I} and
  \eqref{eq:log-grid},
  \begin{align}
    \Gamma_K
    &=\exp\left\{
    \sum_{k=0}^{K-1}I_k
    +\frac12\gridS
    +\kappa\eb L
    +\kappa^2(\ev)^2Q_K
    \right\}
    \\
    &\le\frac1{\sqrt m}
    \exp\left\{
    b+\frac12\gridS
    +\kappa\eb L
    +\kappa^2(\ev)^2Q_K
    \right\}.
    \label{eq:effective_propagation_product}
  \end{align}
  Moreover, by \eqref{eq:def_dk},
  \eqref{eq:log-grid} and \eqref{eq:two-defects},
  \begin{align}
    \sum_{k=0}^{K-1}d_k
    &=\sqrt D\left[
    \frac{b+2}{4}
    \sum_{k=0}^{K-1}
    \frac{h_k^2\alpha_{k+1}}{\beta_{k+1}^3}
    +2(1+\kappa)\eb
    \sum_{k=0}^{K-1}\ell_k
    \right]
    \\
    &=\sqrt D\left[
    \frac{(b+2)}{4}\gridR
    +2(1+\kappa)\eb L
    \right].
    \label{eq:accumulated_bias_discretization}
  \end{align}
  Substituting these estimates into
  \eqref{eq:unrolled_recursion} at $k=K$, using
  $\sum_{k=0}^{K-1}\ell_k^2=Q_K$ and dividing by
  $\sqrt D$ proves the claim.
\end{proof}

\Cref{lem:accumulated_errors} bounds $x_K$ in
terms of the initial discrepancy $x_0$. To
complete the proof, we first choose a coupling of
$P_T^*$ and $\gamma^D$ to bound $x_0$. We then
compare $P_\delta^*$, the law of the exact
trajectory at the last grid point, with $P^*$.

\paragraph{Initialization error.}
Let $(\bX,\bxi)\sim P^*\otimes\gamma^D$,
independently of the oracle draws. We couple the
initial states by setting $ \bY_0 = \alpha_T\bX+\beta_T\bxi$ and $\bZ_0 = \bxi$.
By independence, \Cref{ass:moment}
and
$\alpha_T^2+\beta_T^2=1$,
\begin{align}
  x_0^2
  &=\E\|\bY_0-\bZ_0\|^2
  =\E\|\alpha_T\bX+(\beta_T-1)\bxi\|^2
  =\alpha_T^2\E\|\bX\|^2+(1-\beta_T)^2D
  \\
  &\le D\bigl(\alpha_T^2+(1-\beta_T)^2\bigr)
  =2D(1-\beta_T)
  =\frac{2D\alpha_T^2}{1+\beta_T}
  \le2De^{-2T}.\label{eq:initialization_bound}
\end{align}
\paragraph{Early stopping error.}
Using the coupling of $P_\delta^*$ and $P^*$
induced by
$(\alpha_\delta\bX+\beta_\delta\bxi,\bX)$, we
obtain
\begin{align}
  \wass_2^2(P_\delta^*,P^*)
  &\le\E\|\alpha_\delta\bX+\beta_\delta\bxi-\bX\|^2
  =(1-\alpha_\delta)^2\E\|\bX\|^2+\beta_\delta^2D
  \\
  &\le D\bigl((1-\alpha_\delta)^2
    +\beta_\delta^2\bigr)
  =2D(1-\alpha_\delta)
  =2D(1-e^{-\delta})
  \le2D\delta.\label{eq:early_stopping_bound}
\end{align}
\paragraph{Conclusion.}
Since $\bZ_K\sim\outlawE$ and
$\bY_{t_K}\sim P_\delta^*$, we have
\begin{align}
  \wass_2(\outlawE,P_\delta^*)
  &\le\|\bZ_K-\bY_{t_K}\|_{\Ltwo}
  =x_K.
\end{align}
By the triangle inequality and
\eqref{eq:early_stopping_bound},
\begin{align}
  \frac{\wass_2(\outlawE,P^*)}{\sqrt D}
  &\le\frac{\wass_2(\outlawE,P_\delta^*)}{\sqrt D}
  +\frac{\wass_2(P_\delta^*,P^*)}{\sqrt D}
  \le\frac{x_K}{\sqrt D}+\sqrt{2\delta}.
\end{align}
Combining \eqref{eq:final_coupling_bound} and
\eqref{eq:initialization_bound}, we obtain
\begin{align}
  \frac{\wass_2(\outlawE,P^*)}{\sqrt D}
  &\le\sqrt{2\delta}
  +\frac{\exp\left\{
  b+\frac12\gridS+\kappa\eb L
  +\kappa^2(\ev)^2Q_K
  \right\}}{\sqrt m}
  \\
  &\quad\times\left[
  \sqrt2\,e^{-T}
  +\frac{(b+2)}{4}\gridR
  +2(1+\kappa)
  \bigl(\eb L+\ev\sqrt{Q_K}\bigr)
  \right].
\end{align}
This proves the claim of \Cref{thm:main}.

\section{Conclusion}

We studied the problem of sampling from a
target distribution using two discretizations
of the probability flow ODE, exponential Euler
and exponential Heun, with possibly randomized
score estimators. We introduced a condition on
the conditional covariance of the target given
a noisy observation (\Cref{ass:cov}), which
accommodates both singular and multimodal
distributions. Under this condition, we derived
nonasymptotic bounds on the Wasserstein
distance of order two between the target and
the distribution of the generated samples
(\Cref{thm:main,thm:heun}), allowing the score
estimation error to grow linearly in the
spatial variable and inversely with the
remaining time.

The explicit dependence of these bounds on
the time grid allowed us to construct a grid
that simultaneously achieves the optimal
orders for all four grid sums
(\Cref{cor:ddim-common}). With suitable choices
of the time horizon and the cutoff,
\Cref{cor:rate-euler,cor:rate-heun} yield, at
fixed dimension, bounds of order $K^{-1}$ and
$K^{-2}$ for the joint contribution of
initialization, early stopping, and
discretization to the sampling error of
exponential Euler and exponential Heun,
respectively. For both schemes, we also
quantified the additional error incurred by
replacing the expectation of a randomized
score estimator by a single, potentially
considerably cheaper, evaluation.

\section*{Use of generative AI}

The authors formulated the research questions
and developed the main ideas of this work.
They wrote the manuscript with assistance
from ChatGPT in drafting and copy-editing
individual passages. The authors wrote the
proof of \Cref{thm:main} for exponential Euler
and used ChatGPT to copy-edit it. ChatGPT
proposed the balanced time grid defined
implicitly by \eqref{eq:grid-balanced},
produced the figures and derived the proof
of \Cref{thm:heun} for exponential Heun.
The authors carefully reviewed and checked
all material generated by ChatGPT, rewrote
substantial portions of it and take full
responsibility for the entire paper.

\section*{Acknowledgments} 
This work was supported by Hi! PARIS and received government 
funding managed by the Agence Nationale de la Recherche under 
the France 2030 program, reference (ANR-23-IACL-0005), 
as well as 
by ERC grant SAGMOS (grant agreement No.\ 101201229).

\bibliography{bibliography}

\newpage
\appendix
\etocdepthtag.toc{appendices}

\begingroup
\etocsettagdepth{main}{none}
\etocsettagdepth{appendices}{subsection}
\etocsettocstyle{\section*{Contents of the appendices}}{}
\tableofcontents
\endgroup

\section{Proofs for the choice of the time grid}
\label{app:ddim-grid}

\newenvironment{gridproof}[1]{%
  \par\addvspace{\medskipamount}
  \noindent\textbf{Proof of \Cref{#1}.}%
  \enspace\ignorespaces
}{%
  \unskip\nobreak\hfill$\square$\par
  \addvspace{\medskipamount}
}

The construction of the balanced grid controls
the integral of each weight over a step. In
the discretization sums, however, the weight
is evaluated at the end of the step, where
it is largest. To compare the two quantities,
we use a property shared by the balanced,
geometric and arithmetic--geometric grids
under the conditions of \Cref{cor:grid}.
On each of these grids, both $h_k$ and
$\ell_k$ are at most one. These bounds imply
\eqref{eq:grid}, since
$h_k/s_{k+1}=e^{\ell_k}-1\le e-1<2$.

We treat the two schemes together, taking
$p=1$ for exponential Euler and $p=2$ for
exponential Heun. Write
$R_{K,1}=\gridR^{\mathsf E}$ and
$R_{K,2}=\gridR^{\mathsf H}$. With the weights
of \Cref{sec:ddim-grid}, we have
\begin{align}
  R_{K,p}
  &=\sum_{k<K}\big[h_k w_p(s_{k+1})\big]^{p+1},
  \qquad
  w_p(s)=\left(\frac{e^{-s}}
  {(1-e^{-2s})^{p+1/2}}\right)^{1/(p+1)}.
\end{align}
Consider a step from $v=s_k$ to $u=s_{k+1}$.
If $h_k\le1$ and $\ell_k\le1$, then
$v-u\le1$ and $v/u\le e<3$.
Since $s\mapsto1-e^{-2s}$ is concave and
vanishes at zero, we obtain
\begin{align}
  \frac{w_p(u)}{w_p(v)}
  &=e^{(v-u)/(p+1)}
  \left(\frac{1-e^{-2v}}{1-e^{-2u}}\right)^{
    (p+1/2)/(p+1)}
  \le e^{1/(p+1)}3^{(p+1/2)/(p+1)}<4.
\end{align}
Thus, writing $I_{k,p}$ for the integral of
$w_p$ over this step, we have
\begin{align}
  \label{eq:grid-step-integral}
  I_{k,p}
  &=\int_{s_{k+1}}^{s_k} w_p(s)\,\rmd s
  \le h_k w_p(s_{k+1})\le 4I_{k,p}.
\end{align}
The first inequality uses only monotonicity.
In particular, on any grid, H\"older's
inequality gives
\begin{align}
  R_{K,p}&\ge\sum_{k<K}I_{k,p}^{p+1}
  \ge\frac{1}{K^p}
  \left(\int_\delta^T w_p(s)\,\rmd s\right)^{p+1}.
\end{align}
This proves \eqref{eq:grid-lower}. For
$\delta\le1/2$ and $T\ge1$, the integral is
at least $\int_{1/2}^1 w_p(s)\,\rmd s>0$.
It is also bounded above uniformly, as will
follow from the estimate on $w_p$ below.

\begin{gridproof}{cor:ddim-common}
  Put $B(s)=(1-e^{-s/3})^{1/6}$. The three
  terms of $\Psi$ in \eqref{eq:grid-coordinate}
  are increasing. By \eqref{eq:grid-balanced},
  their increments over any one step satisfy
  \begin{align}
    \frac{h_k}{T-\delta}+\frac{\ell_k}{L}
    +B(s_k)-B(s_{k+1})
    &=\frac{2+B(T)-B(\delta)}{K}\le\frac3K.
\end{align}
  Each increment is therefore at most $3/K$.
  Since $K\ge3\max\{T,L\}$, we have $h_k\le1$
  and $\ell_k\le1$. In particular,
  $h_k/s_{k+1}=e^{\ell_k}-1\le e-1<2$,
  which proves \eqref{eq:grid}. Moreover,
  \begin{align}
    \gridS
    &\le\frac{3(T-\delta)}K\sum_{k<K}h_k
    =\frac{3(T-\delta)^2}K,
    \qquad
    Q_K\le\frac{3L}K\sum_{k<K}\ell_k
    =\frac{3L^2}K.
\end{align}

  It remains to use the bound on the third
  increment. Since $w_1(s)/w_2(s)$ equals
  $e^{-s/6}(1-e^{-2s})^{1/12}$, we have
  \begin{align}
    w_1(s)&\le w_2(s)
    =\frac{e^{-s/3}}{(1-e^{-2s})^{5/6}}
    \le\frac{e^{-s/3}}{(1-e^{-s/3})^{5/6}}
    =18B'(s).
\end{align}
  In particular, both weights have integral
  at most $18$ over $(0,\infty)$. On each
  step, $I_{k,p}\le18[B(s_k)-B(s_{k+1})]
  \le54/K$. By \eqref{eq:grid-step-integral},
  \begin{align}
    R_{K,p}
    &\le 4^{p+1}\sum_{k<K}I_{k,p}^{p+1}
    \le 4^{p+1}\left(\frac{54}{K}\right)^p
    \int_\delta^T w_p(s)\,\rmd s.
\end{align}
  This proves \eqref{eq:common-orders}.
\end{gridproof}

\begin{gridproof}{cor:rate-euler,cor:rate-heun}
  Write $a=\log K$. The choice $T=pa$ and
  $\delta=K^{-2p}$ makes both $e^{-T}$ and
  $\sqrt\delta$ equal to $K^{-p}$. Moreover,
  $L=2pa+\log(pa)\le5a$. Since $15\log K\le K$
  for $K\ge64$, \Cref{cor:ddim-common} applies
  to both choices of endpoints. It gives
  \begin{align}
    \sqrt{\gridS}&\le2\sqrt3\,\frac{a}{\sqrt K},
    \qquad
    \sqrt{Q_K}\le5\sqrt3\,\frac{a}{\sqrt K},
    \qquad R_{K,p}\le\frac{\mathsf C}{K^p}
\end{align}
  for a universal constant $\mathsf C$.

  To check the dependence on the score
  estimator, put $E_K=(\eb+\ev/\sqrt K)a$.
  The term common to both error bounds
  satisfies
  \begin{align}
    \eb L+\ev\sqrt{Q_K}&\le5\sqrt3\,E_K.
\end{align}
  By \eqref{eq:oracle-budget}, $\kappa E_K\le A$.
  Hence $\kappa\eb L\le5A$ and
  $\kappa^2(\ev)^2 Q_K\le75A^2$.
  For Euler, $T=a$, so \eqref{eq:common-orders}
  gives $\gridS/2\le3a^2/(2K)\le3/2$.
  Thus the exponent in \eqref{eq:main} is at
  most $b+3/2+5A+75A^2$. Substitution gives
  \eqref{eq:rate-euler}.

  For Heun, we also need to bound $J_K$ in
  \eqref{eq:heun-coefficients}. Since
  $(\eb+\ev)/\sqrt K\le\eb+\ev/\sqrt K$,
  we obtain
  \begin{align}
    J_K&=M\left(\sqrt{\gridS}
    +\tfrac12\sqrt{Q_K}\right)
    +\kappa(\eb+\ev)\sqrt{Q_K}
    \le\frac{9\sqrt3}{2}M\frac{a}{\sqrt K}
    +5\sqrt3\,A .
\end{align}
  Thus $J_K$ is bounded in terms of $b$ and
  $A$ alone. Since $C_{\mathsf H}R_{K,2}\le
  \mathsf C C_{\mathsf H}/K^2$, the bound
  in \eqref{eq:main-heun} now gives
  \eqref{eq:rates-common}. In both
  corollaries the constant depends only on
  $m,b,\kappa$ and $A$.
\end{gridproof}

\begin{gridproof}{cor:grid}
  We keep $a=\log K$ and $\delta=K^{-2p}$,
  but now allow the horizon $T$ to vary.
  Throughout this proof, $x\asymp y$ means
  that $cy\le x\le\mathsf C y$ for positive
  universal constants $c$ and $\mathsf C$.
  Since $1<T\le K/(5a)$, we have
  \begin{align}
    T-\delta&\asymp T,\qquad
    2a\le L=2pa+\log T\le5a.
\end{align}
  We shall use the weight
  $\rho_p(s)=w_p(s)^{p+1}$, so that a step
  of length $h$ ending at $s$ contributes
  $h^{p+1}\rho_p(s)$ to $R_{K,p}$. Since
  $1-e^{-2s}$ is comparable to $s$ on
  $(0,1]$ and bounded away from zero on
  $[1,\infty)$, we have
  \begin{align}
    \label{eq:grid-weight-ranges}
    \rho_p(s)&\asymp
    \begin{cases}
      s^{-p-1/2},&0<s\le1,\\
      e^{-s},&s\ge1.
    \end{cases}
\end{align}

  On the \emph{arithmetic grid}, the step
  length is $h=(T-\delta)/K$. Hence
  $K\gridS=(T-\delta)^2\asymp T^2$.
  Since $T>1$ and $K\ge64$, we have
  \begin{align}
    \frac h\delta&=TK^{2p-1}-\frac1K
    >K-\frac1K>50.
\end{align}
  Thus the last step violates \eqref{eq:grid}.
  Its logarithmic length exceeds $\log K$.
  Since $Q_K\le L^2$, we get $Q_K\asymp a^2$.

  The last step also determines the order
  of the discretization sum. Indeed, the
  endpoints, counted backward from the
  cutoff, are $\delta+jh\ge(j+1)\delta$.
  By \eqref{eq:grid-weight-ranges},
  $\rho_p(s)\le\mathsf C s^{-p-1/2}$ for
  every $s>0$. It follows that
  \begin{align}
    \rho_p(\delta)
    &\le\frac{R_{K,p}}{h^{p+1}}
    =\sum_{j=0}^{K-1}\rho_p(\delta+jh)
    \le\mathsf C\delta^{-p-1/2}
    \sum_{j=1}^\infty j^{-p-1/2}.
\end{align}
  The series converges and
  $\rho_p(\delta)\asymp\delta^{-p-1/2}$.
  Substituting $h\asymp T/K$ and
  $\delta=K^{-2p}$ gives
  \begin{align}
    K R_{K,1}&\asymp T^2K^2,\qquad
    K^2 R_{K,2}\asymp T^3K^9.
\end{align}

  For the next two grids it is convenient
  to evaluate the sums over a succession
  of steps by integration. Let $I$ be the
  interval covered by these steps and let
  $S(I)$, $Q(I)$ and $R_p(I)$ denote their
  contributions to $\gridS$, $Q_K$ and
  $R_{K,p}$. Put $H(s)=h_k$ for
  $s_{k+1}<s\le s_k$. If $h_k\le1$ and
  $\ell_k\le1$ on every step in $I$, then
  \begin{align}
    \label{eq:grid-block-integrals}
    S(I)&=\int_I H(s)\,\rmd s,\qquad
    Q(I)\asymp\int_I\frac{H(s)}{s^2}\,\rmd s,
    \qquad
    R_p(I)\asymp\int_I H(s)^p\rho_p(s)\,\rmd s.
\end{align}
  Indeed, on a single step $1/s$ varies by
  a factor of at most three. Hence
  $\ell_k^2$ and $h_k\int_{s_{k+1}}^{s_k}
  s^{-2}\,\rmd s$ are both comparable to
  $h_k^2/s_{k+1}^2$. The same argument for
  $\rho_p$ uses the factor $4^{p+1}$ proved
  at the start of this appendix.

  Suppose now that the steps in $I$ also
  have a common logarithmic length $\ell$.
  For $s_{k+1}<s\le s_k$, we have
  \begin{align}
    (1-e^{-\ell})s\le H(s)
    &= (e^\ell-1)s_{k+1}\le(e^\ell-1)s.
\end{align}
  Thus $H(s)\asymp\ell s$. Substituting in
  \eqref{eq:grid-block-integrals} gives
  \begin{align}
    \label{eq:grid-geometric-integrals}
    S(I)&\asymp\ell\int_I s\,\rmd s,\qquad
    Q(I)\asymp\ell\int_I\frac{\rmd s}{s},
    \qquad
    R_p(I)\asymp\ell^p\int_I s^p\rho_p(s)\,\rmd s.
\end{align}
  The important point is that, by
  \eqref{eq:grid-weight-ranges},
  $s^p\rho_p(s)\asymp s^{-1/2}$ near zero
  for both schemes. At infinity this function
  decays exponentially. Thus the last integral
  lies between two positive universal constants
  whenever $I$ contains $[1/2,1]$.

  For the \emph{geometric grid}, $\ell=L/K$.
  Since $T\ell\le5Ta/K\le1$, the largest step
  is $T(1-e^{-\ell})\le1$ and
  $h_k/s_{k+1}=e^\ell-1<2$. Thus
  \eqref{eq:grid-geometric-integrals} applies
  on $[\delta,T]$. Using $\ell\asymp a/K$
  gives
  \begin{align}
    K\gridS&\asymp T^2a,\qquad
    KQ_K=L^2\asymp a^2,\qquad
    K^pR_{K,p}\asymp a^p.
\end{align}

  For the \emph{arithmetic--geometric grid},
  write $n=\lfloor K/2\rfloor$. On the lower
  interval $I_-=[\delta,1]$ the logarithmic
  step length is $\ell=2pa/(K-n)\le8a/K<1$.
  As above, $h_k/s_{k+1}<2$ and $h_k\le1$.
  Using $\ell\asymp a/K$ in
  \eqref{eq:grid-geometric-integrals} yields
  \begin{align}
    K S(I_-)&\asymp a,\qquad
    K Q(I_-)\asymp a^2,\qquad
    K^p R_p(I_-)\asymp a^p.
\end{align}
  On $I_+=[1,T]$ the step length is
  $h_k=(T-1)/n\le3T/K\le1$. Since $s_{k+1}\ge1$,
  we also have $\ell_k\le h_k/s_{k+1}\le1$.
  Hence \eqref{eq:grid-block-integrals} gives
  \begin{align}
    K S(I_+)&\asymp (T-1)^2,\qquad
    K Q(I_+)\asymp\frac{(T-1)^2}{T},\qquad
    K^p R_p(I_+)\asymp
    (T-1)^p\int_1^T\rho_p(s)\,\rmd s.
\end{align}
  For $T\ge2$, the last integral lies between
  the integrals over $[1,2]$ and $[1,\infty)$.
  The three contributions are then of orders
  $T^2$, $T$ and $T^p$, respectively.
  For $1<T<2$, they are bounded by universal
  constants and the lower interval determines
  all three orders. In either case, adding
  the two contributions gives
  \begin{align}
    K\gridS&\asymp T^2+a,\qquad
    KQ_K\asymp T+a^2,\qquad
    K^pR_{K,p}\asymp T^p+a^p.
\end{align}

  Finally, $3T\le K$ and $3L\le15a\le K$,
  so \Cref{cor:ddim-common} applies to the
  \emph{balanced grid}. The matching lower
  bounds follow from \eqref{eq:grid-lower}
  and Cauchy--Schwarz applied to $h_k$ and
  $\ell_k$. Thus $K\gridS\asymp T^2$,
  $KQ_K\asymp a^2$ and $K^pR_{K,p}\asymp1$.
  This proves the last row of
  \Cref{tab:ddim-grid-orders}.

  To compare the three admissible grids at
  $T=p\log K$, take $K$ large enough that
  $5p(\log K)^2\le K$. All three then have
  $KQ_K\asymp a^2$. The geometric grid has
  $K\gridS\asymp a^3$, while the other two
  have $K\gridS\asymp a^2$. Both grids with
  geometric steps near zero have
  $K^pR_{K,p}\asymp a^p$, so the balanced
  grid saves a factor of order $(\log K)^p$
  in $R_{K,p}$.
\end{gridproof}

\section{Proofs for the conditional covariance
  assumption}
\label{app:covariance-lemmas}

\newenvironment{covarianceproof}[2]{%
  \par\addvspace{\medskipamount}
  \noindent\textbf{Proof of \Cref{#1}}%
  \space\textit{(#2).}\enspace\ignorespaces
}{%
  \unskip\nobreak\hfill$\square$\par
  \addvspace{\medskipamount}
}

The bounds in \Cref{sec:conditional-covariance}
must hold for every value $\by$ of the noisy
observation $\bY_\sigma=\bX+\sigma\bxi$.
We therefore begin by specifying the
conditional law at each such point. For
$\sigma>0$, Bayes' formula gives
\begin{align}
  \label{eq:cov-posterior}
  P_{\sigma,\by}(\rmd\bx)
  &=\frac{e^{-\|\bx-\by\|^2/(2\sigma^2)}
    P^*(\rmd\bx)}
    {\int e^{-\|\bz-\by\|^2/(2\sigma^2)}
    P^*(\rmd\bz)}.
\end{align}
The denominator is positive for every $\by$.
Write $\mu_\sigma(\by)$ and $\bSigma_\sigma(\by)$
for the mean and covariance of this law.
For any prediction $\bz$, the conditional
squared error decomposes as
\begin{align}
  \int\|\bx-\bz\|^2P_{\sigma,\by}(\rmd\bx)
  &=\tr\bSigma_\sigma(\by)
  +\|\mu_\sigma(\by)-\bz\|^2.
\end{align}
Thus $\mu_\sigma(\by)$ minimizes the error.
To see how this predictor varies with $\by$,
we differentiate its integral representation
using \eqref{eq:cov-posterior} and obtain
\begin{align}
  \label{eq:cov-mean-derivative}
  \nabla\mu_\sigma(\by)
  &=\frac1{\sigma^2}
    \int(\bx-\mu_\sigma(\by))(\bx-\by)^\top
    P_{\sigma,\by}(\rmd\bx)
  =\frac{\bSigma_\sigma(\by)}{\sigma^2}.
\end{align}
The centering of the first factor comes from
differentiating the denominator. The Gaussian
weight times any polynomial in $\bx$ is
bounded uniformly for $\by$ in a compact set,
which justifies differentiation under the
integral. Since the Jacobian is positive
semidefinite, dividing \eqref{eq:cov} by
$\sigma^2$ bounds its operator norm, and hence
the Lipschitz constant of $\mu_\sigma$, by
$1+\eta b\sigma^\eta$.

\begin{covarianceproof}{lem:cov-affine}
  {Affine subspaces}
  Suppose $\bX=\bx_0+U\bZ$ and $U^\top U=\bfI_d$.
  Put $\bw=U^\top(\by-\bx_0)$. By orthogonality,
  \begin{align}
    \|\by-\bx_0-U\bz\|^2
    &=\|\bw-\bz\|^2+
    \|(\bfI_D-UU^\top)(\by-\bx_0)\|^2.
\end{align}
  The second term is independent of $\bz$,
  so its contribution cancels in
  \eqref{eq:cov-posterior}. Writing
  $\bSigma^Z_\sigma$ for the conditional
  covariance obtained by observing $\bZ$ in
  Gaussian noise of variance $\sigma^2$ per
  coordinate, we obtain
  \begin{align}
    \bSigma_\sigma(\by)
    &=U\bSigma^Z_\sigma(\bw)U^\top.
\end{align}
  A bound by $c\bfI_d$ therefore gives a bound
  by $cUU^\top\preccurlyeq c\bfI_D$. Conversely,
  take $\by=\bx_0+U\bw$ and multiply the bound
  for $\bX$ on the left by $U^\top$ and on the
  right by $U$. For standard Gaussian $\bZ$,
  completing the square gives
  $\bSigma^Z_\sigma(\bw)=
  \sigma^2\bfI_d/(1+\sigma^2)$.
\end{covarianceproof}

In the proofs involving densities we work
in orthonormal coordinates on the affine hull
of the support and denote its dimension by $d$.
We write $v_\sigma=\sigma^2/(1+\sigma^2)$.

\begin{covarianceproof}{lem:cov-strong}
  {Strongly log-concave distributions}
  The likelihood adds $\|\bx-\by\|^2/(2\sigma^2)$
  to the potential. Thus the conditional law
  is $(\lambda+\sigma^{-2})$-strongly log-concave.
  We derive the variance bound in a form that
  will also allow us to treat the H\"older
  perturbation in \Cref{lem:cov-holder}.

  Let $Q$ have a $1/r$-strongly log-concave
  density $q$, and write $Qf=\int f\,\rmd Q$.
  Strong log-concavity gives
  \begin{align}
    q(\bx)q(\bz)
    &\le q\big((\bx+\bz)/2\big)^2
    e^{-\|\bx-\bz\|^2/(4r)}.
\end{align}
  Hence, if a measurable function $f$ satisfies
  $f(\bx)-f(\bz)\le C+\|\bx-\bz\|^2/(4r)$
  for all $\bx,\bz$ in the support, then
  \begin{align}
    \label{eq:cov-midpoint}
    Q(e^f)Q(e^{-f})&\le e^C .
\end{align}
  Indeed, the geometric mean of
  $q(\bx)e^{f(\bx)}$ and $q(\bz)e^{-f(\bz)}$
  is at most $e^{C/2}q((\bx+\bz)/2)$. The
  Pr\'ekopa--Leindler inequality
  \citep{brascamp1976extensions} gives the
  same comparison between the integrals.
  Squaring gives \eqref{eq:cov-midpoint}.

  For $f(\bx)=t h^\top\bx$ with $\|h\|=1$,
  completing the square gives $C=rt^2$.
  Expanding both sides of \eqref{eq:cov-midpoint}
  at $t=0$ yields
  \begin{align}
    1+t^2\Var_Q(h^\top\bX)+o(t^2)
    &\le 1+rt^2+o(t^2).
\end{align}
  The Gaussian tails of $Q$ justify the
  expansion. Thus the variance is at most $r$.
  For the conditional law, we have
  $r=(\lambda+\sigma^{-2})^{-1}$, which gives
  \eqref{eq:cov} with $m=1\wedge\lambda$
  and $b=0$.
\end{covarianceproof}

\begin{covarianceproof}{lem:cov-sum}
  {Sums of independent random vectors}
  Recall that $\bX=\bZ+\bV$, with $\bZ$ and
  $\bV$ independent. Fix $\bY_\sigma=\by$.
  If we also knew $\bV=\bv$, the remaining
  observation would be $\by-\bv$. Hence the
  conditional mean and covariance of $\bX$
  given both observations are
  \begin{align}
    F(\bv)&=\bv+\mu^Z_\sigma(\by-\bv),
    \qquad
    C(\bv)=\bSigma^Z_\sigma(\by-\bv).
\end{align}
  Here $\mu^Z_\sigma$ is the conditional mean
  for $\bZ$. The law of total covariance gives
  \begin{align}
    \label{eq:cov-total}
    \bSigma_\sigma(\by)
    &=\E[C(\bV)\mid\bY_\sigma=\by]
    +\Cov(F(\bV)\mid\bY_\sigma=\by).
\end{align}
  By \Cref{lem:cov-strong} and its proof,
  $C(\bv)\preccurlyeq
  (\lambda+\sigma^{-2})^{-1}\bfI_d$.
  To control the second term, we need to know
  how much the predictor $F$ can vary as
  $\bv$ ranges over the support of $\bV$.
  Differentiating $F$ and using
  \eqref{eq:cov-mean-derivative} gives
  \begin{align}
    \nabla F(\bv)&=\bfI_d-C(\bv)/\sigma^2 .
\end{align}
  The upper bound on $C(\bv)$ ensures that
  this Jacobian is positive semidefinite.
  To bound its largest eigenvalue we need a
  \emph{lower} bound on $C(\bv)$.

  Fix a unit vector $h$ and condition further
  on the projection of $\bZ$ onto $h^\perp$.
  On the remaining line, $U=h^\top\bZ$ has
  a density proportional to $e^{-W(u)}$.
  The score of $\bZ$ is $M$-Lipschitz and the
  likelihood adds a quadratic of curvature
  $\sigma^{-2}$. Thus $W'$ is
  $(M+\sigma^{-2})$-Lipschitz. Write $\bar u$
  for the mean on this line. Integration by
  parts with respect to the same law gives
  \begin{align}
    1&=\E[(U-\bar u)W'(U)]\\
     &=\E[(U-\bar u)(W'(U)-W'(\bar u))]
     \le (M+\sigma^{-2})\Var(U).
\end{align}
  Strong convexity of $W$ makes the boundary
  term vanish. By the law of total variance,
  $h^\top C(\bv)h$ is at least the average of
  these variances over the parallel lines.
  Hence $h^\top C(\bv)h\ge(M+\sigma^{-2})^{-1}$.

  Combining the two bounds on $C(\bv)$ gives
  \begin{align}
    0\preccurlyeq\nabla F(\bv)
    &\preccurlyeq
    \frac{M\sigma^2}{1+M\sigma^2}\bfI_d .
\end{align}
  Thus the range of $h^\top F$ on the support
  of $\bV$ has length at most
  $2RM\sigma^2/(1+M\sigma^2)$. A variable in
  an interval of length $\ell$ has variance
  at most $\ell^2/4$, as is seen by centering
  it at the midpoint. Substitution in
  \eqref{eq:cov-total} recovers the estimate
  of \citet[Section~4.1]{arsenyan2025},
  \begin{align}
    \bSigma_\sigma(\by)
    &\preccurlyeq
    \left[\frac{\sigma^2}{1+\lambda\sigma^2}
    +R^2\left(\frac{M\sigma^2}{1+M\sigma^2}
    \right)^2\right]\bfI_d.
\end{align}
  Since $M\sigma^2/(1+M\sigma^2)\le(1\vee M)
  v_\sigma$, we may take $\eta=2$,
  $m=1\wedge\lambda$ and $2b=R^2(1\vee M)^2$.
  A finite Gaussian mixture with common
  positive definite covariance is obtained
  by taking $\bZ$ Gaussian and $\bV$ discrete
  on the finite set of component means.
\end{covarianceproof}

\begin{covarianceproof}{lem:cov-compact}
  {Compactly supported semi-log-concave laws}
  Fix a unit vector $h$ and let $q$ denote
  the variance of $h^\top\bX$ given
  $\bY_\sigma=\by$. The diameter bound gives
  $q\le R^2$ at every noise level. When
  $M\sigma^2<1$, the conditional potential
  is the sum of the convex function
  $-\log p(\bx)+M\|\bx\|^2/2$ and a quadratic
  with Hessian
  $(\sigma^{-2}-M)\bfI_d$. The variance bound
  proved above gives $q\le(\sigma^{-2}-M)^{-1}$.

  To express these two estimates in the form
  of \eqref{eq:cov}, put $c=1+M$.
  Since $\sigma^{-2}-M=v_\sigma^{-1}-c$,
  the second estimate can be written as
  $q(1-cv_\sigma)\le v_\sigma$. This inequality
  still holds when $M\sigma^2\ge1$, because
  its left-hand side is then nonpositive.
  We therefore have, for every $\sigma>0$,
  \begin{align}
    q&\le v_\sigma+cv_\sigma q
    \le (1+cR^2)v_\sigma.
\end{align}
  Substituting this bound for $q$ in the
  middle expression yields
  $q\le v_\sigma+c(1+cR^2)v_\sigma^2$.
  This is \eqref{eq:cov} with $\eta=2$,
  $m=1$ and $2b=c(1+cR^2)$.
\end{covarianceproof}

For the uniform law on the ball of radius
$R>0$ centered at the origin,
$\Pr(\|\bX\|\le t)=(t/R)^D$ for $0\le t\le R$.
Integration gives $\E\|\bX\|^2=DR^2/(D+2)$.
By rotational symmetry the covariance is
$R^2\bfI_D/(D+2)$, so the isotropic radius is
$\sqrt{D+2}$. For the uniform law on the
boundary, the likelihood in
\eqref{eq:cov-posterior} is constant at
$\by=0$. The conditional law then equals the
prior, with covariance $R^2\bfI_D/D$ for all
$\sigma>0$. This contradicts \eqref{eq:cov}
as $\sigma$ decreases to zero.

\begin{covarianceproof}{lem:cov-support}
  {Convexity of the support}
  Write $S=\operatorname{supp}(P^*)$.
  We first show that the conditional mean
  converges to the observation whenever the
  observation belongs to $S$. Fix $\bx\in S$
  and $\varepsilon>0$. Comparing the likelihood
  outside $B(\bx,\varepsilon)$ with its values
  inside $B(\bx,\varepsilon/2)$ gives
  \begin{align}
    P_{\sigma,\bx}(B(\bx,\varepsilon)^c)
    &\le\frac{e^{-3\varepsilon^2/(8\sigma^2)}}
    {P^*(B(\bx,\varepsilon/2))}\longrightarrow0.
\end{align}
  The denominator is positive by definition
  of the support. Under the same conditional
  law, the mean squared distance to
  $\mu_\sigma(\bx)$ is $\tr\bSigma_\sigma(\bx)$,
  which tends to zero by \eqref{eq:cov}.
  Thus the balls of radius $\varepsilon$
  about $\bx$ and $\mu_\sigma(\bx)$ both have
  probability greater than $1/2$ for small
  $\sigma$. They must intersect, so
  $\|\mu_\sigma(\bx)-\bx\|\le2\varepsilon$.
  This proves $\mu_\sigma(\bx)\to\bx$.

  Now take $\bx,\by\in S$ and let
  $\bz=(\bx+\by)/2$. The Lipschitz bound at
  the start of this appendix gives
  \begin{align}
    \|\mu_\sigma(\bz)-\bx\|
    &\le (1+\eta b\sigma^\eta)
    \frac{\|\bx-\by\|}{2}
    +\|\mu_\sigma(\bx)-\bx\|.
\end{align}
  The same holds with $\by$ in place of $\bx$.
  Both upper bounds tend to $\|\bx-\by\|/2$.
  The only point within this distance
  of both endpoints is their midpoint. Hence
  every limit point of the bounded family
  $\mu_\sigma(\bz)$ as $\sigma\to0$ equals
  $\bz$, so $\mu_\sigma(\bz)\to\bz$.

  Finally, $P_{\sigma,\bz}$ is supported on
  $S$, and therefore
  \begin{align}
    \dist(\bz,S)^2
    &\le\int\|\bw-\bz\|^2P_{\sigma,\bz}(\rmd\bw)
    =\tr\bSigma_\sigma(\bz)
    +\|\mu_\sigma(\bz)-\bz\|^2\longrightarrow0.
\end{align}
  Thus $S$ contains the midpoint of each pair
  of its points. Repeated bisection and
  closedness give the entire segment.
\end{covarianceproof}

\begin{covarianceproof}{cor:cov-uniform}
  {Uniform distributions}
  Necessity follows from \Cref{lem:cov-support}.
  Conversely, suppose the support $S$ of the
  uniform law on $K$ is convex. Since $K$ is
  closed, $S\subseteq K$. The set
  $K\setminus S$ has probability zero and
  hence zero volume relative to the affine
  hull of $K$. Thus we may replace $K$ by $S$
  without changing the law. Its density is
  constant on $S$ and zero elsewhere, so it is
  log-concave. Applying
  \Cref{lem:cov-compact} with $M=0$ gives
  $\eta=2$, $m=1$ and $b=(1+R^2)/2$ when the
  diameter of $S$ is $2R$. For a singleton
  the conditional covariance is zero.
\end{covarianceproof}

\begin{covarianceproof}{lem:cov-holder}
  {H\"older perturbations}
  The upper bound we need follows from
  \citet[Proposition~11]%
  {stephanovitch2026lipschitz}. To see directly
  how the exponent arises, we first
  rescale each projection so that its variance
  before perturbation is at most one.

  Fix $\sigma$ and $\by$. Omitting the factor
  $e^a$ from the prior density $e^{-u+a}$ gives
  a conditional law $Q$ with density
  proportional to
  \begin{align}
    \exp\left\{-u(\bx)
    -\frac{\|\bx-\by\|^2}{2\sigma^2}\right\}.
\end{align}
  It is $1/r$-strongly log-concave for
  $r=(\lambda+\sigma^{-2})^{-1}$.

  Write $Qf=\int f\,\rmd Q$. Given a unit
  vector $h$, put
  $Z(\bx)=h^\top(\bx-\E_Q\bX)/\sqrt r$.
  The proof of \Cref{lem:cov-strong} gives
  $Q(Z^2)\le1$. We shall use the same center
  $\E_Q\bX$ to bound the variance after
  perturbation.

  The oscillation of $a$ over a distance
  $\sqrt r$ is at most $Ar^{\eta/2}$. To
  isolate this power of $r$, write
  \begin{align}
    \theta&=(\lambda r)^{\eta/2}\in(0,1],
    \qquad H=(a-Qa)/\theta .
\end{align}
  The constant $Qa$ cancels on normalization.
  Thus the perturbed law has density
  $e^{\theta H}/Q(e^{\theta H})$ relative to
  $Q$. Since $QH=0$, Jensen's inequality gives
  $Q(e^{\theta H})\ge1$. In the numerator
  we use the elementary inequality
  $e^{\theta H}\le 1-\theta+\theta e^H$.
  Bounding the variance by the second moment
  about the chosen center gives
  \begin{align}
    \label{eq:cov-tilted}
    \frac{h^\top\bSigma_\sigma(\by)h}{r}
    &\le\frac{Q(Z^2 e^{\theta H})}
      {Q(e^{\theta H})}
    \le 1-\theta+\theta Q(Z^2 e^H).
\end{align}

  It remains to bound the last expectation
  uniformly in $\by$, $\sigma$ and $d$. Since
  $Z^2\le e^Z+e^{-Z}$, it suffices to bound
  $Q(e^f)$ for $f=H+Z$ and $f=H-Z$. In either
  case, the H\"older condition on $a$ gives,
  with $t=\|\bx-\bz\|/\sqrt r$,
  \begin{align}
    f(\bx)-f(\bz)
    &\le A\lambda^{-\eta/2}t^\eta+t
    \le C+\frac{t^2}{4},
\end{align}
  where $C$ depends only on $\lambda,A,\eta$.
  Such a constant exists because the quadratic
  term dominates both powers of $t$ at infinity.
  Since $Qf=0$, we have $Q(e^{-f})\ge1$. Hence
  \eqref{eq:cov-midpoint} gives $Q(e^f)\le e^C$
  for both choices of sign.

  Returning to \eqref{eq:cov-tilted}, we obtain
  \begin{align}
    h^\top\bSigma_\sigma(\by)h
    &\le r+C_1r^{1+\eta/2},
    \qquad C_1=(2e^C-1)\lambda^{\eta/2}.
\end{align}
  For $m=1\wedge\lambda$, we have
  $r\le\sigma^2/(1+m\sigma^2)\le v_\sigma/m$.
  Thus $b=C_1/(\eta m^{1+\eta/2})$ suffices
  in \eqref{eq:cov}.
\end{covarianceproof}

Finally, the standard Gaussian law on a proper
linear subspace satisfies \eqref{eq:cov} by
\Cref{lem:cov-affine}. It gives full mass to
a Lebesgue null set in $\R^D$, so it cannot
belong to the class of densities on $\R^D$
in \citet[Definition~1]%
{stephanovitch2026lipschitz}.

\section{Noise schedules and time grids}
\label{app:noise-schedules}

Consider the forward diffusion
\begin{align}
  \rmd\bX_t
  &=-\frac{\lambda(t)}2\bX_t\,\rmd t
  +\sqrt{\lambda(t)}\,\rmd\bW_t,
  \qquad \bX_0\sim P^*,
\end{align}
where $\lambda$ is continuous and positive.
Setting
$\Lambda(t)=\frac12\int_0^t\lambda(r)\,\rmd r$,
we have $\Law(\bX_t)=P^*_{\Lambda(t)}$.
Thus, a change of noise schedule induces a
change of time along the same probability path.

\begin{proposition}
  \label{prop:noise-grid}
  Let $0<a<b$ and let $\Psi$ be a continuous
  strictly increasing function on $[a,b]$.
  Consider the grid defined by
  \begin{align}
    \Psi(t_k)
    &=\Big(1-\frac{k}{K}\Big)\Psi(b)
    +\frac{k}{K}\Psi(a),
    \qquad 0\le k\le K.
\end{align}
  Then the corresponding grid in
  Ornstein--Uhlenbeck time, $s_k=\Lambda(t_k)$,
  is generated by $\overline\Psi = \Psi\circ\Lambda^{-1}$  on $[\delta,T] = [\Lambda(a), \Lambda(b)]$.

  Conversely, let $\overline\Psi$ be continuously
  differentiable with a positive derivative on
  $[\delta,T]$. Put
  $c=\overline\Psi(T)-\overline\Psi(\delta)$.
  The grid generated by $\overline\Psi$ is
  obtained from a uniform grid on $[0,1]$ by
  the time change $
    u(t) =\overline\Psi^{-1}
    \big(\overline\Psi(\delta)+ct\big)$, 
  corresponding to the noise schedule
  \begin{align}
    \label{eq:induced-schedule}
    \lambda(t)&=\frac{2c}
    {\overline\Psi'(u(t))}
\end{align}
  and initial distribution $P_\delta^*$.
\end{proposition}

\begin{proof}
  The first assertion follows from
  $\overline\Psi(s_k)=\Psi(t_k)$. For the
  converse, differentiation gives
  $u'(t)=\lambda(t)/2$. Since $u(0)=\delta$,
  the marginal distribution at time $t$ is
  $P^*_{u(t)}$. Moreover,
  \begin{align}
    \overline\Psi\big(u(1-k/K)\big)
    &=\Big(1-\frac{k}{K}\Big)\overline\Psi(T)
    +\frac{k}{K}\overline\Psi(\delta),
\end{align}
  which proves the claim.
\end{proof}

In particular, every increasing concave grid
coordinate with positive derivative induces
a nondecreasing noise schedule. This applies
to the balanced grid \eqref{eq:grid-coordinate},
for which \eqref{eq:induced-schedule} gives
\begin{align}
  \lambda(t)
  &=2c\left[
    \frac1{T-\delta}
    +\frac1{Lu(t)}
    +\frac{e^{-u(t)/3}}
    {18(1-e^{-u(t)/3})^{5/6}}
  \right]^{-1}.
\end{align}
The correspondence concerns the probability
path and the grid points. Equivalence of the
numerical schemes additionally requires that
the discretization be transformed consistently
with the change of time.


\section{Proof of the Wasserstein bound for exponential Heun}
\label{sec:proof_heun}

This section is devoted to the proof of  \Cref{thm:heun}. The general approach is 
similar to that of Euler scheme presented in \Cref{sec:proof_euler}. For both schemes we 
bound the error made in a single step from 
the exact position. We then study how the
step propagates a discrepancy between two 
starting positions and how errors in the 
estimated score enter the recursion.
\Cref{tab:proof-comparison} summarizes the 
estimates we can reuse and the two points 
that require further analysis.

\begin{table}[!htbp]
\centering
\caption{From exponential Euler to exponential Heun.
The local errors are given for a fixed positive cutoff.}
\label{tab:proof-comparison}
\small
\setlength{\tabcolsep}{3pt}
\renewcommand{\arraystretch}{1.15}
\begin{tabular}{@{}p{.23\linewidth}p{.32\linewidth}p{.39\linewidth}@{}}
\toprule
Part of the proof & Exponential Euler & Exponential Heun\\
\midrule
Local error & Fixed position, $\cO(h_k^2)$
 & Interpolation, $\cO(h_k^3)$\\
Trajectory & Velocity in $L^2$
 & Velocity in $L^4$, acceleration in $L^2$\\
True score & First spatial derivative
 & Also second spatial derivative\\
Propagation & One averaged Hessian
 & Convex combination of two averaged Hessians\\
Score error & Condition on $\mathcal F_k$
 & Condition on $\mathcal F_k$, then on $\mathcal F_k$ and the first seed\\
One-step bound & Bias known before the draw
 & Bias at the predictor depends on the first draw\\
Accumulation & \multicolumn{2}{l}{Apply \Cref{lem:scalar_step,lem:common_accumulation} in both cases}\\
Endpoints & \multicolumn{2}{l}{Use \eqref{eq:initialization_bound} and \eqref{eq:early_stopping_bound} in both cases}\\
\bottomrule
\end{tabular}
\end{table}

\paragraph{The gain from interpolation.}
In \Cref{sec:ee-local} we bounded the change in the score
as the exact trajectory moved away from its starting point.
Heun uses the score at a second position to approximate this
change. To quantify the gain, we first interpolate using the
exact endpoint. The interpolation error
involves the second derivative of the score along the trajectory.
The chain rule produces a term quadratic in the velocity and
a term linear in the acceleration. This explains the two
additional moment estimates in \Cref{tab:proof-comparison}.
Replacing the exact endpoint by its Euler prediction then
costs one Euler local error multiplied by a factor of order
$h_k$. We keep track of the dependence on
the noise level in both estimates.

\paragraph{The effect of the first seed.}
For Euler the position at which we evaluate the score is
known before drawing the seed. For Heun the first seed also
determines the predicted position. Consequently, the bias
at that position and the error in the prediction can depend
on the first centered fluctuation. We will condition on the
predictor to center the second score error, then separate
the terms to which the orthogonality argument of
\Cref{sec:ee-recursion} applies. Once these terms have been
identified, the same scalar inequalities yield the final bound.

\subsection{Notation and preliminary estimates}

We retain the notation of the exponential Euler proof.
In particular, $\bY_t$ denotes the exact reverse ODE
trajectory started from $\bY_0\sim P_T^*$, so that
$\bY_t\sim P_{T-t}^*$.
For simplicity, throughout this section we write
\begin{align}
 \bZ_k=\bZ_k^{\mathsf H},
 \qquad
 \overline{\bZ}_{k+1}
 =\overline{\bZ}_{k+1}^{\mathsf H}.
\end{align}
We use the initial coupling in
\eqref{eq:initialization_bound}, independently of all
oracle draws, and set
\begin{align}
 \bDelta_k&=\bY_{t_k}-\bZ_k,
 \qquad x_k=\|\bDelta_k\|_{\Ltwo}.
\end{align}
Let
\begin{align}
 \mathcal F_k
 &=\sigma(\bY_0,\bZ_0,
 \zeta_0,\zeta'_0,\ldots,\zeta_{k-1},\zeta'_{k-1}),
 \qquad 
 \mathcal G_k
 =\sigma(\mathcal F_k,\zeta_k).
\end{align}
Then $\bZ_k$ and the exact trajectory are
$\mathcal F_k$-measurable, whereas
$\overline{\bZ}_{k+1}$ is
$\mathcal G_k$-measurable.
The seeds $\zeta_k$ and $\zeta'_k$ are independent
of $\mathcal F_k$ and $\mathcal G_k$, respectively.
Applying the linear growth argument of \Cref{sec:ee-notation}
first conditionally on $\mathcal F_k$ and then on $\mathcal G_k$
shows that both stages are square-integrable.

We use $M$ and $\overline M_4$ from \eqref{eq:heun-coefficients},
$p_k$ from \eqref{eq:def_pk} and $q,I_k,a_k$ from
\Cref{sec:ee-propagation}. In integrals over a step we put
$r=t_{k+1}-t$, so that $T-t=s_{k+1}+r$.
We will repeatedly use the elementary inequalities
\begin{align}
 \frac1{\beta_s^2}
 &=1+\frac1{e^{2s}-1}
 \le1+\frac1{2s}
 \quad\text{and}\quad 
 \int_{s_{k+1}}^{s_k}
 \frac{\rmd s}{\beta_s^2}
 \le h_k+\frac{\ell_k}{2}.
 \label{eq:heun_beta_integral}
\end{align}
Finally, since $0<h_k\le1$, for every
$r\in[0,h_k]$,
\begin{align}
 e^r\bigg(1-\frac r{h_k}\bigg)
 &\le e^r(1-r)\le1.
 \label{eq:heun_weight}
\end{align}

\subsection{Fourth-moment estimates}

To control the velocity in $L^4$, we first
derive a fourth-moment bound for the target
distribution from \Cref{ass:cov}. The argument
relies on the observation that the Hessian of
the log-Laplace transform of a probability
measure coincides with the covariance matrix
of its exponential tilt. A uniform bound on
these covariance matrices therefore implies
sub-Gaussianity. This argument is also used
in the study of tilt-stable probability
measures, see, for instance,
\citet[Lemmas~10 and~11]
{bizeul2026log}.

\begin{lemma}\label{lem:heun_fourth_moment}
Under Assumptions~\ref{ass:moment} and~\ref{ass:cov},
\begin{align}
 M_4
 =\frac{\sqrt3}{D}
 \bigl(\E\|\bX\|^4\bigr)^{1/2}
 &\le9\bigg(\frac1m+\eta b\bigg).
 \label{eq:heun_fourth_moment}
\end{align}
\end{lemma}

\begin{proof}
Set $\mathsf A = (1/m) + \eta b$. 
By \eqref{eq:cov}, for every $\sigma>0$,
$\operatorname{Cov}(\bX\mid\bX+\sigma\bxi=\by)
\preccurlyeq \mathsf A\,\bfI_D$. For $\boldsymbol u\in 
\R^D$, define
\begin{align}
 F_\sigma(\boldsymbol u)
 &=\log\E\left[
 \exp\left\{
 \langle\boldsymbol u,\bX\rangle
 -\frac{\|\bX\|^2}{2\sigma^2}
 \right\}\right].
\end{align}
Differentiating twice and completing the square gives
$\nabla^2F_\sigma(\boldsymbol u) = 
\operatorname{Cov} \bigl(\bX\mid\bX + \sigma\bxi
=\sigma^2\boldsymbol u\bigr) \preccurlyeq \mathsf A\,\bfI_D$. 
Taylor's formula therefore yields
\begin{align}
 F_\sigma(\boldsymbol u)
 &\le F_\sigma(0)
 +\langle\nabla F_\sigma(0),\boldsymbol u\rangle
 +\frac{\mathsf A}2\|\boldsymbol u\|^2.
\end{align}
As $\sigma\to\infty$, dominated convergence gives
$F_\sigma(0)\to0$ and
$\nabla F_\sigma(0)\to\E[\bX]$.
By monotone convergence on the left-hand side,
\begin{align}
 \E\exp\left\{
 \langle\boldsymbol u,\bX-\E[\bX]\rangle
 \right\}
 &\le\exp\left\{\frac{\mathsf A}2\|\boldsymbol u\|^2\right\}.
 \label{eq:heun_subgaussian}
\end{align}
Write $\boldsymbol\mu=\E[\bX]$ and
$\bW=\bX-\boldsymbol\mu$.
For every coordinate $W_i$,
\eqref{eq:heun_subgaussian} gives
\begin{align}
 \E\cosh\left(\frac{2W_i}{\sqrt{\mathsf A}}\right)
 &\le e^2.
\end{align}
Using $\cosh(u)\ge1+u^4/24$, we obtain
$\E[W_i^4] \le\frac32(e^2-1){\mathsf A}^2 \le 10{\mathsf A}^2$. 
Hence, by Cauchy--Schwarz,
\begin{align}
 \E\|\bW\|^4
 &=\sum_{i,j=1}^D\E[W_i^2W_j^2]
 \le\sum_{i,j=1}^D
 \bigl(\E[W_i^4]\E[W_j^4]\bigr)^{1/2}
 \le10{\mathsf A}^2D^2.
\end{align}
Since
$\E\|\bW\|^2+\|\boldsymbol\mu\|^2
 =\E\|\bX\|^2\le D$,
Minkowski's inequality gives
\begin{align}
 \bigl(\E\|\bX\|^4\bigr)^{1/2} = 
 \big\|\|\bX\|^2\big\|_{\Ltwo}
 &\le\big\|\|\bW\|^2\big\|_{\Ltwo}
 +2\|\boldsymbol\mu\|
 \big\|\|\bW\|\big\|_{\Ltwo}
 +\|\boldsymbol\mu\|^2
 \\
 &\le\sqrt{10}\,{\mathsf A}D+2D
 \le(\sqrt{10}+2){\mathsf A}D,
\end{align}
where the last inequality uses $\mathsf A\ge1$.
Since $\sqrt3(\sqrt{10}+2)<9$,
the claim follows.
\end{proof}

\subsection{Higher-order regularity of the score}

Differentiating the score twice in space brings in a
third conditional moment. We bound it using the same
exponential moment argument as above, this time for the
conditional distribution.
\begin{lemma}\label{lem:heun_second_score}
Under Assumption~\ref{ass:cov}, for every
$s>0$, $\by\in\R^D$ and
$\boldsymbol u\in\R^D$,
\begin{align}
 \|{\rm D}^2\score(s,\by)
 [\boldsymbol u,\boldsymbol u]\|
 &\le\frac{\sqrt{10}M^{3/2}}{\beta_s^3}
 \|\boldsymbol u\|^2.
 \label{eq:heun_second_score}
\end{align}
\end{lemma}

\begin{proof}
Fix $s>0$ and let
$\bW=\alpha_s\bX+\beta_s\bxi$.
For a fixed observation $\bW=\by$, define
\begin{align}
 \bA
 =\frac{\alpha_s}{\beta_s^2}
 \bigl(\bX-\E[\bX\mid\bW=\by]\bigr).
\end{align}
Throughout this proof, conditional expectations are
taken given $\bW=\by$.

The Gaussian convolution identities give
\begin{align}
 {\rm D}\score(s,\by)
 &=-\frac1{\beta_s^2}\bfI_D
 +\E[\bA\bA^\top\mid\bW=\by],
 \label{eq:heun_conditional_covariance}\\
 {\rm D}^2\score(s,\by)
 [\boldsymbol u,\boldsymbol u]
 &=\E\big[
 \bA\langle\bA,\boldsymbol u\rangle^2
 \mid\bW=\by\big].
 \label{eq:heun_conditional_third}
\end{align}
Indeed, these identities follow by differentiating
the logarithm of the Gaussian convolution twice
and three times, respectively.

By \eqref{eq:score_hessian_refined} and
\eqref{eq:eta_uniform},
\begin{align}
 \E[\bA\bA^\top\mid\bW=\by]
 &\preccurlyeq
 \left(\frac1{\beta_s^2}
 +\eta b\alpha_s^2\beta_s^{\eta-2}\right)\bfI_D
 \preccurlyeq\frac M{\beta_s^2}\bfI_D.
 \label{eq:heun_A_covariance}
\end{align}
Exponential tilting of the conditional distribution
of $\bA$ corresponds to translating
the observation $\by$.
Since \eqref{eq:heun_A_covariance} holds uniformly
in $\by$, the same Taylor argument as in
\eqref{eq:heun_subgaussian} gives
\begin{align}
 \E\big[
 e^{\langle\boldsymbol u,\bA\rangle}
 \mid\bW=\by\big]
 &\le\exp\left\{
 \frac{M\|\boldsymbol u\|^2}{2\beta_s^2}
 \right\}.
\end{align}
Consequently, the fourth-moment argument in
\Cref{lem:heun_fourth_moment} yields
\begin{align}
 \E\big[
 \langle\bA,\boldsymbol u\rangle^4
 \mid\bW=\by\big]
 &\le\frac{10M^2}{\beta_s^4}
 \|\boldsymbol u\|^4.
\end{align}
For every unit vector $\boldsymbol v$,
conditional Cauchy--Schwarz and
\eqref{eq:heun_conditional_third} give
\begin{align}
 &\left|\left\langle\boldsymbol v,
 {\rm D}^2\score(s,\by)
 [\boldsymbol u,\boldsymbol u]\right\rangle\right|
 \le
 \E\big[\langle\boldsymbol v,\bA\rangle^2
 \mid\bW=\by\big]^{1/2}
 \E\big[\langle\boldsymbol u,\bA\rangle^4
 \mid\bW=\by\big]^{1/2}
 \le
 \frac{\sqrt{10}M^{3/2}}{\beta_s^3}
 \|\boldsymbol u\|^2.
\end{align}
Taking the supremum over all unit vectors
$\boldsymbol v$ proves the claim.
\end{proof}

\subsection{Velocity and acceleration estimates}

We now bound the two derivatives of the trajectory
that enter the interpolation error. We begin with the
conditional representation of the velocity from
\Cref{sec:ee-moments}.
\begin{lemma}\label{lem:heun_velocity_fourth}
Under Assumptions~\ref{ass:moment} and~\ref{ass:cov},
for every $t\in[0,T-\delta]$,
\begin{align}
 \|\dot{\bY}_t\|_{\Lfour}^2
 &\le\frac4{\sqrt3}\overline M_4D
 \frac{\alpha_{T-t}^2}{\beta_{T-t}^2}.
 \label{eq:heun_velocity_fourth}
\end{align}
\end{lemma}

\begin{proof}
By \eqref{eq:ee_velocity_identity}, conditional Jensen's
inequality and Minkowski's inequality,
\begin{align}
 \|\dot{\bY}_t\|_{\Lfour}^2
 &\le\frac{\alpha_{T-t}^2}{\beta_{T-t}^2}
 \bigl(
 \beta_{T-t}\|\bX\|_{\Lfour}
 +\alpha_{T-t}\|\bxi\|_{\Lfour}
 \bigr)^2
 \le\frac{\alpha_{T-t}^2}{\beta_{T-t}^2}
 \bigl(\|\bX\|_{\Lfour}^2+\|\bxi\|_{\Lfour}^2\bigr),
\end{align}
where the last inequality follows from
Cauchy--Schwarz and
$\alpha_{T-t}^2+\beta_{T-t}^2=1$.
Since
\begin{align}
 \|\bX\|_{\Lfour}^2
 &=\frac{M_4D}{\sqrt3},
 \qquad
 \|\bxi\|_{\Lfour}^2
 =\sqrt{D(D+2)}\le\sqrt3D,
\end{align}
we obtain the claimed inequality.
\end{proof}

\begin{lemma}\label{lem:heun_acceleration}
Under Assumptions~\ref{ass:moment} and~\ref{ass:cov},
for every $t\in[0,T-\delta]$, we have
\begin{align}
 \|\ddot{\bY}_t\|_{\Ltwo}
 &\le
 \left(2+\sqrt{2{\mathsf A}}+{\mathsf A}\right)\sqrt D\,
 \frac{\alpha_{T-t}}{\beta_{T-t}^3},
 \qquad {\mathsf A}=\frac1m+\eta b.
 \label{eq:heun_acceleration}
\end{align}
\end{lemma}

\begin{proof}
The Ornstein--Uhlenbeck Fokker--Planck equation gives
\begin{align}
 \partial_s\pi_s(\by)
 &=\nabla\cdot\bigl(\by\pi_s(\by)\bigr)
 +\Delta\pi_s(\by).
\end{align}
Dividing by $\pi_s$ and differentiating in space,
we obtain
\begin{align}
 \partial_s\score(s,\by)
 &=\score(s,\by)+{\rm D}\score(s,\by)\by
 +\Delta\score(s,\by)
 +2{\rm D}\score(s,\by)\,\score(s,\by).
\end{align}
Differentiating \eqref{eq:ode} along the exact
trajectory and substituting the preceding identity
yields
\begin{align}
 \ddot{\bY}_t
 &=\bY_t-\Delta\score(T-t,\bY_t)
 -{\rm D}\score(T-t,\bY_t)\,
 \score(T-t,\bY_t).
 \label{eq:heun_acceleration_identity}
\end{align}
For a fixed remaining time $s>0$, let
\begin{align}
 \bW=\alpha_s\bX+\beta_s\bxi,
 \qquad
 \bA
 =\frac{\alpha_s}{\beta_s^2}
 \bigl(\bX-\E[\bX\mid\bW]\bigr),\qquad
 \mathbf C=\E[\bA\bA^\top\mid\bW].
\end{align}
By \eqref{eq:heun_conditional_covariance},
${\rm D}\score(s,\bW) =-(1/{\beta_s^2})\bfI_D + 
\mathbf C$. 
To bound the operator norm of $\mathbf C$,
we apply \eqref{eq:cov} with
$\sigma=\beta_s/\alpha_s$. Since
$\alpha_s^2+\beta_s^2=1$ and $m\le1$, we obtain
\begin{align}
 \|\mathbf C\|_{\rm op}
 &\le\frac{\alpha_s^2}{\beta_s^2}
 \left(\frac1{\alpha_s^2+m\beta_s^2}
 +\eta b\beta_s^\eta\right)
 \le {\mathsf A}\frac{\alpha_s^2}{\beta_s^2}.
 \label{eq:heun_C_op}
\end{align}
We next derive a representation of the Laplacian
that allows us to exploit the concentration of
the squared norm of a standard Gaussian vector.
By summing \eqref{eq:heun_conditional_third}
over the coordinate directions, we get
\begin{align}
 \Delta\score(s,\bW)
 &=\E[\bA\|\bA\|^2\mid\bW].
\end{align}
On the other hand, using the Gaussian score
identity, we have
\begin{align}
 \bA
 &=-\frac1{\beta_s}
 \bigl(\bxi-\E[\bxi\mid\bW]\bigr)
 =-\frac{\bxi}{\beta_s}-\score(s,\bW).
\end{align}
Consequently,
\begin{align}
 \frac{\|\bxi\|^2}{\beta_s^2}
 &=\|\bA\|^2
 +2\langle\bA,\score(s,\bW)\rangle
 +\|\score(s,\bW)\|^2.
\end{align}
Multiplying both sides by $\bA$,
taking conditional expectations given $\bW$
and using $\E[\bA\mid\bW]=0$, we obtain
\begin{align}
 \Delta\score(s,\bW)
 &=\frac1{\beta_s^2}
 \E\big[\bA(\|\bxi\|^2-D)\mid\bW\big]
 -2\mathbf C\,\score(s,\bW).
 \label{eq:heun_score_laplacian}
\end{align}
The advantage of subtracting $D$ from
$\|\bxi\|^2$ is that the $\Ltwo$-norm of the
resulting random variable is $\sqrt{2D}$,
whereas that of $\|\bxi\|^2$ is
$\sqrt{D(D+2)}$.

For every unit vector $\boldsymbol v$,
conditional Cauchy--Schwarz gives
\begin{align}
 \left|\left\langle\boldsymbol v,
 \E\big[\bA(\|\bxi\|^2-D)\mid\bW\big]
 \right\rangle\right|^2
 &\le
 \E[\langle\boldsymbol v,\bA\rangle^2
 \mid\bW]\,
 \E[(\|\bxi\|^2-D)^2\mid\bW]
 \\
 &\le
 \|\mathbf C\|_{\rm op}\,
 \E[(\|\bxi\|^2-D)^2\mid\bW].
\end{align}
Taking the supremum over $\boldsymbol v$ and
then expectations, applying \eqref{eq:heun_C_op}
and using $\E[(\|\bxi\|^2-D)^2]=2D$, we arrive at
\begin{align}
 \frac1{\beta_s^2}
 \left\|\E\big[\bA(\|\bxi\|^2-D)
 \mid\bW\big]\right\|_{\Ltwo}
 &\le\sqrt{2{\mathsf A}D}\,
 \frac{\alpha_s}{\beta_s^3}.
 \label{eq:heun_centered_gaussian}
\end{align}
It remains to bound the terms involving the score.
By the Gaussian score identity and conditional
Jensen's inequality,
\begin{align}
 \|\score(s,\bW)\|_{\Ltwo}
 &\le\frac{\sqrt D}{\beta_s}.
\end{align}
Combining this estimate with \eqref{eq:heun_C_op}
yields
\begin{align}
 \|\mathbf C\,\score(s,\bW)\|_{\Ltwo}
 &\le {\mathsf A}\frac{\alpha_s^2}{\beta_s^2}
 \|\score(s,\bW)\|_{\Ltwo}
 \le {\mathsf A}\sqrt D\,\frac{\alpha_s^2}{\beta_s^3}.
\end{align}
Finally, by \eqref{eq:score_velocity_moments},
\begin{align}
 \left\|\bW+\beta_s^{-2}\score(s,\bW)
 \right\|_{\Ltwo}
 &\le\|\bW+\score(s,\bW)\|_{\Ltwo}
 +\frac{\alpha_s^2}{\beta_s^2}
 \|\score(s,\bW)\|_{\Ltwo}
 \le2\sqrt D\,\frac{\alpha_s}{\beta_s^3}.
\end{align}
To conclude, we combine
\eqref{eq:heun_score_laplacian} with the
representation of the Hessian in terms of
$\mathbf C$, obtaining
\begin{align}
 &\bW-\Delta\score(s,\bW)
 -{\rm D}\score(s,\bW)\,\score(s,\bW)
 \\
 &\qquad=\bW+\beta_s^{-2}\score(s,\bW)
 +\mathbf C\,\score(s,\bW)
 -\frac1{\beta_s^2}
 \E\big[\bA(\|\bxi\|^2-D)\mid\bW\big].
\end{align}
Applying the triangle inequality and the preceding
estimates, and using
\eqref{eq:heun_acceleration_identity} with
$s=T-t$ and $\bY_t\stackrel{\rm law}{=}\bW$,
we obtain
\begin{align}
 \|\ddot{\bY}_t\|_{\Ltwo}
 &\le
 \left(2+\sqrt{2{\mathsf A}}+{\mathsf A}\right)\sqrt D\,
 \frac{\alpha_{T-t}}{\beta_{T-t}^3}
\end{align}
and the claim of the lemma follows.
\end{proof}

\subsection{Local discretization error}

Define the exponential Euler predictor with the exact
score and initial position $\bY_{t_k}$ by
\begin{align}
 \overline{\bY}_{k+1}
 &=e^{h_k}\bY_{t_k}
 +\int_0^{h_k}e^r
 \score(s_{k+1}+r,\bY_{t_k})\,\rmd r.
 \label{eq:heun_exact_predictor}
\end{align}
By the exponential Euler discretization estimate
\eqref{eq:teal_refined} in \Cref{sec:ee-local},
\begin{align}
 \|\bY_{t_{k+1}}-\overline{\bY}_{k+1}\|_{\Ltwo}
 &\le\frac M2\sqrt D
 \frac{h_k^2\alpha_{k+1}}{\beta_{k+1}^3}.
 \label{eq:heun_predictor_defect}
\end{align}
\begin{lemma}[Local discretization error]
\label{lem:heun_teal}
Suppose that \Cref{ass:moment,ass:cov} and \eqref{eq:grid} hold.
For $r\in[0,h_k]$, define
\begin{align}
 \bV_k(r)
 &=\score(s_{k+1}+r,\bY_{t_{k+1}-r})
 -\frac r{h_k}
 \score(s_{k+1}+r,\bY_{t_k})
 -\bigg(1-\frac r{h_k}\bigg)
 \score(s_{k+1}+r,\overline{\bY}_{k+1}).
 \label{eq:heun_def_V}
\end{align}
Then
\begin{align}
 \left\|\int_0^{h_k}e^r\bV_k(r)\,\rmd r
 \right\|_{\Ltwo}
 &\le C_{\mathsf H}\sqrt D
 \frac{h_k^3\alpha_{k+1}}{\beta_{k+1}^5},
 \label{eq:heun_teal}
\end{align}
where
\begin{align}
 C_{\mathsf H}&=\frac{M^2}{2}
 +\frac M6\bigl(2+\sqrt{2\mathsf A}+\mathsf A\bigr)
 +\frac23\sqrt{\frac{10}{3}}\,M^{3/2}\overline M_4\sqrt D,
 \qquad \mathsf A=\frac1m+\eta b.
\end{align}
\end{lemma}

\begin{proof}
Adding and subtracting the score at the exact
endpoint gives
\begin{align}
 \bV_k(r)
 &=\score(s_{k+1}+r,\bY_{t_{k+1}-r})
 -\frac r{h_k}\score(s_{k+1}+r,\bY_{t_k})
 \\
 &\quad-\bigg(1-\frac r{h_k}\bigg)
 \score(s_{k+1}+r,\bY_{t_{k+1}})
 \\
 &\quad+\bigg(1-\frac r{h_k}\bigg)
 \Big[
 \score(s_{k+1}+r,\bY_{t_{k+1}})
 -\score(s_{k+1}+r,\overline{\bY}_{k+1})
 \Big].
 \label{eq:heun_teal_decomposition}
\end{align}
\paragraph{Interpolation error.}
For each fixed $r\in[0,h_k]$, consider the function
\begin{align}
 F_r(u)=\score(s_{k+1}+r,\bY_{t_k+u}),
 \qquad 0\le u\le h_k.
\end{align}
Since the time argument of the score is fixed,
the chain rule gives
\begin{align}
 F_r''(u)
 &={\rm D}^2\score(s_{k+1}+r,\bY_{t_k+u})
 [\dot{\bY}_{t_k+u},\dot{\bY}_{t_k+u}]
 +{\rm D}\score(s_{k+1}+r,\bY_{t_k+u})
 \ddot{\bY}_{t_k+u}.
\end{align}
Both $s_{k+1}+r$ and $T-t_k-u$ belong to
$[s_{k+1},s_k]$. On this interval, $\alpha_s\le\alpha_{k+1}$
and $\beta_s\ge\beta_{k+1}$. By \eqref{eq:heun_second_score},
\eqref{eq:heun_velocity_fourth},
\eqref{eq:score_lipschitz_uniform} and
\eqref{eq:heun_acceleration},
\begin{align}
 \|F_r''(u)\|_{\Ltwo}
 &\le
 \frac{\sqrt{10}M^{3/2}}{\beta_{k+1}^3}
 \|\dot{\bY}_{t_k+u}\|_{\Lfour}^2
 +\frac M{\beta_{k+1}^2}
 \|\ddot{\bY}_{t_k+u}\|_{\Ltwo}
 \\
 &\le\bigg[
 4\sqrt{\frac{10}{3}}\,M^{3/2}\overline M_4D\,\alpha_{k+1}
 +M\bigl(2+\sqrt{2\mathsf A}+\mathsf A\bigr)\sqrt D
 \bigg]\frac{\alpha_{k+1}}{\beta_{k+1}^5}.
 \label{eq:heun_F_second}
\end{align}
Thus only the term quadratic in the velocity contributes
a factor $D$ to this bound. The contribution of the
acceleration is proportional to $\sqrt D$.
The linear interpolation error estimate gives
\begin{align}
 &\left\|F_r(h_k-r)
 -\frac r{h_k}F_r(0)
 -\bigg(1-\frac r{h_k}\bigg)F_r(h_k)
 \right\|_{\Ltwo}
 \le\frac{r(h_k-r)}2
 \sup_{0\le u\le h_k}\|F_r''(u)\|_{\Ltwo}.
 \label{eq:heun_interpolation}
\end{align}
Indeed, this follows by applying the integral
remainder formula for linear interpolation and
Minkowski's integral inequality.

By convexity of the exponential function and
$h_k\le1$,
\begin{align}
 \frac12\int_0^{h_k}e^r r(h_k-r)\,\rmd r
 &\le\frac12\int_0^{h_k}
 \left(1+(e-1)\frac r{h_k}\right)
 r(h_k-r)\,\rmd r
 \\
 &=\frac{1+e}{24}h_k^3
 \le\frac16h_k^3.
\end{align}
Combining this estimate with \eqref{eq:heun_F_second}
and \eqref{eq:heun_interpolation}, and using
$\alpha_{k+1}\le1$, we bound the $\Ltwo$-norm of
the integrated interpolation error by
\begin{align}
 \bigg[
 \frac M6\bigl(2+\sqrt{2\mathsf A}+\mathsf A\bigr)\sqrt D
 +\frac23\sqrt{\frac{10}{3}}\,M^{3/2}\overline M_4D
 \bigg]\frac{h_k^3\alpha_{k+1}}{\beta_{k+1}^5}.
 \label{eq:heun_interpolation_integrated}
\end{align}
\paragraph{Predictor error.}
By \eqref{eq:score_lipschitz_uniform},
\eqref{eq:heun_predictor_defect} and
\eqref{eq:heun_weight},
\begin{align}
 \bigg\|\int_0^{h_k}e^r
 \bigg(1-\frac r{h_k}\bigg)&
 \Big[
 \score(s_{k+1}+r,\bY_{t_{k+1}})
 -\score(s_{k+1}+r,\overline{\bY}_{k+1})
 \Big]\,\rmd r\bigg\|_{\Ltwo}
 \\
 &\quad\le\frac{Mh_k}{\beta_{k+1}^2}
 \|\bY_{t_{k+1}}-\overline{\bY}_{k+1}\|_{\Ltwo}
 \le\frac{M^2}{2}\sqrt D
 \frac{h_k^3\alpha_{k+1}}{\beta_{k+1}^5}.
\end{align}
Adding this estimate to \eqref{eq:heun_interpolation_integrated}
and factoring out $\sqrt D$ gives \eqref{eq:heun_teal}.
\end{proof}

\subsection{Error decomposition and propagation}

Substituting the predictor into the second stage
of \eqref{eq:heun} gives
\begin{align}
 \bZ_{k+1}
 &=e^{h_k}\bZ_k
 +\int_0^{h_k}e^r\Bigg[
 \frac r{h_k}\wt{\score}_k(s_{k+1}+r,\bZ_k)
 +
 \bigg(1-\frac r{h_k}\bigg)
 \wt{\score}'_k(s_{k+1}+r,\overline{\bZ}_{k+1})
 \Bigg]\,\rmd r.
 \label{eq:heun_interpolated}
\end{align}
To use \Cref{lem:propagation_matrix}, we would like the
two score differences to involve the same displacement
$\bDelta_k$. The predicted positions instead differ by
$\overline{\bDelta}_{k+1}$. We therefore insert the point
$\bW_{k+1}$ obtained by translating the exact-score
predictor by $-\bDelta_k$. More precisely, set
\begin{align}
 \overline{\bDelta}_{k+1}
 &=\overline{\bY}_{k+1}-\overline{\bZ}_{k+1},
 \qquad
 \bW_{k+1}=\overline{\bY}_{k+1}-\bDelta_k.
\end{align}
In particular,
\begin{align}
 \overline{\bY}_{k+1}-\bW_{k+1}
 &=\bY_{t_k}-\bZ_k=\bDelta_k,
 \quad 
 \bW_{k+1}-\overline{\bZ}_{k+1}
 =\overline{\bDelta}_{k+1}-\bDelta_k.
 \label{eq:heun_W_difference}
\end{align}
Subtracting \eqref{eq:heun_interpolated} from the
variation-of-constants formula for the exact trajectory
and adding and subtracting the corresponding exact
scores yields
\begin{align}
 \bDelta_{k+1}
 &=e^{h_k}\bDelta_k
 +\int_0^{h_k}e^r
 \Big(
 \bU_k(r)
 +\bV_k(r)
 -\boldsymbol E_k(r)
 +\boldsymbol P_k(r)
 \Big)\,\rmd r,
 \label{eq:heun_error_decomposition}
\end{align}
where $\bV_k(r)$ is defined in \eqref{eq:heun_def_V}
and
\begin{align}
 \bU_k(r)
 &=\frac r{h_k}
 \Big[\score(s_{k+1}+r,\bY_{t_k})
 -\score(s_{k+1}+r,\bZ_k)\Big]
 \\
 &\quad+\bigg(1-\frac r{h_k}\bigg)
 \Big[\score(s_{k+1}+r,\overline{\bY}_{k+1})
 -\score(s_{k+1}+r,\bW_{k+1})\Big],
 \label{eq:heun_def_U}
\end{align}
\begin{align}
 \boldsymbol E_k(r)
 &=\frac r{h_k}
 \Big[\wt{\score}_k(s_{k+1}+r,\bZ_k)
 -\score(s_{k+1}+r,\bZ_k)\Big]
 \\
 &\quad+\bigg(1-\frac r{h_k}\bigg)
 \Big[\wt{\score}'_k(s_{k+1}+r,\overline{\bZ}_{k+1})
 -\score(s_{k+1}+r,\overline{\bZ}_{k+1})\Big],
 \label{eq:heun_def_E}
\end{align}
\begin{align}
 \boldsymbol P_k(r)
 &=\bigg(1-\frac r{h_k}\bigg)
 \Big[\score(s_{k+1}+r,\bW_{k+1})
 -\score(s_{k+1}+r,\overline{\bZ}_{k+1})\Big].
 \label{eq:heun_def_P}
\end{align}
By \eqref{eq:heun_W_difference}, the two differences
in \eqref{eq:heun_def_U} now involve $\bDelta_k$.
As in \Cref{sec:ee-propagation}, average the Hessian
along each of the two segments, starting respectively
at $\bZ_k$ and $\bW_{k+1}$ and ending at their translates
by $\bDelta_k$. Both averages satisfy
\eqref{eq:matrix_envelope} at $t=t_{k+1}-r$. Their convex
combination with weights $r/h_k$ and $1-r/h_k$ does as
well. Its product with $\bDelta_k$ equals $\bU_k(r)$.
Thus \Cref{lem:propagation_matrix} gives
\begin{align}
 \left\|e^{h_k}\bDelta_k+
 \int_0^{h_k}e^r\bU_k(r)\,\rmd r
 \right\|_{\Ltwo}
 &\le(1+p_kI_k)x_k.
 \label{eq:heun_magenta}
\end{align}
\subsection{Predictor error}

It remains to control the difference
$\overline{\bDelta}_{k+1}-\bDelta_k$ in
\eqref{eq:heun_W_difference}. Its contribution to the
correction carries a further factor from integrating the
Lipschitz bound over a step. We record both factors using
the following quantity.
For every $0\le k<K$, set
\begin{align}
 j_k
 &=Mh_k+
 \left[\frac M2+\kappa(\eb+\ev)\right]\ell_k.
 \label{eq:heun_jk}
\end{align}
By Minkowski's inequality and
\eqref{eq:heun-coefficients},
\begin{align}
 \left(\sum_{k=0}^{K-1}j_k^2\right)^{1/2}
 &\le M\sqrt{\gridS}
 +\left[\frac M2+\kappa(\eb+\ev)\right]\sqrt{Q_K}
 =J_K.
 \label{eq:heun_sum_j}
\end{align}
\begin{lemma}[Predictor error]
\label{lem:heun_predictor}
Under the assumptions of \Cref{thm:heun},
\begin{align}
 \|\overline{\bDelta}_{k+1}-\bDelta_k\|_{\Ltwo}
 &\le2p_kj_kx_k
 +p_k\ell_k(\eb+\ev)(1+\kappa)\sqrt D.
 \label{eq:heun_predictor_difference}
\end{align}
Moreover,
\begin{align}
 \left\|\int_0^{h_k}e^r
 \boldsymbol P_k(r)\,\rmd r\right\|_{\Ltwo}
 &\le
 M\bigg(h_k+\frac{\ell_k}{2}\bigg)
 \|\overline{\bDelta}_{k+1}-\bDelta_k\|_{\Ltwo}.
 \label{eq:heun_orange}
\end{align}
\end{lemma}

\begin{proof}
Subtracting the two predictor equations gives
\begin{align}
 \overline{\bDelta}_{k+1}-\bDelta_k
 &=(e^{h_k}-1)\bDelta_k
 \\
 &\quad+\int_0^{h_k}e^r
 \Big[\score(s_{k+1}+r,\bY_{t_k})
 -\score(s_{k+1}+r,\bZ_k)\Big]\,\rmd r
 \\
 &\quad-\int_0^{h_k}e^r
 \Big[\wt{\score}_k(s_{k+1}+r,\bZ_k)
 -\score(s_{k+1}+r,\bZ_k)\Big]\,\rmd r.
\end{align}
By Chebyshev's integral inequality and
\eqref{eq:heun_beta_integral},
\begin{align}
 \int_0^{h_k}\frac{e^r}{\beta_{s_{k+1}+r}^2}
 \,\rmd r
 &\le p_k\bigg(h_k+\frac{\ell_k}{2}\bigg). \label{eq:weighted_beta}
\end{align}
Consequently, the Lipschitz estimate
\eqref{eq:score_lipschitz_uniform} and the Euler oracle estimates
\eqref{eq:integrated_bias} and
\eqref{eq:integrated_variance} yield
\begin{align}
 \|\overline{\bDelta}_{k+1}-\bDelta_k\|_{\Ltwo}
 &\le p_kh_kx_k+
 p_kM\bigg(h_k+\frac{\ell_k}{2}\bigg)x_k
 \\
 &+p_k\ell_k(\eb+\ev)
 \bigl((1+\kappa)\sqrt D+\kappa x_k\bigr)
 \\
 &\le2p_kj_kx_k
 +p_k\ell_k(\eb+\ev)(1+\kappa)\sqrt D,
\end{align}
where we used $M\ge1$.

Finally, by \eqref{eq:heun_def_P},
\eqref{eq:score_lipschitz_uniform} and
\eqref{eq:heun_W_difference},
\begin{align}
 \left\|\int_0^{h_k}e^r
 \boldsymbol P_k(r)\,\rmd r\right\|_{\Ltwo}
 &\le M
 \|\overline{\bDelta}_{k+1}-\bDelta_k\|_{\Ltwo}
 \int_0^{h_k}
 \frac{e^r(1-r/h_k)}{\beta_{s_{k+1}+r}^2}
 \,\rmd r\\
 &\le
 M\bigg(h_k+\frac{\ell_k}{2}\bigg)
 \|\overline{\bDelta}_{k+1}-\bDelta_k\|_{\Ltwo},
\end{align}
where the last inequality follows from
\eqref{eq:heun_weight} and
\eqref{eq:heun_beta_integral}.
\end{proof}

\subsection{Score estimation error}

We apply \Cref{lem:integrated_score} at the two
positions in \eqref{eq:heun_interpolated}. The estimate
\eqref{eq:oracle_growth} already controls $G(\bZ_k)$.
We first derive its counterpart for the predicted position.
\begin{lemma}\label{lem:heun_predictor_growth}
Under the assumptions of \Cref{thm:heun},
\begin{align}
 \big\|\sqrt D+\kappa\|\overline{\bZ}_{k+1}\|
 \big\|_{\Ltwo}
 &\le(1+2p_kj_k)
 \bigl((1+\kappa)\sqrt D+\kappa x_k\bigr).
 \label{eq:heun_predictor_growth}
\end{align}
\end{lemma}

\begin{proof}
We keep the noise level inside the integral when
estimating the displacement of the exact-score predictor.
For $t\in\mathcal I_k$, \eqref{eq:score_velocity_moments}
and $\alpha_s/\beta_s\le(2s)^{-1/2}$ give
\begin{align}
 \|\bY_t-\bY_{t_k}\|_{\Ltwo}
 &\le\sqrt D\int_{T-t}^{s_k}\frac{\alpha_s}{\beta_s}\,\rmd s
 \le\sqrt D\int_0^{h_k}\frac{\rmd s}{\sqrt{2s}}
 \le\sqrt{2D}.
\end{align}
Indeed, $s\mapsto (2s)^{-1/2}$ is decreasing
and $h_k\le1$. For the full step we also use
$\alpha_s\beta_s\le1/2$. This gives
\begin{align}
 \|\bY_{t_{k+1}}-\bY_{t_k}\|_{\Ltwo}
 &\le\frac{\sqrt D}{2}
 \int_{s_{k+1}}^{s_k}\frac{\rmd s}{\beta_s^2}
 \le\frac{\sqrt D}{2}\bigg(h_k+\frac{\ell_k}{2}\bigg).
\end{align}
By \eqref{eq:teal_lipschitz} in the Euler proof and
\eqref{eq:weighted_beta}, the error from freezing the
position satisfies
\begin{align}
 \|\overline{\bY}_{k+1}-\bY_{t_{k+1}}\|_{\Ltwo}
 &\le M\sqrt{2D}\int_0^{h_k}
 \frac{e^r}{\beta_{s_{k+1}+r}^2}\,\rmd r
 \le p_k M\sqrt{2D}\bigg(h_k+\frac{\ell_k}{2}\bigg).
\end{align}
Adding these estimates and using $p_k M\ge1$ and
$1/2+\sqrt2\le2$, we obtain
\begin{align}
 \|\overline{\bY}_{k+1}-\bY_{t_k}\|_{\Ltwo}
 &\le2p_kM\bigg(h_k+\frac{\ell_k}{2}\bigg)\sqrt D.
\end{align}
Since $\overline{\bZ}_{k+1} =\bZ_k+
 (\overline{\bY}_{k+1}-\bY_{t_k})
 -(\overline{\bDelta}_{k+1}-\bDelta_k)$, 
Minkowski's inequality,
\eqref{eq:oracle_growth} and
\eqref{eq:heun_predictor_difference} give
\begin{align}
 \big\|\sqrt D+\kappa\|\overline{\bZ}_{k+1}\|
 \big\|_{\Ltwo}
 &\le(1+\kappa)\sqrt D+\kappa x_k
 +2p_k\kappa M
 \bigg(h_k+\frac{\ell_k}{2}\bigg)\sqrt D
 \\
 &\quad+2p_k\kappa j_kx_k
 +p_k\kappa\ell_k(\eb+\ev)(1+\kappa)\sqrt D
 \\
 &\le(1+2p_kj_k)
 \bigl((1+\kappa)\sqrt D+\kappa x_k\bigr),
\end{align}
where the last inequality follows from
\eqref{eq:heun_jk} and $p_k\ge1$.
\end{proof}

In the notation of \Cref{lem:integrated_score}, take
$w_1(t)=e^rr/h_k$ and $w_2(t)=e^r(1-r/h_k)$,
where $r=t_{k+1}-t$. For the first integral use
$(\bZ_k,\mathcal F_k,\zeta_k)$ and for the second
$(\overline{\bZ}_{k+1},\mathcal G_k,\zeta'_k)$.
Write $\boldsymbol B_k$ for the sum of the two integrated
conditional biases and $\boldsymbol N_k$ for the sum of the
two integrated centered fluctuations. Then
\begin{align}
 \int_0^{h_k}e^r\boldsymbol E_k(r)\,\rmd r
 &=\boldsymbol B_k+\boldsymbol N_k,
 \qquad \E[\boldsymbol N_k\mid\mathcal F_k]=0.
 \label{eq:heun_centering}
\end{align}
Indeed, the second fluctuation is centered conditionally
on $\mathcal G_k$ and hence also on $\mathcal F_k$ by
the tower property.
\begin{lemma}\label{lem:heun_oracle}
Under the assumptions of \Cref{thm:heun},
\begin{align}
 \|\boldsymbol B_k\|_{\Ltwo}
 &\le p_k\ell_k\eb(1+2j_k)
 \bigl((1+\kappa)\sqrt D+\kappa x_k\bigr),
 \label{eq:heun_bias}\\
 \|\boldsymbol N_k\|_{\Ltwo}
 &\le p_k\ell_k\ev(1+2j_k)
 \bigl((1+\kappa)\sqrt D+\kappa x_k\bigr).
 \label{eq:heun_noise}
\end{align}
\end{lemma}

\begin{proof}
Set $G_k=(1+\kappa)\sqrt D+\kappa x_k$.
By \eqref{eq:weighted_log_step} and \eqref{eq:heun_weight},
$L_{w_1}+L_{w_2}\le p_k\ell_k$ and $L_{w_2}\le\ell_k$.
Consequently, \eqref{eq:oracle_growth} and
\eqref{eq:heun_predictor_growth} give
\begin{align}
 G(\bZ_k)L_{w_1}+G(\overline{\bZ}_{k+1})L_{w_2}
 &\le G_k\bigl(L_{w_1}+L_{w_2}+2p_kj_k L_{w_2}\bigr)
 \le G_k p_k\ell_k(1+2j_k).
\end{align}
The triangle inequality and \Cref{lem:integrated_score}
give both claims by multiplying this bound by $\eb$
and $\ev$, respectively.
\end{proof}

\subsection{One-step error bound}

In \eqref{eq:orthogonal_recursion} the entire conditional
bias was known given $\mathcal F_k$. Here the second bias
and the term involving $\boldsymbol P_k$ may depend on
$\zeta_k$. We bound these contributions outside the square
root, retaining orthogonality for the terms known before
the first draw.

\begin{lemma}\label{lem:heun_one_step}
Under the assumptions of \Cref{thm:heun}, put
\begin{align}
 D_k&=C_{\mathsf H}\sqrt D
 \frac{h_k^3\alpha_{k+1}}{\beta_{k+1}^5},
 \qquad v_k=2(1+\kappa)\sqrt D\,\ell_k\ev,\\
 F_k&=(1+\kappa)\sqrt D\,\ell_k
 \bigl[2\eb+6j_k(\eb+\ev)\bigr].
\end{align}
Then
\begin{align}
 x_{k+1}&\le e^{I_k+\ell_k\kappa\eb+5j_k^2}
 \Big[\sqrt{(x_k+D_k)^2+v_k^2}+F_k\Big].
 \label{eq:heun_effective_recursion}
\end{align}
\end{lemma}

\begin{proof}
Write
\begin{align}
 \bA_k
 &=e^{h_k}\bDelta_k+
 \int_0^{h_k}e^r\bigl(\bU_k(r)+\bV_k(r)\bigr)\,\rmd r.
\end{align}
Since $\bA_k$ is
$\mathcal F_k$-measurable,
\eqref{eq:heun_centering} gives
$\|\bA_k-\boldsymbol N_k\|_{\Ltwo}^2
 =\|\bA_k\|_{\Ltwo}^2+
 \|\boldsymbol N_k\|_{\Ltwo}^2$. 
Consequently, by \eqref{eq:heun_error_decomposition},
\begin{align}
 x_{k+1}
 &\le\sqrt{\|\bA_k\|_{\Ltwo}^2+
 \|\boldsymbol N_k\|_{\Ltwo}^2}
 +\|\boldsymbol B_k\|_{\Ltwo}
 +
 \left\|\int_0^{h_k}e^r
 \boldsymbol P_k(r)\,\rmd r\right\|_{\Ltwo}.
 \label{eq:heun_recursion_initial}
\end{align}
Recall that $G_k=(1+\kappa)\sqrt D+\kappa x_k$.
By \eqref{eq:heun_magenta} and \eqref{eq:heun_teal},
\begin{align}
 \|\bA_k\|_{\Ltwo}
 &\le(1+p_kI_k)x_k+D_k.
\end{align}
Using \eqref{eq:heun_bias}, \eqref{eq:heun_noise}
and the triangle inequality in $\mathbb R^2$,
we obtain
\begin{align}
 x_{k+1}
 &\le\sqrt{
 \bigl((1+p_kI_k)x_k+D_k\bigr)^2
 +p_k^2\ell_k^2(\ev)^2G_k^2}
 +p_k\ell_k\eb G_k
 +2p_kj_k\ell_k(\eb+\ev)G_k
 \\
 &\quad+
 \left\|\int_0^{h_k}e^r
 \boldsymbol P_k(r)\,\rmd r\right\|_{\Ltwo}.
 \label{eq:heun_recursion_intermediate}
\end{align}
Set
\begin{align}
 A_k&=M\bigg(h_k+\frac{\ell_k}{2}\bigg),
 \qquad
 B_k=\kappa\ell_k(\eb+\ev),
\end{align}
so that $j_k=A_k+B_k$.
By \eqref{eq:heun_orange} and
\eqref{eq:heun_predictor_difference},
\begin{align}
 2p_kj_k\ell_k(\eb+\ev)G_k
 +\left\|\int_0^{h_k}e^r
 \boldsymbol P_k(r)\,\rmd r\right\|_{\Ltwo}
 &\le
 2p_kj_kB_kx_k
 +2p_kA_kj_kx_k
 \\
 &\qquad+
 p_k(2j_k+A_k)
 \ell_k(\eb+\ev)(1+\kappa)\sqrt D
 \\
 &\le
 2p_kj_k^2x_k
 +6j_k\ell_k(\eb+\ev)(1+\kappa)\sqrt D.
 \label{eq:heun_predictor_remainder}
\end{align}
We now apply \Cref{lem:scalar_step} with $h=h_k$,
$x=x_k$, $d=D_k$, $u=I_k$, $v=\ell_k\ev$ and
$c=(1+\kappa)\sqrt D$. Taking square roots yields
\begin{align}
 &\sqrt{
 \bigl((1+p_kI_k)x_k+D_k\bigr)^2
 +p_k^2\ell_k^2(\ev)^2G_k^2}
 \\
 &\quad\le
 e^{I_k+h_k^2/2+\ell_k^2\kappa^2(\ev)^2}
 \sqrt{(x_k+D_k)^2+
 4\ell_k^2(1+\kappa)^2D(\ev)^2}.
 \label{eq:heun_base_recursion}
\end{align}
By \eqref{eq:common_p}, $p_k\le1+(e-2)h_k\le e-1$, so
\begin{align}
 p_k\ell_k\kappa\eb+2p_kj_k^2
 &\le\ell_k\kappa\eb
 +(e-2)h_k\ell_k\kappa\eb
 +2(e-1)j_k^2.
\end{align}
Moreover, $h_k+\ell_k\kappa(\eb+\ev)\le j_k$,
and hence
\begin{align}
 \frac{h_k^2}{2}
 +\ell_k^2\kappa^2(\ev)^2
 +(e-2)h_k\ell_k\kappa\eb
 &\le j_k^2.
\end{align}
Using $1+2(e-1)<5$, we conclude that
\begin{align}
 &\frac{h_k^2}{2}+\ell_k^2\kappa^2(\ev)^2
 +p_k\ell_k\kappa\eb+2p_kj_k^2
 \le\ell_k\kappa\eb+5j_k^2.
 \label{eq:heun_exponent}
\end{align}
To conclude, write $R=\sqrt{(x_k+D_k)^2+v_k^2}$
and $u=I_k+h_k^2/2+\ell_k^2\kappa^2(\ev)^2$.
Substituting \eqref{eq:heun_predictor_remainder} and
\eqref{eq:heun_base_recursion} into
\eqref{eq:heun_recursion_intermediate} gives
\begin{align}
 x_{k+1}&\le e^u R+
 (p_k\ell_k\kappa\eb+2p_kj_k^2)x_k+F_k.
\end{align}
Since $x_k\le R$ and $e^u+v\le e^{u+v}$ for $u,v\ge0$,
\eqref{eq:heun_exponent} yields
\eqref{eq:heun_effective_recursion}.
\end{proof}

\subsection{Accumulation of errors}

Using \eqref{eq:common_triangle} in
\eqref{eq:heun_effective_recursion} gives exactly
\eqref{eq:common_recursion} with
$\lambda_k=I_k+\ell_k\kappa\eb+5j_k^2$,
$d_k=D_k+F_k$ and $v_k$ as in \Cref{lem:heun_one_step}.
With $\Gamma_K$ as in \eqref{eq:def_Gamma},
\Cref{lem:common_accumulation} gives
\begin{align}
 \frac{x_K}{\Gamma_K}
 &\le x_0+\sum_{k=0}^{K-1}(D_k+F_k)
 +2(1+\kappa)\sqrt D\,\ev\sqrt{Q_K}.
 \label{eq:heun_unrolled}
\end{align}
By \eqref{eq:sum_I},
\eqref{eq:heun_sum_j} and \eqref{eq:log-grid},
\begin{align}
 \Gamma_K
 &\le\frac1{\sqrt m}
 \exp\left\{b+\kappa\eb L+5J_K^2\right\}.
\end{align}
Moreover, by Cauchy--Schwarz,
\begin{align}
 \sum_{k=0}^{K-1}j_k\ell_k
 &\le\left(\sum_{k=0}^{K-1}j_k^2\right)^{1/2}
 \left(\sum_{k=0}^{K-1}\ell_k^2\right)^{1/2}
 \le J_K\sqrt{Q_K}.
\end{align}
Since $\sqrt{Q_K}\le L$, it follows that
\begin{align}
 \sum_{k=0}^{K-1}F_k
 &\le(1+\kappa)\sqrt D
 \Big[
 2\eb L+6J_K
 \bigl(\eb L+\ev\sqrt{Q_K}\bigr)
 \Big].
\end{align}
Finally, by \eqref{eq:two-defects},
\begin{align}
 \sum_{k=0}^{K-1}D_k
 &=C_{\mathsf H}\sqrt D\,R_K^{\mathsf H}.
\end{align}
Substituting these estimates into
\eqref{eq:heun_unrolled} yields
\begin{align}
 \frac{x_K}{\sqrt D}
 &\le\frac{\exp\{b+\kappa\eb L+5J_K^2\}}{\sqrt m}
 \\
 &\quad\times\Big[
 \frac{x_0}{\sqrt D}
 +C_{\mathsf H}R_K^{\mathsf H}
 +
 (1+\kappa)(2+6J_K)
 \bigl(\eb L+\ev\sqrt{Q_K}\bigr)
 \Big].
 \label{eq:heun_final_coupling}
\end{align}
\paragraph{Conclusion.}
Since $\bZ_K\sim\outlawH$ and
$\bY_{t_K}\sim P_\delta^*$,
the triangle inequality and
\eqref{eq:early_stopping_bound} give
\begin{align}
 \frac{\wass_2(\outlawH,P^*)}{\sqrt D}
 &\le\frac{x_K}{\sqrt D}+\sqrt{2\delta}.
\end{align}
Substituting \eqref{eq:heun_final_coupling}
and the initialization estimate
\eqref{eq:initialization_bound} proves
\eqref{eq:main-heun}.

\end{document}